\documentclass[letterpaper]{article} 
\usepackage[preprint]{aaai2027}  
\usepackage[hyphens]{url}  
\usepackage{graphicx} 
\usepackage{natbib}  
\usepackage{caption} 
\usepackage{algorithm}
\usepackage{algorithmic}

\usepackage{newfloat}
\usepackage{listings}
\DeclareCaptionStyle{ruled}{labelfont=normalfont,labelsep=colon,strut=off} 
\floatstyle{ruled}
\newfloat{listing}{tb}{lst}{}
\floatname{listing}{Listing}

\usepackage{booktabs}
\usepackage{multirow} 

\usepackage{amsmath}
\usepackage{amssymb}
\usepackage{tikz}
\usetikzlibrary{positioning,arrows.meta,backgrounds,fit,calc,shapes.geometric,shapes.misc}
\usepackage{fontawesome5}
\usepackage{colortbl}
\definecolor{oursrow}{RGB}{222,235,247}

\newcommand{\cmark}{\textcolor{green!60!black}{\checkmark}}
\newcommand{\xmark}{\textcolor{red}{\ensuremath{\times}}}
\providecommand{\stdv}[1]{{\scriptsize$\,\pm$#1}}

\title{ProtoQPM: General, Backbone-Aligned Prototypes for Globally Interpretable Image Classification}

\author{
    Robert Zimmermann, Thomas Norrenbrock, Bodo Rosenhahn
}
\affiliations{
    Institute for Information Processing, L3S -- Leibniz University Hannover\\
    \{zimmerro, norrenbr, rosenhahn\}@tnt.uni-hannover.de
}

\makeatletter
\let\protoqpm@oldmaketitle\@maketitle
\renewcommand{\@maketitle}{%
  \protoqpm@oldmaketitle%
  \begin{center}%
    \includegraphics[width=0.84\textwidth]{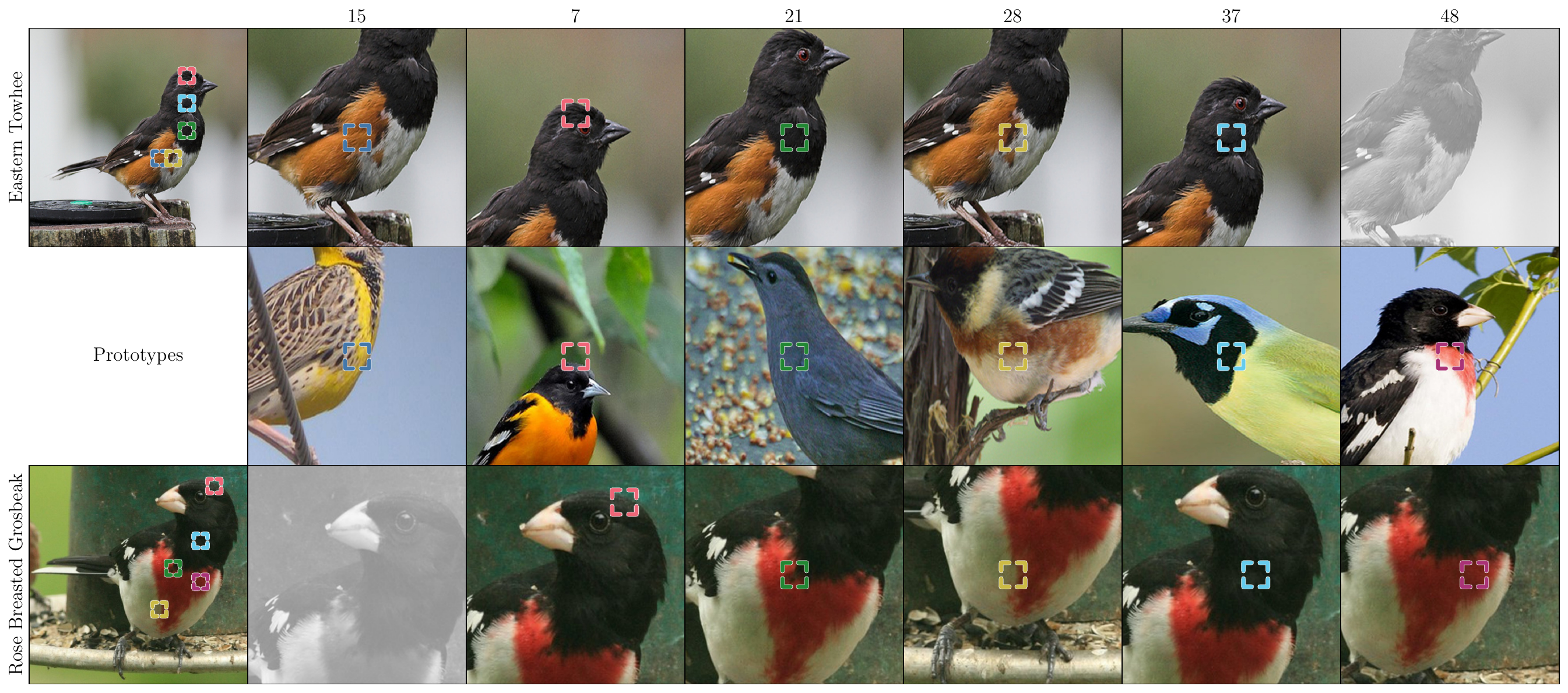}%
    \captionof{figure}{\textbf{ProtoQPM.} Turns any frozen vision foundation model into a globally interpretable, prototype-based classifier: each class is described by a few grounded prototypes, real training patches standing for the concepts it relies on. Global interpretability lets classes be compared through their assigned prototypes; we show two similar CUB-200-2011 species (Eastern Towhee, top; Rose-breasted Grosbeak, bottom). The leftmost column of each row overlays all of that class's prototypes as an overview. Each remaining column shows one prototype: its index above, its grounding patch (the training patch it is projected onto) in the middle row, and corner brackets marking where it activates on each bird. The two species share four of their five prototypes; each has one of its own, greyed on the other's row, and these are what tell them apart.}%
    \label{fig:teaser}%
  \end{center}%
  \vskip 1.0em%
}
\makeatother

\begin{document}

\maketitle

\begin{abstract}
Vision foundation models, such as the DINO family, are strong feature extractors, yet simple classifiers built on top of them remain hard to interpret. Prototype-based classifiers offer a path to interpretability, but they often lack general prototypes, needing an impractically large number to reach state-of-the-art performance. We present ProtoQPM, a globally interpretable image classifier with general prototypes built on top of strictly frozen backbones. ProtoQPM (i) grounds every prototype in a real training patch; (ii) learns few broadly shared prototypes, enabling global interpretability via contrastive class representations; and (iii) keeps the interpretable adapter aligned with the frozen backbone through similarity conservation. Applied across a variety of vision foundation models on four fine-grained benchmarks and large-scale ImageNet-1k, ProtoQPM reaches accuracy competitive with prior interpretable prototype classifiers while using far fewer, general, fully grounded prototypes that enable global interpretability via class comparison, the first model to unite global interpretability with reasoning by prototype similarity. Relative to the prototype-free sparse decision layer adapter it builds on, ProtoQPM adds real-patch grounding and achieves backbone alignment markedly stronger than that adapter's and than that of the competing prototype classifiers that adapt the representation.
\end{abstract}

\begin{links}
    \link{Code}{https://github.com/RobertZimm/ProtoQPM}
\end{links}

\begin{figure*}[!t]
  \centering
  \includegraphics[width=0.94\textwidth]{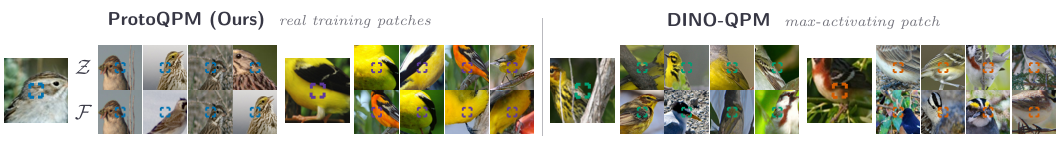}%
  \caption{\textbf{Interpretable prototypes that stay faithful to the backbone.} Two units per model, each shown (leftmost) with its four nearest patches (one per class) in the frozen backbone space $\mathcal{Z}$ (top) and the model's own adapter space $\mathcal{F}$ (bottom). ProtoQPM's (Ours) rows agree: its \emph{genuine prototypes} retrieve the same patches in both spaces, so the adapter conserves the backbone's self-similarity. DINO-QPM's abstract features have no real referent (only the most-activating patch is shown) and its rows diverge, the two spaces disagreeing on the unit's meaning (LCKA $81.4$ for Ours vs $27.2$). This previews our \emph{Simulability} metric: how predictable a unit's activations are from the visual similarity judged by a human-aligned reference backbone.}
  \label{fig:variants}
\end{figure*}

\begin{figure}[t]
  \centering
  \includegraphics[width=0.88\linewidth]{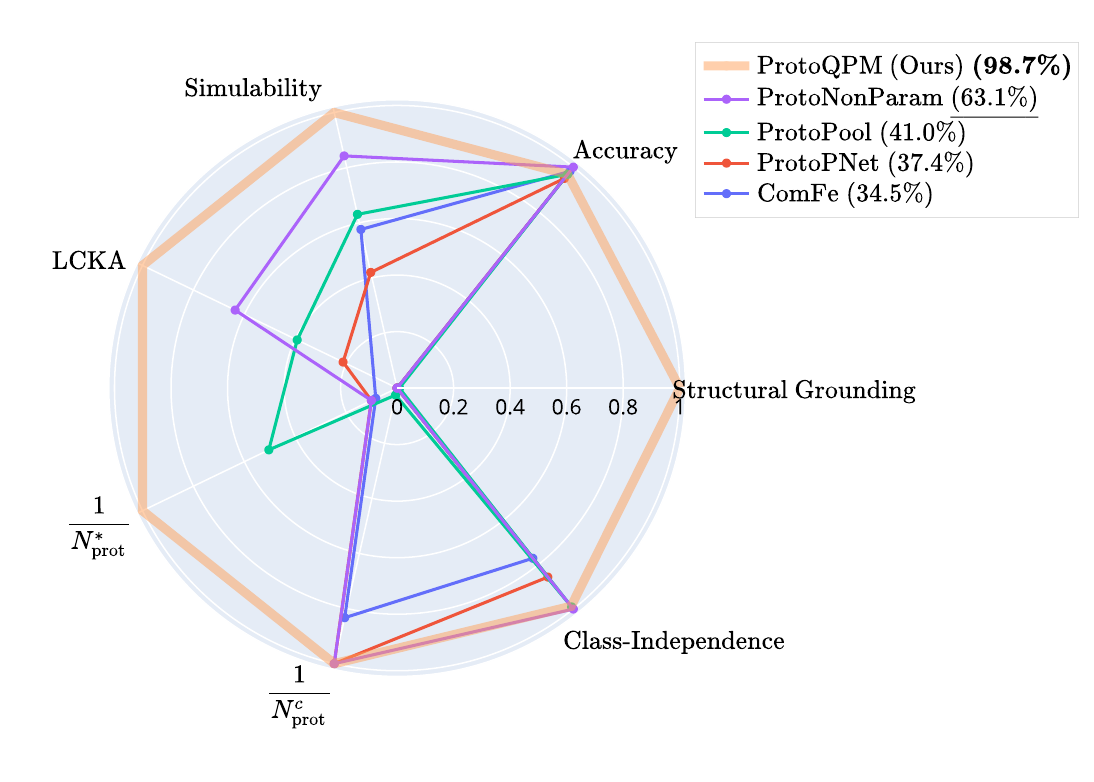}%
  \caption{\textbf{Comparing different prototypical methods.} ProtoQPM with $100$ prototypes in total and $5$ per class ($N_{\mathrm{prot}}^{*}$, $N_{\mathrm{prot}}^{c}$), at conservation weight $\lambda_{\mathrm{CoFS}}{=}10$. Each axis is scaled by its maximum across the compared methods. No competitor is strong across all axes; ProtoQPM (Ours) trades a little accuracy for the strongest backbone alignment and Simulability at the most compact prototype budget while having a general prototype structure, enabling global interpretability. }
  \label{fig:radar}
\end{figure}

\section{Introduction}
\label{sec:intro}
Vision foundation models such as DINOv2 \citep{oquabDINOv2LearningRobust2024} and its successor DINOv3 \citep{simeoniDINOv32025} have become powerful, general-purpose feature extractors across a wide range of vision benchmarks. Deploying them in high-stakes settings, from clinical decision-making \citep{caruana2015intelligible, ghassemi2021false} to regulated applications such as those under the EU AI Act \citep{euaiact2024}, however, requires interpretability their large, opaque architectures do not provide, renewing interest in interpretable-by-design models \citep{rudin2019stop}.

Two such families are particularly relevant for this work. Prototype-based classifiers compare an input against learned prototypes \citep{chenThisLooksThat2019}, recently on top of frozen foundation models \citep{mannix2024comfe}. Their prototypes are often bound to a single class \citep{zhuInterpretableImageClassification2025, mannix2024comfe}, which precludes \emph{global} interpretability, a transparent account of how the model represents classes across the whole dataset, and inflates the number of prototypes needed; many recent variants are also only loosely grounded, their prototypes not actual training-image patches \citep{mannix2024comfe, prism2025}. 

A complementary family builds compact, global class representations through sparse, low-dimensional decision layers \citep{norrenbrockQPMDiscreteOptimization2025, norrenbrockCHiQPMCalibratedHierarchical2025, norrenbrockMonoQPM2026, norrenbrockTake5Interpretable2023, norrenbrockQSENNQuantizedSelfExplaining2024}: the recent DINO-QPM adapter \citep{zimmermann2026dino-qpm} brings such a binary low-dimensional decision (BLDD) layer onto a frozen backbone and yields diverse, class-independent, compact, spatially localised features, but its interpretable units are abstract directions, not real, inspectable patches.

ProtoQPM closes both gaps. It keeps the globally interpretable BLDD layer with its general, class-independent prototypes, so a few prototypes shared across classes suffice, instead of the many needed when each serves a single class, and it grounds every prototype in a real training patch (Figure~\ref{fig:teaser}). A similarity-conservation loss keeps the adapter faithful to the frozen backbone's representation space (Figure~\ref{fig:variants}); we measure this alignment with linear Centered Kernel Alignment (LCKA) \citep{kornblith2019similarityneuralnetworkrepresentations} and adapt the classical notion of simulatability \citep{doshivelez2017rigorous, lipton2018mythos, hasebansal2020evaluating}, a property prototype methods assume but rarely achieve \citep{looks_like_that_does_it}, into a scalable measure, Simulability, of how well perceived visual similarity, judged by a human-aligned reference, predicts a prototype's activation. 

The main contributions of this work are:
\begin{itemize}
  \item \textbf{Grounded, inspectable prototypes.} Before the BLDD layer we add a prototype layer whose units are projected to real training patches, driven by a prototype grounding loss, so that every interpretable feature is anchored in an inspectable example, not an abstract direction.
  \item \textbf{General, contrastive class representations.} ProtoQPM unites global interpretability with reasoning by prototype similarity: it shares general, class-independent prototypes through its globally interpretable decision layer so the prototype count can fall well below the number of classes.
  \item \textbf{Backbone-aligned interpretable adapter.} We adapt similarity conservation into a patch-level faithfulness constraint, the \textit{Conservation of Feature Similarity} (CoFS) loss, which keeps the adapter aligned with its frozen backbone; we measure it with LCKA and introduce \textit{Simulability}, which measures how well a human-aligned reference predicts a prototype's activation.
  \item \textbf{Evaluated across datasets and backbones.} On four fine-grained benchmarks, ImageNet-1k and a range of backbones, no compared method matches ProtoQPM's combination of competitive accuracy, class-shared prototypes grounded in real training patches, the strongest backbone alignment and leading Simulability, at an order of magnitude lower training cost than any competitor (Figure~\ref{fig:radar}).
\end{itemize}

\begin{figure*}[t]
\definecolor{clA}{RGB}{38,110,180}
\definecolor{clB}{RGB}{206,120,48}
\definecolor{clC}{RGB}{70,150,90}
\definecolor{accent}{RGB}{162,38,52}
\definecolor{ink}{RGB}{55,55,68}
\definecolor{act}{RGB}{30,130,140}

\centering
\resizebox{0.98\textwidth}{!}{%
\begin{tikzpicture}[
    font=\sffamily,
    >=Latex,
    block/.style={rounded corners=2pt, draw=ink, line width=0.7pt, fill=black!5,
                  font=\footnotesize\bfseries, text=ink, align=center,
                  minimum height=1.05cm},
    panel/.style={rounded corners=2pt, draw=ink, line width=0.5pt, fill=black!3,
                  minimum width=1.2cm, minimum height=1.2cm},
    clsbox/.style={rounded corners=2pt, draw=ink!70, fill=white, font=\scriptsize,
                   minimum width=2.0cm, minimum height=0.42cm},
    sub/.style={font=\scriptsize, text=ink, align=center},
    pt/.style={circle, inner sep=0pt, minimum size=2.6pt},
    flow/.style={->, line width=0.9pt, draw=ink!80},
    up/.style={->, line width=0.6pt, draw=ink!55, dashed},
  ]

  \newcommand{\frozen}[1]{%
    \node[circle, fill=white, draw=cyan!55!black, line width=0.4pt,
          inner sep=0.5pt, text=cyan!60!black] at #1 {\scriptsize\faSnowflake};}
  \newcommand{\trainable}[1]{%
    \node[circle, fill=white, draw=red!65!orange, line width=0.4pt,
          inner sep=0.5pt, text=red!75!orange] at #1 {\scriptsize\faFire};}

  \newcommand{\simmatC}[2]{%
    \begin{scope}[shift={#1}]
      \pgfmathsetmacro\hh{2.5*#2}
      \foreach \i/\j/\vv in {%
        0/0/90,0/1/25,0/2/60,0/3/15,0/4/45,
        1/0/25,1/1/90,1/2/35,1/3/70,1/4/20,
        2/0/60,2/1/35,2/2/90,2/3/30,2/4/55,
        3/0/15,3/1/70,3/2/30,3/3/90,3/4/40,
        4/0/45,4/1/20,4/2/55,4/3/40,4/4/90}{
        \fill[accent!\vv] ({-\hh+\i*#2},{-\hh+(4-\j)*#2}) rectangle ++(#2,#2);}
      \draw[ink!50,line width=0.4pt] (-\hh,-\hh) rectangle (\hh,\hh);
    \end{scope}}

  \newcommand{\zspace}[1]{%
    \node[panel] (Zp) at #1 {};
    \node[font=\small,text=ink,anchor=east] at ([shift={(-0.10,-0.10)}]Zp.north west) {$\mathcal{Z}$};
    \begin{scope}[shift={#1}]
      \fill[clA!14] (-0.14,0.12) ellipse (0.42 and 0.28);
      \fill[clA!14] (0.28,-0.26) ellipse (0.26 and 0.18);
      \foreach \x/\y in {-0.42/0.28,-0.18/0.42,0.04/0.22,-0.30/0.02,0.18/0.40,
                         0.40/0.12,0.46/-0.28,0.12/-0.44,-0.40/-0.30,-0.08/-0.14,0.28/-0.12}{
        \node[pt,fill=clA!90] at (\x,\y){};}
    \end{scope}}

  \newcommand{\fspace}[1]{%
    \node[panel, minimum width=1.55cm, minimum height=1.3cm] (Fp) at #1 {};
    \node[font=\small,text=ink,anchor=south] at ([yshift=0.02cm]Fp.north) {$\mathcal{F}$};
    \begin{scope}[shift={#1}]
      \fill[clB!14] (-0.40,-0.22) ellipse (0.30 and 0.26);
      \fill[clB!14] (-0.30,0.30) ellipse (0.34 and 0.20);
      \foreach \x/\y in {-0.62/-0.14,-0.44/-0.40,-0.26/-0.24,-0.56/-0.46,-0.36/0.00,
                         -0.50/0.26,-0.24/0.40,-0.62/0.44,-0.12/0.24,-0.16/-0.48}{
        \node[pt,fill=clB!90] at (\x,\y){};}
    \end{scope}
    \foreach \n/\f/\px/\py/\sx/\sy in {A/a/0.50/0.40/0.04/0.34,B/b/0.44/-0.02/-0.04/0.02,C/c/0.52/-0.43/0.06/-0.34}{
      \node[inner sep=0.3pt,draw=accent,line width=0.5pt] (proto\n) at ($#1+(\px,\py)$)
        {\includegraphics[width=0.30cm]{figures/method/patch_\f.png}};
      \node[star,star points=5,star point ratio=2.3,fill=yellow!85!orange,draw=accent,
            line width=0.25pt,minimum size=4.6pt,inner sep=0pt] (st\n) at ($#1+(\sx,\sy)$){};
      \draw[-{Latex[length=2.4pt,width=2.4pt]},accent,line width=0.5pt,shorten <=0.5pt,shorten >=0.5pt]
        (st\n) -- (proto\n);}}

  \newcommand{\maskviz}[1]{%
    \begin{scope}[shift={#1}]
      \def\mc{0.13}\pgfmathsetmacro\hh{2.5*\mc}
      \begin{scope}[shift={(-0.5,0)}]
        \foreach \i/\j/\v in {1/0/22,2/0/38,0/1/20,1/1/70,2/1/55,3/1/24,
                              0/2/34,1/2/60,2/2/88,3/2/40,4/2/30,
                              1/3/30,2/3/45,3/3/28,4/3/18,1/4/20,2/4/32,3/4/22}{
          \fill[act!\v] ({-\hh+\i*\mc},{-\hh+\j*\mc}) rectangle ++(\mc,\mc);}
        \foreach \i/\j/\v in {0/0/35,3/0/25,4/0/30,4/1/30,0/3/28,0/4/35,4/4/32}{
          \fill[red!\v] ({-\hh+\i*\mc},{-\hh+\j*\mc}) rectangle ++(\mc,\mc);}
        \draw[ink!50,line width=0.4pt] (-\hh,-\hh) rectangle (\hh,\hh);
      \end{scope}
      \begin{scope}[shift={(0.5,0)}]
        \foreach \i/\j/\v in {1/1/70,2/1/55,1/2/60,2/2/88,2/3/45}{
          \fill[act!\v] ({-\hh+\i*\mc},{-\hh+\j*\mc}) rectangle ++(\mc,\mc);}
        \draw[ink!50,line width=0.4pt] (-\hh,-\hh) rectangle (\hh,\hh);
      \end{scope}
      \draw[->,line width=0.7pt,ink!70] ({-0.5+\hh+0.03},0) -- ({0.5-\hh-0.03},0);
    \end{scope}}

  \def\nscore{11}\def\sh{0.16}\def\sw{0.34}
  \newcommand{\scorevec}[1]{%
    \pgfmathsetmacro\shalf{\nscore*\sh/2}
    \begin{scope}[shift={#1}]
      \foreach \k/\v in {0/70,1/30,2/85,3/18,4/55,5/40,6/90,7/22,8/62,9/35,10/50}{
        \fill[clB!\v] (-\sw/2,{\shalf-(\k+1)*\sh}) rectangle ++(\sw,\sh);}
      \draw[ink!55,line width=0.45pt] (-\sw/2,-\shalf) rectangle (\sw/2,\shalf);
      \foreach \k in {1,...,10}{\draw[ink!30,line width=0.2pt] (-\sw/2,{\shalf-\k*\sh}) -- (\sw/2,{\shalf-\k*\sh});}
    \end{scope}}

  \newcommand{\classes}[1]{%
    \node[clsbox] (cIndigo)  at ($#1+(0, 0.86)$) {Indigo Bunting};
    \node[clsbox, fill=clC!10, draw=clC, line width=1.1pt,
          font=\scriptsize\bfseries, text=clC] (cPainted) at ($#1+(0, 0.30)$) {Painted Bunting};
    \node[clsbox] (cLazuli)  at ($#1+(0,-0.86)$) {Lazuli Bunting};
    \draw[clC,line width=1.2pt,line cap=round]
      ($(cPainted.east)+(0.09,-0.02)$) -- ($(cPainted.east)+(0.16,-0.10)$) -- ($(cPainted.east)+(0.30,0.12)$);
    \begin{scope}[shift={#1}]
      \foreach \dy in {-0.16,-0.30,-0.44}{\fill[ink!65] (0,\dy) circle (0.028);}
    \end{scope}}

  \def\yb{1.6}     %
  \def\yr{3.30}    %
  \coordinate (Pinput)   at (0.70,\yb);
  \coordinate (Pbb)      at (2.30,\yb);
  \coordinate (Pmlp)     at (4.25,\yb);
  \coordinate (Psimil)   at (6.0,\yb);   %
  \coordinate (Pmask)    at (8.2,\yb);   %
  \coordinate (Pmaxpool) at (10.25,\yb);   %
  \coordinate (PZ)       at (1.35,\yr);   %
  \coordinate (PF)       at (4.88,\yr);   %
  \coordinate (PSZ)      at (2.45,\yr);   %
  \coordinate (PSF)      at (3.60,\yr);   %
  \coordinate (Psim)     at (3.02,\yr);   %
  \coordinate (Pmaskviz) at (8.2,2.62);  %

  \def\bgap{0.65cm}%
  \node[anchor=center] (img) at (Pinput) {\includegraphics[width=0.85cm]{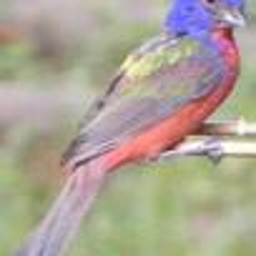}};
  \node[block, minimum width=1.4cm, fill=clA!12] (bb)   at (Pbb)   {Backbone};
  \frozen{(bb.north east)}
  \node[block, minimum width=0.9cm, fill=red!12, right=\bgap of bb] (mlp) {MLP};
  \trainable{(mlp.north east)}
  \node[block, minimum width=1.45cm, right=0.90cm of mlp] (simil) {Prototype\\similarity};%
  \node[block, minimum width=0.95cm, right=2.6cm of simil] (maxp)  {Max-\\pool};
  \coordinate (mask) at ($(simil.east)!0.5!(maxp.west)$);

  \zspace{(PZ)}
  \fspace{(PF)}
  \draw[up] (bb.north)  -- (Zp.south);
  \draw[up] (mlp.north) -- (Fp.south);
  \simmatC{(PSZ)}{0.14}
  \simmatC{(PSF)}{0.14}
  \node[sub] at ([shift={(0,-0.50)}]PSZ) {$S(\mathcal{Z})$};
  \node[sub] at ([shift={(0,-0.50)}]PSF) {$S(\mathcal{F})$};
  \node[font=\large,text=accent] at (Psim) {$\approx$};

  \maskviz{($(mask)+(0,1.02)$)}
  \draw[up] (mask) -- ($(mask)+(0,0.66)$);
  \node[sub, font=\scriptsize\bfseries] at ($(mask)+(0,1.58)$) {Above-mean masking};

  \draw[up, rounded corners=3pt] (Fp.east) -| (simil.north)
    node[pos=0.25, above, sub, font=\scriptsize, inner sep=1.5pt, xshift=0.30cm] {prototypes};

  \coordinate (Pscore) at ([xshift=0.62cm]maxp.east);
  \coordinate (Pcls)   at ([xshift=1.7cm]Pscore);
  \scorevec{(Pscore)}
  \node[sub, font=\scriptsize\bfseries, text=ink] at ([shift={(0,1.06)}]Pscore) {BLDD};

  \classes{(Pcls)}

  \foreach \k in {1,6}{\draw[clA,line width=0.75pt,opacity=0.9]
      ($(Pscore)+(\sw/2,{\nscore*\sh/2-(\k+0.5)*\sh})$) -- (cIndigo.west);}
  \foreach \k in {6,9}{\draw[clC,line width=0.75pt,opacity=0.9]
      ($(Pscore)+(\sw/2,{\nscore*\sh/2-(\k+0.5)*\sh})$) -- (cPainted.west);}
  \foreach \k in {3,9}{\draw[clB,line width=0.75pt,opacity=0.9]
      ($(Pscore)+(\sw/2,{\nscore*\sh/2-(\k+0.5)*\sh})$) -- (cLazuli.west);}

  \draw[flow] (img.east)   -- (bb.west);
  \draw[flow] (bb.east)    -- (mlp.west);
  \draw[flow] (mlp.east)   -- (simil.west);
  \draw[flow] (simil.east) -- (maxp.west);
  \draw[flow] (maxp.east)  -- ($(Pscore)+(-\sw/2,0)$);

\end{tikzpicture}%
}%
\caption{\textbf{ProtoQPM at a glance.}
  An MLP adapter maps the frozen backbone space $\mathcal{Z}$ to a feature space $\mathcal{F}$, while our Conservation of Feature Similarity loss keeps the pairwise structure intact ($S(\mathcal{Z})\approx S(\mathcal{F})$). Prototypes are learned as vectors in $\mathcal{F}$ ($\star$) and projected once after training onto \emph{real} training patches (red arrows). Features are compared to them and max-pooled into a prototype-score vector $\boldsymbol{f}$; above-mean masking (dashed) only focuses the displayed activation map. The binary low-dimensional decision (BLDD) layer connects only a few scores to each class.}
\label{fig:method}
\end{figure*}

\section{Related Work}
\label{sec:related}
Early attempts to interpret vision transformers rely on attention maps \citep{abnar2020quantifying, cheferTransformerInterpretabilityAttention2021}, patch-embedding projections \citep{dosovitskiyImageWorth16x162021, caronDinoV1EmergingProperties2021, oquabDINOv2LearningRobust2024} or post-hoc attribution \citep{selvarajuGradCAMVisualExplanations2020, sundararajan2017axiomatic}, but these stay qualitative or external approximations of the decision. 

Interpretable-by-design models \citep{rudin2019stop} instead make the model's own computation the explanation, and differ mainly in the primitive they expose: learned prototypes, sparse decision layers, or predefined concepts.
Inherently interpretable, prototype classifiers compare inputs to learned parts \citep{chenThisLooksThat2019, nautaNeuralPrototypeTrees2021, rymarczykProtoPSharePrototypeSharing2021} and have been adapted to foundation models \citep{turbeProtoSViTVisualFoundation2024, maInterpretableImageClassification2024, zhuInterpretableImageClassification2025, prism2025}. Some of these already share prototypes across classes (ProtoPShare \citep{rymarczykProtoPSharePrototypeSharing2021}, ProtoPool \citep{rymarczyk2022protopool}, PIP-Net \citep{nauta2023pipnet}), yet PIP-Net's features detect single classes, not shared concepts \citep{norrenbrockQPMDiscreteOptimization2025}, ProtoPShare and ProtoViT \citep{maInterpretableImageClassification2024} keep far more prototypes than classes, and ProtoPool links each class to all $202$ of its prototypes. 

Others have ported them to vision foundation models by block-expansion tuning \citep{zhuInterpretableImageClassification2025}, adapting the backbone instead of freezing it. ComFe \citep{mannix2024comfe} operates on a frozen backbone, enabling efficient integration into existing vision foundation model pipelines for downstream interpretable classification. Even where they are constructed to mimic human reasoning \citep{rosch1978principles, chenThisLooksThat2019}, their prototype similarity need not align with human perception, as adversarial and human-subject studies have shown \citep{looks_like_that_does_it, kim2022hiveevaluatinghumaninterpretability}.

We make the perceptual misalignment noted above measurable through Simulability, quantifying per prototype how predictable its activations are from perceived visual similarity, and show that ProtoQPM's alignment persists even under a directly human-aligned reference.
ProtoQPM closes those gaps by combining prototypes with the general features and global interpretability obtained via models with sparse decision layers, of which we describe the QPM family in further detail in the next section. 

\section{Preliminaries}
\label{sec:prelim}
\paragraph{Notation.} A frozen vision foundation model $\Phi$ maps an input image to patch embeddings $\boldsymbol{Z} \in \mathbb{R}^{N_{\mathrm{patch}} \times D}$ over $N_{\mathrm{patch}}$ patches, $D$ being the backbone embedding dimensionality; ProtoQPM reads only these, ignoring any global token a backbone may expose. A task-specific adapter maps them to feature maps $\boldsymbol{F} \in \mathbb{R}^{N_{\mathrm{patch}} \times N_f}$, from which a feature vector is pooled, classifying into $N_c$ classes. $\mathrm{Sim}$ denotes a similarity function, the cosine similarity throughout. For a representation space, the backbone space $\mathcal{Z} = \mathbb{R}^{D}$ or the feature space $\mathcal{F} = \mathbb{R}^{N_f}$, $S(\cdot)$ denotes its self-similarity structure, the matrix of pairwise patch similarities in that space, e.g.\ $S(\mathcal{Z})_{ij} = \mathrm{Sim}(\boldsymbol{Z}_i, \boldsymbol{Z}_j)$.

\paragraph{Quadratic Programming Enhanced Model (QPM).}
QPM \citep{norrenbrockQPMDiscreteOptimization2025} learns the BLDD layer, a decision layer that is both sparse and low-dimensional. A quadratic program selects $N_f^{*} \ll N_f$ features through a selection vector $\boldsymbol{s} \in \{0,1\}^{N_f}$ with $\sum_{d} s_d = N_f^{*}$, and assigns each class exactly $N_f^{c}$ of them through a binary matrix $\boldsymbol{W}^{\mathrm{sparse}} \in \{0,1\}^{N_c \times N_f^{*}}$ with $\sum_d W^{\mathrm{sparse}}_{cd} = N_f^{c}$. The assignment trades off class-feature correlation, dissimilarity between selected features, and a locality bias; we refer to the original QPM paper \citep{norrenbrockQPMDiscreteOptimization2025} for the full formulation. After dense training, where the BLDD layer is an unrestricted linear layer $\boldsymbol{W} \in \mathbb{R}^{N_c \times N_f}$, the quadratic program restricts it to this binary, sparse assignment layer, and the adapter beneath it is then fine-tuned with the block held fixed. Before this sparse decision the selected features are standardised by fixed per-feature training-set statistics, inherited from the GLM-Saga sparse-linear layer \citep{wong2021glmsaga} and kept frozen during fine-tuning.
\section{Method}
\label{sec:method}

ProtoQPM is an interpretable adapter on a strictly frozen foundation model. It keeps the sparse, low-dimensional QPM decision layer of Section~\ref{sec:prelim} and the class-independent, spatially localised features of the DINO-QPM adapter \citep{zimmermann2026dino-qpm}, and adds prototype grounding and backbone alignment.

Figure~\ref{fig:method} gives an overview. A frozen backbone $\Phi$ embeds the input image into patch tokens in the backbone space $\mathcal{Z}$, which an MLP lifts to the feature space, $\boldsymbol{F} = \mathrm{MLP}(\boldsymbol{Z}) \in \mathbb{R}^{N_{\mathrm{patch}} \times N_f}$. To stop the adapter from drifting away from this representation, our Conservation of Feature Similarity (CoFS) loss keeps the two spaces' pairwise patch-similarity structure aligned, $S(\mathcal{Z}) \approx S(\mathcal{F})$. Within $\mathcal{F}$ live $N_{\mathrm{prot}}$ prototypes $\boldsymbol{P} = \{\boldsymbol{p}_i\}_{i=1}^{N_{\mathrm{prot}}}$, and each patch is scored by $a_{in} = \mathrm{ReLU}(\mathrm{Sim}(\boldsymbol{p}_i, \boldsymbol{F}_n))$. We max-pool this map into the feature vector $f_i = \max_n a_{in}$, $\boldsymbol{f} \in \mathbb{R}^{N_{\mathrm{prot}}}$, and restrict the map itself to its above-mean support (\emph{above-mean masking}), $\tilde{a}_{in} = a_{in}\,\mathbf{1}[a_{in} \ge \mu_i]$ with $\mu_i$ the prototype's mean response over that image's patches, so that what is shown is focused, removing prototype base activation; since $\max_n a_{in} \ge \mu_i$, the pooled score is unchanged by the mask. The vector $\boldsymbol{f}$ feeds the sparse decision layer exactly as in QPM. There, the BLDD layer selects a small, low-dimensional subset of the prototypes and assigns a few to each class, giving global, class-independent decisions. Because the selectable units are now the $N_{\mathrm{prot}}$ prototypes, not QPM's $N_f$ feature dimensions, we write $N_{\mathrm{prot}}^{*}$ for the number selected and $N_{\mathrm{prot}}^{c}$ for those assigned to each class. Finally, where DINO-QPM leaves its interpretable units as average-pooled directions, ProtoQPM projects every prototype onto its most similar training patch in $\mathcal{F}$, turning each into a real, inspectable example. The inherited feature standardisation (Section~\ref{sec:prelim}) stays frozen during fine-tuning, since retraining it under the grounded adapter collapses the projected model (Appendix~\ref{app:normalisation}).

\subsection{Prototype Grounding Loss} %
\label{sec:method-rpl}
A prototype can be replaced by its nearest training patch at no accuracy cost only if it already lies close to one; we encourage this during training with a loss over $\mathcal{Q}_{\mathcal{B}} \subset \mathcal{Q}$, the patch embeddings of the current batch, where $\mathcal{Q} \subset \mathcal{F}$ is the set of all training patch embeddings,
\begin{equation}
  \mathcal{L}_{\mathrm{PG}} = -\frac{1}{|\mathcal{W}|}\sum_{i\in\mathcal{W}} \tau \log\!\!\sum_{\boldsymbol{q}\in\mathcal{Q}_{\mathcal{B}}} \exp\!\bigg(\frac{\mathrm{Sim}(\boldsymbol{p}_i, \mathrm{sg}[\boldsymbol{q}])}{\tau}\bigg),
  \label{eq:pg}
\end{equation}
where $\mathrm{sg}[\cdot]$ stops the gradient so only prototypes move toward patches, the temperature $\tau$ softens the per-prototype maximum over patches into a log-sum-exp, and $\mathcal{W}$ is the set of the $\lceil \kappa N_{\mathrm{prot}}^{*}\rceil$ selected prototypes for which this soft maximum is lowest, those farthest from the batch patches; $\kappa \in (0,1]$ controls to what degree the hardest-to-ground prototypes drive the loss. Minimising $\mathcal{L}_{\mathrm{PG}}$ pulls each prototype toward its most similar patch. Tying prototypes to real patches is not new: ProtoPNet and ProtoPool both pair the projection step with cluster and separation costs \citep{chenThisLooksThat2019, rymarczyk2022protopool}. Those costs act on the representation, pulling patches toward the prototypes their class uses, whereas $\mathcal{L}_{\mathrm{PG}}$ moves only the prototypes, toward any patch, and concentrates on the hardest to ground. 

\subsection{Conservation of Feature Similarity} %
\label{sec:method-cofs}
We keep the interpretable adapter faithful to its frozen backbone instead of letting the MLP drift to a representation that discards the backbone's structure. The \textit{Conservation of Feature Similarity} loss (CoFS) drives the adapter's feature space to reproduce the backbone's self-similarity structure, $S(\mathcal{F}) \approx S(\mathcal{Z})$. In feature space this keeps the adapter's patch geometry from collapsing: without conservation the cloud contracts onto a few dominant directions and loses the backbone's foreground/background separability, both preserved with CoFS (Appendix~\ref{app:cofs-qualitative}, Figures~\ref{fig:cofs-pca} and~\ref{fig:cofs-pca-bg}). For two patches $i$ and $j$ in a batch, let $\Delta_{ij} = S(\mathcal{F})_{ij} - S(\mathcal{Z})_{ij} = \mathrm{Sim}(\boldsymbol{F}_i, \boldsymbol{F}_j) - \mathrm{Sim}(\boldsymbol{Z}_i, \boldsymbol{Z}_j)$ be the adapter-minus-backbone similarity gap. CoFS penalises this gap, averaged over a set $\Pi$ of within-batch patch pairs,
\begin{equation}
  \mathcal{L}_{\mathrm{CoFS}} = \frac{1}{|\Pi|}\sum_{(i,j)\in\Pi} \big|\Delta_{ij}\big|.
  \label{eq:cofs}
\end{equation}

By default $\Pi$ is every unordered pair of distinct patches ($i < j$) in the batch, conserving the full self-similarity structure. Appendix~\ref{app:cofs-variants} examines two cheaper alternatives: subsampling a uniform random fraction $\eta$ of the pairs is an unbiased estimate that matches full conservation while reducing training time, whereas a selective ranking that conserves only the most class-conflating pairs trades some projected accuracy for more simulable prototypes. Conserving a teacher's pairwise-similarity structure is not new: similarity-preserving and relational knowledge distillation match a teacher's Gram matrix to transfer relational structure \citep{tung2019similarity, park2019relational}, representational similarity analysis compares representations through such matrices rather than their coordinates \citep{kriegeskorte2008rsa}, and DINOv3's Gram anchoring applies the idea at the patch level to keep dense features from degrading \citep{simeoniDINOv32025}. Those settings distil or repair a representation; here the backbone is frozen and deployed, so conservation is a faithfulness constraint on the space the explanation is drawn from.

\subsection{Training Pipeline}
\label{sec:method-pipeline}
Our training pipeline adapts the three-stage QPM schedule (dense training, quadratic-program selection, then fine-tuning) and adds prototype projection. In the dense stage the adapter is trained on classification alone, $\mathcal{L}_{\text{dense}} = \mathcal{L}_{\mathrm{CE}}$; unlike QPM we drop the feature-diversity loss $\mathcal{L}_{\mathrm{div}}$, which gave no consistent benefit in our setting. The quadratic program then selects the $N_{\mathrm{prot}}^{*}$ prototypes and assigns a few of them to each class. In the fine-tuning stage the adapter is retrained under this fixed sparse assignment, now adding our two new objectives, prototype grounding (Eq.~\ref{eq:pg}) and backbone alignment (Eq.~\ref{eq:cofs}), on top of cross-entropy: $\mathcal{L}_{\text{fine-tune}} = \mathcal{L}_{\mathrm{CE}} + \lambda_{\mathrm{PG}}\,\mathcal{L}_{\mathrm{PG}} + \lambda_{\mathrm{CoFS}}\,\mathcal{L}_{\mathrm{CoFS}}$. Finally, a projection step replaces every prototype with its nearest patch over the whole training set, $\boldsymbol{p}_i \leftarrow \arg\max_{\boldsymbol{q} \in \mathcal{Q}} \mathrm{Sim}(\boldsymbol{p}_i, \boldsymbol{q})$, turning each interpretable unit into a concrete example.

\section{Experiments}

\begin{table*}[t]
  \centering
  \setlength{\tabcolsep}{0.8mm}
  \renewcommand{\arraystretch}{1.1}
  \small
  \begin{tabular}{l c c ccc ccc ccccc}
    \toprule
    \multirow{2}{*}{Method} & \multirow{2}{*}{Prot.} & \multirow{2}{*}{\shortstack{Froz.\\ Backbone}} & \multicolumn{3}{c}{\# Prot./Feat. $\downarrow$} & \multicolumn{3}{c}{\shortstack{\# Prot./Feat.\\ per Class $\downarrow$}} & \multicolumn{5}{c}{Accuracy $\uparrow$} \\
    \cmidrule(lr){4-6} \cmidrule(lr){7-9} \cmidrule(lr){10-14}
     & & & CUB & Cars & INet & CUB & Cars & INet & CUB & Cars & Dogs & Airc.\ & INet \\
    \midrule
    Linear Probe & \xmark & \cmark & 768 & 768 & 768 & 768 & 768 & 768 & 89.7 & 91.3 & 86.9 & 72.0 & 81.1 \\
    DINO-QPM & \xmark & \cmark & \textbf{50} & \textbf{50} & \textbf{50} & \textbf{5} & \textbf{5} & \textbf{5} & \textbf{90.2} & \textbf{93.7} & \textbf{88.3} & \textbf{87.6} & \textbf{84.4} \\
    \midrule
    ProtoPNet~\citep{chenThisLooksThat2019} & \cmark & \xmark & 1000 & 980 & 5000 & \textbf{5} & \textbf{5} & \textbf{5} & 88.2$^\dagger$~(87.7) & 86.8$^\dagger$~(84.3) & -- & -- & -- \\
    ComFe~\citep{mannix2024comfe} & \cmark & \cmark & 1205 & 1179 & 6005 & \underline{6} & \underline{6} & \underline{6} & 88.3$^\star$~(86.3) & \underline{92.6}$^\star$~(93.9) & -- & 81.1$^\star$ & \textbf{85.6}$^\star$ \\
    PRISM~\citep{prism2025} & \cmark & \xmark & 2000 & -- & 10000 & 10 & -- & 10 & 87.8$^{\star\ddagger}$ & -- & 86.1$^\star$ & -- & -- \\
    ProtoNonParam~\citep{zhuInterpretableImageClassification2025} & \cmark & \xmark & 1000 & 980 & 5000 & \textbf{5} & \textbf{5} & \textbf{5} & \textbf{90.8}$^\dagger$~(89.7) & \textbf{93.6}$^\dagger$~(93.4) & -- & -- & -- \\
    ProtoPool~\citep{rymarczyk2022protopool} & \cmark & \xmark & 202 & \underline{195} & -- & 202 & 195 & -- & \underline{89.9}$^\dagger$~(74.6) & --~(88.5) & -- & -- & -- \\
    \rowcolor{oursrow}\textbf{ProtoQPM (Ours)} & \cmark & \cmark & \textbf{100} & \textbf{100} & \textbf{100} & \textbf{5} & \textbf{5} & \textbf{5} & 88.7 & 90.3 & \underline{86.9} & 81.0 & 82.4 \\
    \rowcolor{oursrow}\textbf{ProtoQPM (Ours)} & \cmark & \cmark & \underline{200} & 200 & \underline{200} & \underline{6} & \underline{6} & \underline{6} & 89.1 & 91.1 & \underline{86.9} & \underline{81.5} & 81.5 \\
    \rowcolor{oursrow}\textbf{Unprojected ProtoQPM (Ours)} & \cmark & \cmark & \underline{200} & 200 & \underline{200} & \underline{6} & \underline{6} & \underline{6} & 89.5 & 91.6 & \textbf{87.6} & \textbf{82.6} & \underline{83.4} \\
    \bottomrule
  \end{tabular}%
  \caption{\textbf{Accuracy and model complexity.} Accuracy (\%) per dataset, with prototype/feature counts (\# Prot./Feat.) overall and per class. All methods use DINOv2-B/14; PRISM's starred values are on CLIP ViT-B/16 and its daggered ($^\ddagger$) CUB accuracy on uncropped images, so Appendices~\ref{app:uncrop-cub} and~\ref{app:insertion-deletion} compare like for like against its published numbers (its code is unreleased). For prior work, complexity and starred ($^\star$) accuracies come from the method's own paper, daggered ($^\dagger$) ones from \citet{zhuInterpretableImageClassification2025}, whom the ProtoPNet and ProtoPool rows follow; parenthesised values are our reproduction. ProtoPool's published CUB accuracy did not reproduce. Froz.\ Backbone marks a frozen backbone; Prot.\ and the rule mark prototype (\cmark) vs non-prototypical (\xmark) methods. Best per column within each group in bold, second best underlined. DINO-QPM is \citet{zimmermann2026dino-qpm}.}
  \label{tab:main}
\end{table*}
\label{sec:experiments}

\subsection{Experimental Setup}
\label{sec:setup}
We evaluate on four fine-grained benchmarks, CUB-200-2011 \citep{wahCaltechUCSDBirds2002011Dataset2011}, Stanford Cars \citep{krause3DObjectRepresentations2013}, Stanford Dogs \citep{khosla2011stanforddogs}, and FGVC-Aircraft \citep{maji2013fgvc}, and on large-scale ImageNet-1k \citep{deng2009imagenet}, reporting top-1 accuracy on the standard validation split. On CUB-200-2011 we crop to the provided bounding boxes, following common practice in the prototype literature \citep{chenThisLooksThat2019, mannix2024comfe, zhuInterpretableImageClassification2025}, although our method does not require it (Appendix~\ref{app:uncrop-cub}).
Unless stated otherwise, the backbone is DINOv2-B/14 with register tokens, and we average over $5$ seeds ($3$ on ImageNet, due to computation constraints). Hyperparameters and computing infrastructure are detailed in Appendix~\ref{app:implementation}.

\subsection{Metrics}
\label{sec:metrics}
Alongside top-1 accuracy we report four interpretability metrics: three established measures, CKA, class-independence, and structural grounding \citep{norrenbrockQPMDiscreteOptimization2025}, and our Simulability, which we define here.

\paragraph{Simulability.} Simulability adapts the classical \emph{simulatability} desideratum \citep{doshivelez2017rigorous, lipton2018mythos, hasebansal2020evaluating} into a scalable proxy: how predictable a prototype's activations are from perceived visual similarity, judged by a human-aligned reference (previewed qualitatively in Figure~\ref{fig:variants}). We stand in for the human with an \emph{independent} reference backbone that simply looks at the image, DINOv3 \citep{simeoniDINOv32025}; self-supervised DINO features are a well-supported, if imperfect, proxy for human visual similarity \citep{muttenthaler2023human, fu2023dreamsim}, not as ground truth but as a reference held constant across every prototype (Appendix~\ref{app:simulability}); its verdicts are unchanged under a more directly human-aligned perceptual reference, DreamSim (Appendix~\ref{app:simul-refs}), and its ranking holds under the non-DINO SigLIP\,2 (Table~\ref{tab:simul-siglip}). For each prototype, over a set $\mathcal{M}$ of patches, we take the Spearman rank correlation between its raw activation on each patch and that patch's reference-backbone similarity to its most-activating patch,
\begin{equation}
  \rho_i = \operatorname{Spearman}_{j\in\mathcal{M}}\big(\mathrm{Sim}(\boldsymbol{p}_i, \boldsymbol{F}_j),\; S(\mathcal{Z}^{\mathrm{ref}})_{j j^\star}\big),
  \label{eq:simu-rho}
\end{equation}
where $\mathcal{M}$ samples $1\%$ of the training patches across activation levels, $j^\star$ is the prototype's most-activating patch, and $\mathcal{Z}^{\mathrm{ref}}$ the reference space; non-prototypical models are scored by taking each selected feature's plain activation value in place of the prototype similarity. Simulability averages this correlation over the selected prototypes,
\begin{equation}
  \mathrm{Simulability} = \frac{1}{N_{\mathrm{prot}}^{*}}\sum_{i=1}^{N_{\mathrm{prot}}^{*}} \rho_i.
  \label{eq:simu}
\end{equation}
A high value means the prototype fires where the reference judges patches visually similar, so an observer could anticipate it from appearance; near zero or below, its firing is unrelated to perceived similarity and hard to predict.

We measure backbone alignment with CKA \citep{kornblith2019similarityneuralnetworkrepresentations}: the linear kernel (LCKA) on the fine-grained datasets and a magnitude-invariant cosine kernel at ImageNet, where linear CKA is magnitude-dominated at thousand-class breadth (Appendix~\ref{app:imagenet-scale}). We also report the established class-independence (CI) \citep{norrenbrockQSENNQuantizedSelfExplaining2024, norrenbrockQPMDiscreteOptimization2025}, a metric of feature generality that captures whether interpretable units act as single-class detectors or generalise across classes; we detail both in Appendices~\ref{app:lcka} and~\ref{app:class-independence}. We further report \emph{structural grounding} (distinct from the prototype \underline{\smash{grounding}} loss): whether the classes sharing prototypes are the genuinely similar ones, comparing the decision layer's implied class similarity against one built from the CUB-200-2011 annotations (Appendix~\ref{app:structural-grounding}).

LCKA scores the adapter \emph{space} against the model's own frozen backbone, while Simulability scores the individual \emph{units} read out of it against an independent reference. In particular, LCKA cannot register grounding at all, since it never sees the prototype vectors. ProtoQPM's two losses act on these objects in turn, $\mathcal{L}_{\mathrm{CoFS}}$ on the space and prototype grounding on the units (Appendices~\ref{app:lcka} and~\ref{app:simulability}). A random-patch baseline separates Simulability's two origins: agreement inherited from a globally aligned space, which any real patch obtains there, and prototype-local agreement acquired by the prototypes themselves (the residual). In ProtoQPM, CoFS makes the space simulable, setting the level any real patch reaches, and $\mathcal{L}_{\mathrm{PG}}$ makes the prototypes simulable within it (Appendix~\ref{app:simul-decomp}).

\subsection{Results}
\label{sec:results}

Table~\ref{tab:main} reports accuracy and model complexity. ProtoQPM stays competitive with the interpretable prototype classifiers while using far fewer prototypes. We report two operating points: at ($N_{\mathrm{prot}}^{*}{=}100$, $N_{\mathrm{prot}}^{c}{=}5$) it selects just 100, each shared across a variety of classes, against the 1000 or more of the per-class methods that bind every prototype to one; ($N_{\mathrm{prot}}^{*}{=}200$, $N_{\mathrm{prot}}^{c}{=}6$) matches ProtoPool's pool and ComFe's per-class count; the budget ablation (Appendix~\ref{app:feature-budget}) shows both sit on an accuracy plateau. Table~\ref{tab:interp} reports the interpretability metrics, both overviewed in Figure~\ref{fig:radar}: ProtoQPM leads the prototype methods on backbone alignment (LCKA) and Simulability, clearly so at $\lambda_{\mathrm{CoFS}}{=}10$, stays highly class-independent (on par with ProtoNonParam), and matches DINO-QPM on structural grounding. 

ProtoNonParam is weakly aligned yet markedly simulable, and the linear probe, aligned by construction, is among the least simulable; ProtoQPM alone scores highly on both (Appendix~\ref{app:simul-decomp}), the two mechanisms differing visibly in feature space (Appendix~\ref{app:simul-mechanism}); under the human alignment reinforced DreamSim reference the Simulability lead over ProtoNonParam more than doubles (Appendix~\ref{app:simul-refs}). Prototype grounding makes the distinction concrete: projection leaves LCKA untouched yet lifts Simulability substantially, changing only the units. On class-independence, ComFe and ProtoPNet drop far lower at the per-prototype minimum, their per-class prototypes acting as single-class detectors. Structural grounding is the sharpest separation: it rewards cross-class prototype sharing, so the block-diagonal ComFe and ProtoNonParam score near zero. ProtoQPM is also leading in training efficiency: it trains in minutes within $8$\,GB of memory, the competitors in hours to a full day (Appendix~\ref{app:training-cost}).

\begin{table*}[t]
  \centering
  \setlength{\tabcolsep}{1mm}
  \renewcommand{\arraystretch}{1.1}
  \small
  \begin{tabular}{l c cc c cc cc}
    \toprule
    \multirow{2}{*}{Method} & \multirow{2}{*}{\shortstack{Proj.\\ Prot.}} & \multicolumn{2}{c}{Class-Independence\ $\uparrow$} & \multirow{2}{*}{\shortstack{SG\\ (CUB) $\uparrow$}} & \multicolumn{2}{c}{LCKA $\uparrow$} & \multicolumn{2}{c}{Simul.\ $\uparrow$} \\
    \cmidrule(lr){3-4} \cmidrule(lr){6-7} \cmidrule(lr){8-9}
     & & CUB & Cars & & CUB & Cars & CUB & Cars \\
    \midrule
    Linear Probe & \xmark & \textbf{99.2}~(98.9) & \textbf{99.1}~(98.5) & 11.7 & \textbf{100.0} & \textbf{100.0} & 35.8 & 32.6 \\
    DINO-QPM~\citep{zimmermann2026dino-qpm} & \xmark & \textbf{94.3}~(91.8) & \textbf{93.7}~(90.7) & \textbf{42.8} & 27.2 & 20.3 & \textbf{39.1} & \textbf{44.8} \\
    \midrule
    ProtoPNet~\citep{chenThisLooksThat2019, zhuInterpretableImageClassification2025} & \cmark & 75.3~(27.0) & \textbf{93.6}~(71.5) & -0.4 & 19.8 & 17.2 & 37.2 & 28.7 \\
    ComFe~\citep{mannix2024comfe} & \xmark & 77.5~(0.1) & 74.6~(0.1) & 0.0 & --$^\dagger$ & --$^\dagger$ & 54.9 & 35.5 \\
    ProtoNonParam~\citep{zhuInterpretableImageClassification2025} & \xmark & \textbf{98.6}~(97.2) & \textbf{98.9}~(97.5) & 0.0 & 50.8 & 60.1 & 64.9 & 67.4 \\
    ProtoPool~\citep{rymarczyk2022protopool, zhuInterpretableImageClassification2025} & \cmark & \textbf{97.8}~(94.5) & \textbf{97.8}~(96.0) & 0.4 & 41.7 & 26.7 & 50.6 & 48.4 \\
    \rowcolor{oursrow}\textbf{ProtoQPM (Ours) $(N_{\mathrm{prot}}^{*}{=}200,\, N_{\mathrm{prot}}^{c}{=}6)$, $\lambda_{\mathrm{CoFS}}{=}10$} & \cmark & \textbf{98.0}~(96.9) & \textbf{97.7}~(96.1) & \underline{43.6} & \textbf{87.7} & \textbf{89.3} & \textbf{81.3} & \textbf{79.2} \\
    \rowcolor{oursrow}\textbf{ProtoQPM (Ours) $(N_{\mathrm{prot}}^{*}{=}200,\, N_{\mathrm{prot}}^{c}{=}6)$} & \cmark & \textbf{98.1}~(97.3) & \textbf{97.7}~(96.1) & \underline{43.6} & \underline{81.4} & \underline{67.2} & \underline{67.9} & \underline{68.1} \\
    \rowcolor{oursrow}\textbf{Unprojected ProtoQPM (Ours) $(N_{\mathrm{prot}}^{*}{=}200,\, N_{\mathrm{prot}}^{c}{=}6)$} & \xmark & \textbf{98.2}~(97.7) & \textbf{97.6}~(96.0) & \underline{43.6} & \underline{81.4} & \underline{67.2} & 52.5 & 54.1 \\
    \rowcolor{oursrow}\textbf{ProtoQPM (Ours) $(N_{\mathrm{prot}}^{*}{=}100,\, N_{\mathrm{prot}}^{c}{=}5)$} & \cmark & \textbf{97.9}~(97.2) & \textbf{97.2}~(95.2) & \textbf{49.7} & 77.5 & 60.4 & 67.6 & 65.3 \\
    \bottomrule
  \end{tabular}%
  \caption{\textbf{Interpretability metrics on DINOv2-B/14.} Class-independence (CI, mean with the per-prototype minimum in parentheses), structural grounding, backbone alignment (LCKA), and Simulability; Proj. Prot.\ marks patch-grounded units. The horizontal rule separates non-prototypical methods (Linear Probe, DINO-QPM) from the prototype-based methods. Within each group the best per column is bold and the second best underlined, except that CI is bold for every genuinely class-independent method whose per-prototype minimum is above $50$ (a high mean alone can hide single-class-detector prototypes). $^\dagger$Comfe has no task-adapted representation for LCKA to score (Appendix~\ref{app:lcka}). At $\lambda_{\mathrm{CoFS}}{=}10$ projected accuracy is $88.2$ on CUB-200-2011 and $90.2$ on Stanford Cars, about a point below the $\lambda_{\mathrm{CoFS}}{=}1$ operating point of Table~\ref{tab:main}.}
  \label{tab:interp}
\end{table*}

\begin{figure}[t]
  \centering
  \includegraphics[width=0.49\columnwidth]{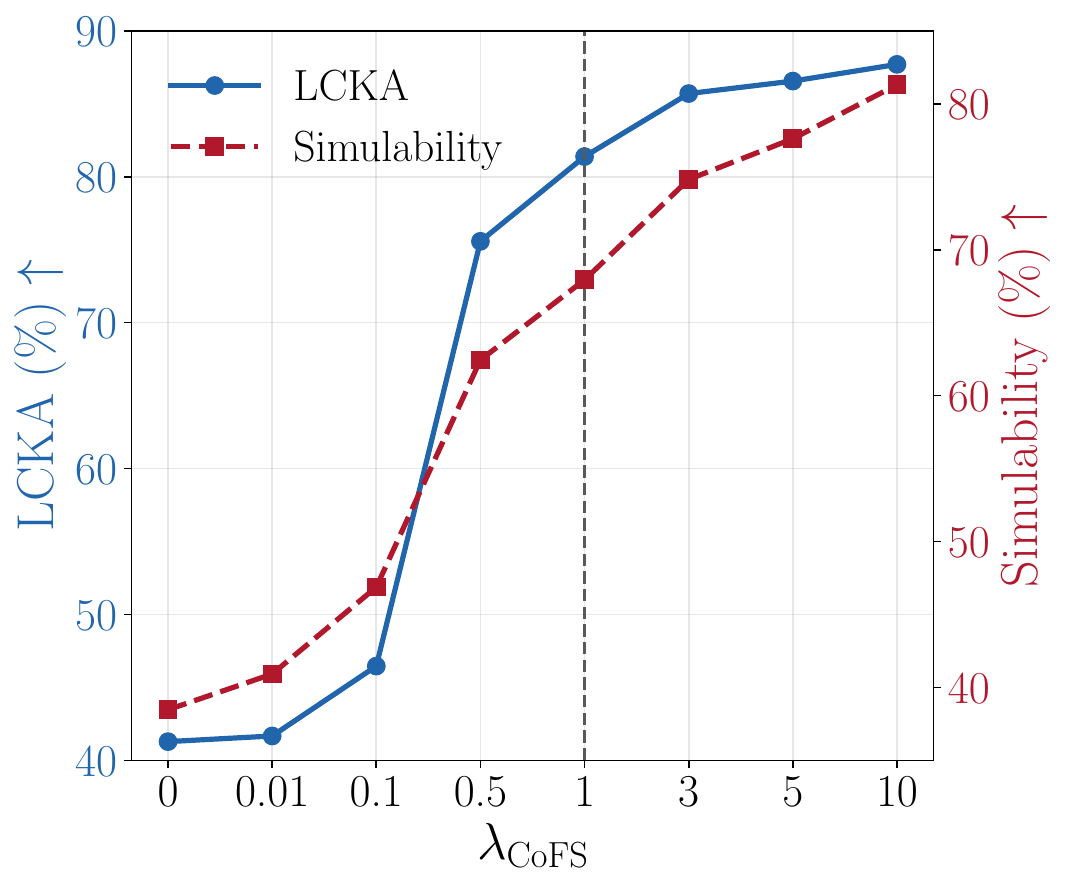}\hfill
  \includegraphics[width=0.49\columnwidth]{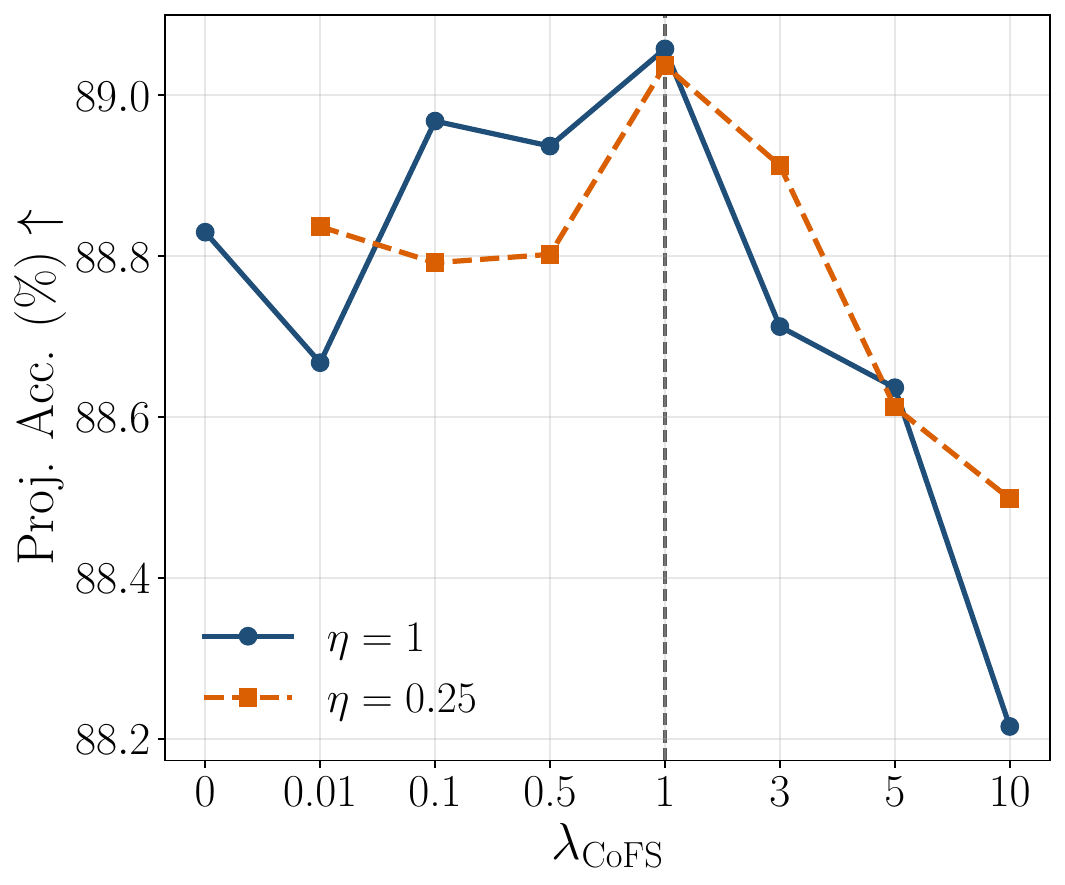}
  \caption{\textbf{CoFS conservation weight (CUB-200-2011).} Left: backbone alignment (LCKA, left axis) and Simulability (right axis) against $\lambda_{\mathrm{CoFS}}$. Right: projected accuracy against $\lambda_{\mathrm{CoFS}}$ at full ($\eta = 1$) and quarter ($\eta = 0.25$) conservation. The dashed line marks the operating point $\lambda_{\mathrm{CoFS}} = 1$; $\lambda_{\mathrm{CoFS}} = 0$ is no conservation.}
  \label{fig:cofs-lambda}
\end{figure}

\begin{figure}[!t]
  \centering
  \includegraphics[width=0.9\linewidth]{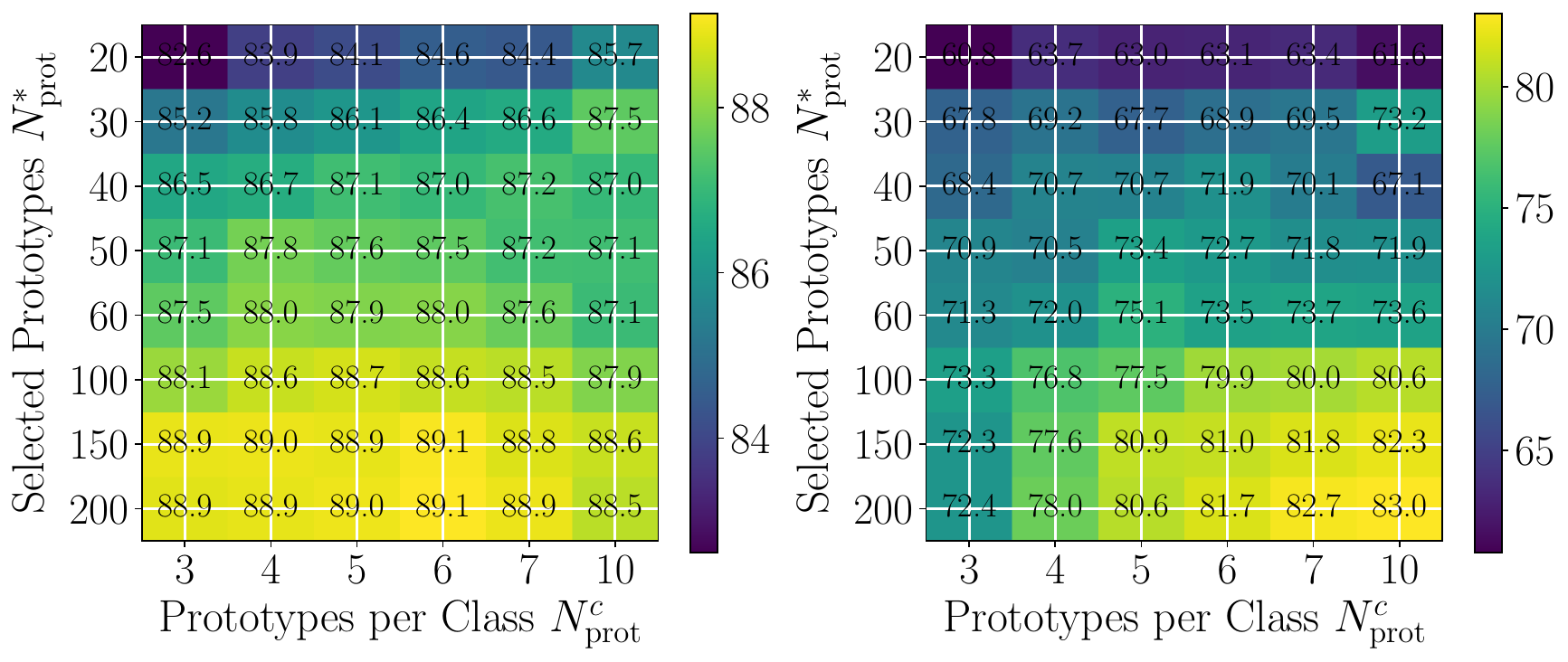}%
  \caption{\textbf{Prototype-budget ablation (CUB-200-2011).} Projected accuracy (left) and backbone alignment (LCKA, right) across the prototype budget ($N_{\mathrm{prot}}^{*}$ rows, $N_{\mathrm{prot}}^{c}$ columns); brighter is higher. Fine-tune accuracy, Simulability, spatial diversity and the Stanford Cars counterparts are in Appendix~\ref{app:feature-budget}.}
  \label{fig:ablation-budget}
\end{figure}

\begin{table}[t]
  \centering
  \small%
  \setlength{\tabcolsep}{4pt}
  \renewcommand{\arraystretch}{1.1}
  \begin{tabular}{l cccc}
    \toprule
    \multirow{2}{*}{Backbone} & \multicolumn{4}{c}{Accuracy $\uparrow$} \\
    \cmidrule(lr){2-5}
     & CUB & Cars & Dogs & Airc.\ \\
    \midrule
    DINOv2-S/14          & 85.8 & 84.4 & 81.5 & 75.2 \\
    DINOv2-B/14                & \textbf{89.1} & 91.1 & \underline{86.9} & 81.5 \\
    DINOv2-L/14          & 85.0 & 89.6 & 85.8 & \underline{81.7} \\
    \midrule
    DINOv3 ViT-B/16            & \underline{88.3} & \underline{93.3} & \textbf{87.4} & \textbf{87.0} \\
    SigLIP\,2                  & 78.8 & \textbf{93.5} & 81.0 & 80.5 \\
    I-JEPA ViT-H/14            & 60.8 & 38.9 & 79.2 & 56.6 \\
    \bottomrule
  \end{tabular}
  \caption{\textbf{ProtoQPM's projected accuracy (\%) across backbones.} Full metrics and results are in Appendix~\ref{app:qualitative}.}
  \label{tab:backbones}
\end{table}
Table~\ref{tab:backbones} reports ProtoQPM across frozen backbones, where it transfers readily: strong on the DINO family and low only on I-JEPA, which is weak across methods (Table~\ref{tab:backbone-ladder}). These numbers come from a single MLP configuration (ablated in Appendix~\ref{app:mlp}) tuned on DINOv2-B/14 and CUB-200-2011. ProtoQPM also scales unchanged to ImageNet-1k: projected top-1 accuracy stays on par with the linear probe and within a few points of DINO-QPM, and class-independence stays in the same regime as on the fine-grained datasets (Table~\ref{tab:imagenet-results}).

Three additional analyses are reported in the appendix. A cross-class part-consistency test finds that $53.0\%$ of ProtoQPM's prototypes peak on the same annotated part across classes, against at most $12.5\%$ for the other prototype methods (Appendix~\ref{app:part-consistency}). Paired $t$-tests confirm the gains over DINO-QPM (Appendix~\ref{app:paired-tests}). On the dermatology benchmark Fitzpatrick17k ProtoQPM exceeds the linear probe by $7.8$ points (Appendix~\ref{app:fitzpatrick}).

\subsection{Ablations}
\label{sec:ablations}

\paragraph{CoFS.} Figure~\ref{fig:cofs-lambda} shows that a larger $\lambda_{\mathrm{CoFS}}$ steadily raises backbone alignment (LCKA) and Simulability together at no cost to accuracy up to the chosen $\lambda_{\mathrm{CoFS}} = 1$, where accuracy peaks. Beyond it Simulability keeps rising, to ${\sim}81$ at $\lambda_{\mathrm{CoFS}} = 10$ and $(N_{\text{prot}}^{*}=200, N_{\text{prot}}^{c}=6)$ for under a point of accuracy. Per patch, this conservation leaves the adapter close to the backbone almost everywhere, drifting only on the small, class-discriminative regions it must reshape (Appendix~\ref{app:cofs-qualitative}, Figure~\ref{fig:cofs-drift}); globally, it keeps the backbone's feature geometry intact (Figures~\ref{fig:cofs-pca} and~\ref{fig:cofs-pca-bg}). Besides an existing spatial diversity trade-off, conservation is also cheap to estimate: subsampling a quarter of the patch pairs ($\eta = 0.25$) leaves the accuracy sweep unchanged (Figure~\ref{fig:cofs-lambda}, right); more on $\eta$ and the spatial diversity in Appendix~\ref{app:cofs-variants}.

\paragraph{Prototype grounding.} Table~\ref{tab:pg} isolates the grounding loss. Without it ($\lambda_{\mathrm{PG}} = 0$), projecting each prototype onto its nearest training patch costs over a point of accuracy on both CUB-200-2011 and Stanford Cars. With $\lambda_{\mathrm{PG}} = 1$ the prototypes are pulled toward real patches already during training, so projection barely changes accuracy: the gap more than halves while accuracy is also at its highest. Over-grounding ($\lambda_{\mathrm{PG}} = 10$) degrades both models and the temperature $\tau$ has only a mild effect; the full sweep is in Appendix~\ref{app:pg}.

\begin{table}[t]
  \centering
  \small
  \setlength{\tabcolsep}{6pt}
  \renewcommand{\arraystretch}{1.15}
  \begin{tabular}{l cc cc}
    \toprule
     & \multicolumn{2}{c}{CUB-200-2011} & \multicolumn{2}{c}{Stanford Cars} \\
    \cmidrule(lr){2-3}\cmidrule(lr){4-5}
     & Fine-tune & Projected & Fine-tune & Projected \\
    \midrule
    w/o $\mathcal{L}_{\mathrm{PG}}$ & 89.0\stdv{0.3} & 87.7\stdv{0.6} & 91.4\stdv{0.5} & 90.3\stdv{0.5} \\
    \rowcolor{oursrow}w/ $\mathcal{L}_{\mathrm{PG}}$ & \textbf{89.5}\stdv{0.3} & \textbf{89.1}\stdv{0.3} & \textbf{91.6}\stdv{0.3} & \textbf{91.1}\stdv{0.3} \\
    \bottomrule
  \end{tabular}
  \caption{\textbf{Grounding closes the projection gap.} Fine-tune vs.\ projected top-1 accuracy (\%) without and with $\mathcal{L}_{\mathrm{PG}}$. The full $\lambda_{\mathrm{PG}}$ sweep and $\tau$ ablation are in Figure~\ref{fig:pg} (Appendix~\ref{app:pg}).}
  \label{tab:pg}
\end{table} 

\paragraph{Prototype budget.} Figure~\ref{fig:ablation-budget} varies the selected prototypes $N_{\mathrm{prot}}^{*}$ and prototypes per class $N_{\mathrm{prot}}^{c}$ on CUB-200-2011. Projected accuracy rises with $N_{\mathrm{prot}}^{*}$ before saturating and is largely flat in $N_{\mathrm{prot}}^{c}$, while backbone alignment (LCKA) keeps rising with the budget. DINO-QPM shows no comparable budget dependence, its accuracy moving by $<\!1\%$ over a similar sweep \citep{zimmermann2026dino-qpm}. At least in this particular case, prototypical models appear to need more interpretable units than their feature-based counterparts. The analysis of fine-tune accuracy, Simulability, Stanford Cars and spatial diversity can be found in Appendix~\ref{app:feature-budget}. 

\section{Conclusion}
\label{sec:conclusion}
\label{sec:discussion}
We introduced ProtoQPM, a globally interpretable classifier on a strictly frozen vision foundation model. It grounds every prototype in a real training patch and shares class-independent, spatially diverse prototypes across classes, so the prototype count can fall below the number of classes without a notable accuracy loss, where prior methods stay at or above it. A similarity-conservation loss keeps its adapter markedly more faithful to the backbone than prior prototype classifiers, and yields the most simulable prototypes. Across four fine-grained benchmarks and ImageNet-1k it stays competitive and trains far more efficiently. Its accuracy cost against DINO-QPM, which we deem modest though dataset- and backbone-dependent, arises in the prototype mechanism in combination with the BLDD layer, and QPM's shared prototypes pay off only when classes share features; Appendix~\ref{app:limitations} discusses these limitations and the future work they motivate. Among the methods we compare, ProtoQPM alone combines competitive accuracy, patch grounding, global interpretability, and an adapter faithful to its frozen backbone.

\section*{Acknowledgments}
Financial support for this research was provided by the MWK of Lower Saxony through the LCIS (VWZN4704) project. Furthermore, funding was granted by the Deutsche Forschungsgemeinschaft (DFG) as part of Germany’s Excellence Strategy for the PhoenixD (EXC2122) and Quantum Frontiers (EXC2123) Clusters of Excellence, and by the European Union under grant agreement no.~101311180 -- DEEP-HEALTH.

\bibliography{aaai2027}

  \appendix
  \setcounter{figure}{0}\renewcommand{\thefigure}{A\arabic{figure}}
  \setcounter{table}{0}\renewcommand{\thetable}{A\arabic{table}}
  \setcounter{equation}{0}\renewcommand{\theequation}{A\arabic{equation}}
  \section*{Technical Appendix}
  \providecommand{\stdv}[1]{{\scriptsize$\,\pm$#1}}
\raggedbottom
\renewcommand{\topfraction}{0.9}
\renewcommand{\bottomfraction}{0.8}
\renewcommand{\textfraction}{0.07}
\renewcommand{\floatpagefraction}{0.75}
\renewcommand{\dbltopfraction}{0.92}
\renewcommand{\dblfloatpagefraction}{0.75}
\setcounter{topnumber}{4}
\setcounter{bottomnumber}{3}
\setcounter{totalnumber}{8}
\setcounter{dbltopnumber}{3}

\section{Implementation Details}
\label{app:implementation}
\label{app:infrastructure}
\paragraph{Model and training.} Unless stated otherwise, the backbone is DINOv2-B/14, and all DINOv2 variants use register tokens. The adapter MLP has two layers of width $2048$ with GELU activations, and the prototype layer holds $N_{\mathrm{prot}} = 512$ prototypes, of which the BLDD layer selects $N_{\mathrm{prot}}^{*}$ and assigns $N_{\mathrm{prot}}^{c}$ per class. We report two budgets throughout, $(200, 6)$ and $(100, 5)$, without designating either as the main one, so the method is not represented by a single operating point; results that name no budget use $(200, 6)$. Neither budget is tuned. $(200, 6)$ is chosen for comparability: $200$ matches ProtoPool's $202$-prototype pool, the only other method we compare that shares one pool across classes, and $6$ matches ComFe, the only other method on a strictly frozen backbone, so total complexity and the size of a single class explanation are both compared like for like. $(100, 5)$ is the compact end, fewer prototypes than classes. Training uses schedule-free AdamW \citep{defazioRoadLessScheduled2024} for $15$ dense and $15$ fine-tuning epochs at $224\times224$ resolution, with loss weights $\lambda_{\mathrm{PG}} = \lambda_{\mathrm{CoFS}} = 1$ as default $\lambda_{\mathrm{CoFS}} = 10$ used throughout the paper too, grounding temperature $\tau = 0.3$, worst-$k$ fraction $\kappa = 0.1$, and full pairwise conservation ($\eta = 1$; $\eta = 0.25$ on ImageNet-1k, Appendix~\ref{app:cofs-variants}). We average over $5$ seeds ($3$ on ImageNet, due to computation constraints) and report standard deviations in the supplementary. The dense stage trains with learning rate $10^{-3}$, weight decay $7\times10^{-4}$ and batch size $32$; the fine-tuning stage uses learning rate $5\times10^{-3}$, weight decay $8\times10^{-4}$ and batch size $16$. A dropout of $0.2$ is applied to the pooled prototype-score vector before the decision layer, while the adapter MLP itself uses none. Because the optimiser is schedule-free, no learning-rate schedule is applied. All hyperparameters were set once on CUB-200-2011 with DINOv2-B/14, on seeds outside the five reported, and kept for all other backbones and datasets.

\paragraph{Backbones.} We evaluate on DINOv2 with register tokens \citep{oquabDINOv2LearningRobust2024, darcetVisionTransformersNeed2024}, DINOv3 \citep{simeoniDINOv32025}, the SigLIP\,2 image encoder \citep{tschannenSigLIP2025}, and the I-JEPA encoder \citep{assranIJEPA2023}, all kept frozen, and study how ProtoQPM transfers across them.

\paragraph{Computing infrastructure.} All experiments ran on an internal SLURM-managed cluster of heterogeneous NVIDIA GPUs, spanning Pascal, Turing, Ampere (e.g.\ RTX~3090, RTX~A6000), and Ada Lovelace (e.g.\ RTX~4090, L40S) generations, in PyTorch~2.4.1 (CUDA~12.1) under Python~3.10. Because wall-clock is hardware-sensitive, the training-cost comparison (Appendix~\ref{app:training-cost}) was instead run for \emph{every} method on identical hardware: a single machine with one NVIDIA GeForce RTX~3090 (24\,GB), an Intel Core i9-11900K (8~cores, 16~threads), and 64\,GB of RAM, under openSUSE Leap~15.6.

\paragraph{Random seeds.} All multi-seed results average over the five seeds $\{2847391, 3748291, 5647382, 6190452, 9182736\}$, the first three of them on ImageNet-1k. We fix the seed for data ordering, augmentation, and parameter initialisation. Identical seeds reproduce our runs exactly only under a matching hardware and software stack: several GPU operations are nondeterministic across devices, drivers, and library versions, so small numerical differences are expected on other systems.

\section{Interpretability Metrics}
\label{app:metrics}
This appendix gives the full definitions of the interpretability metrics introduced in Section~\ref{sec:metrics} --- backbone alignment (LCKA, with its magnitude-invariant cosine variant), class-independence, and structural grounding --- and adds spatial diversity ($\mathrm{SD}@5$), which we report only here. Simulability has a section of its own (Appendix~\ref{app:simulability}).

\subsection{Spatial Diversity ($\mathrm{SD}@5$)}
\label{app:spatial-diversity}
Spatial diversity asks whether the prototypes a class relies on localise to distinct image regions instead of collapsing onto the same one. Let $\mathcal{K}$ be the $k$ top classifier-weighted prototypes of a class. Prototype $d$ peaks at patch $\arg\max_{n} \mathrm{Sim}(\boldsymbol{p}_d, \boldsymbol{F}_n)$, and
\begin{equation}
  \mathrm{SD}@k = \frac{1}{k}\,\Big|\big\{\, \arg\max_{n} \mathrm{Sim}(\boldsymbol{p}_d, \boldsymbol{F}_n) : d \in \mathcal{K}\,\big\}\Big|,
  \label{eq:sd}
\end{equation}
the fraction of distinct peak patches (averaged over images), ranging in $[\tfrac{1}{k}, 1]$: $1$ means all $k$ prototypes localise to different patches and $1/k$ that they collapse onto one. We inherit only the $@k$ notation from QPM's $\mathrm{SID}@5$ score \citep{norrenbrockQPMDiscreteOptimization2025} and report $k=5$. Higher $\mathrm{SD}@5$ is not automatically better: several prototypes attending one region can encode distinct reasons instead of redundancy, so we read it as spatial spread, not a quantity to maximise. Spatial diversity is a descriptive property, so we report it in the appendix, not in the main comparison: across the prototype budget (Figure~\ref{fig:budget-diversity}) and against the conservation weight (Figure~\ref{fig:cofs-tradeoff}).

\subsection{Backbone Alignment (CKA)}
\label{app:lcka}
We report backbone alignment with Centered Kernel Alignment (CKA) \citep{kornblith2019similarityneuralnetworkrepresentations}, which measures how much of the frozen backbone's representational geometry the interpretable adapter preserves. Over a batch of $M$ patch tokens, let $\boldsymbol{A} \in \mathbb{R}^{M \times N_f}$ collect the adapter features and $\boldsymbol{B} \in \mathbb{R}^{M \times D}$ the frozen backbone embeddings, each column mean-centred. Linear CKA (LCKA) is
\begin{equation}
  \mathrm{LCKA}(\boldsymbol{A}, \boldsymbol{B}) = \frac{\lVert \boldsymbol{B}^{\top}\boldsymbol{A}\rVert_F^2}{\lVert \boldsymbol{A}^{\top}\boldsymbol{A}\rVert_F \, \lVert \boldsymbol{B}^{\top}\boldsymbol{B}\rVert_F},
  \label{eq:lcka}
\end{equation}
which is invariant to orthogonal transforms and isotropic scaling and lies in $[0, 1]$: $1$ means the adapter reproduces the backbone's pairwise patch-similarity structure exactly, $0$ that it discards it. We report this between the adapter feature space $\mathcal{F}$ and the frozen backbone space $\mathcal{Z}$; at ImageNet scale, where a full pass is infeasible, we estimate it over a random subsample of $50{,}000$ training images. 

\paragraph{Methods that do not adapt the representation.} LCKA presumes that the representation it scores is one the model has adapted; conserving a representation one never modifies is free. Two of the methods we compare leave the frozen patch representation untouched, so their LCKA is $1$ (reported as $100$) by construction: the linear probe reuses the backbone features directly, and ComFe never re-embeds patches, its decoder refining only its own queries. We report the value for the linear probe, where it captures the underlying representation used directly for classification. We omit it for ComFe, which does not transform the patch representation for classification at all: that work is outsourced into its head, whose class prototypes are themselves vectors in the frozen space $\mathcal{Z}$. LCKA scores the representation, not the units read out of it, so here it would report only that the space was left as it was, and not what the measure is for: how faithfully a representation adapted to the task still reflects the backbone's perception of how inputs relate to one another.

Linear CKA (Eq.~\ref{eq:lcka}) is invariant to a single global rescaling of a feature space but not to \emph{per-patch} magnitude variation: two patch sets with identical pairwise \emph{directions} but different per-patch norms score below $1$. This matters because the semantic structure of these deep representation spaces is largely angular: on the near-hyperspherical geometry of learned vision-transformer features, direction carries the meaning and magnitude far less, so cosine similarity is the standard measure for representations and prototypes alike \citep{mettes2019hyperspherical, wangisola2020hypersphere, chen2020simclr, wang2017normface}. The CKA kernel matched to this angular geometry, which our cosine $\mathcal{L}_{\mathrm{CoFS}}$ also conserves, is therefore the \emph{cosine kernel}, a natural counterpart to the linear and RBF kernels of the original CKA formulation \citep{kornblith2019similarityneuralnetworkrepresentations}: $\ell_2$-normalise each patch row of $\boldsymbol{A}$ and $\boldsymbol{B}$ before Eq.~\ref{eq:lcka}, so the linear kernel evaluated on the unit-norm rows is exactly a cosine kernel. On CUB, where we measure both, the two kernels agree on the ordering, both placing ProtoQPM's conserved adapter far above the DINO-QPM baseline (Table~\ref{tab:cosine-cka}), though their absolute levels differ, so at fine-grained scale the choice is immaterial and we report the standard linear LCKA there; they diverge at large scale, which we analyse in Appendix~\ref{app:imagenet-scale}.

\subsection{Class-Independence}
\label{app:class-independence}
Class-independence (CI) is an established metric of feature generality for globally interpretable classifiers \citep{norrenbrockQSENNQuantizedSelfExplaining2024, norrenbrockQPMDiscreteOptimization2025}: it measures whether an interpretable unit encodes a general or a class-specific concept, a direct proxy for the general, shared prototypes ProtoQPM targets. We use the formulation as restated in the DINO-QPM appendix \citep{zimmermann2026dino-qpm}. Let $f^{d}_{x}$ denote the score of selected unit $d$ on training image $x \in \mathcal{X}_{\mathrm{train}}$, the corresponding entry of the pooled feature vector $\boldsymbol{f}$ (a prototype score for ProtoQPM, a selected feature dimension for a non-prototypical model such as DINO-QPM). Following \citet{norrenbrockQPMDiscreteOptimization2025}, the scores are first shifted so their per-unit minimum over the training set is zero,
\begin{equation}
  f^{d}_{x,\mathrm{norm}} = f^{d}_{x} - f^{d}_{\min}, \qquad f^{d}_{\min} = \min_{x' \in \mathcal{X}_{\mathrm{train}}} f^{d}_{x'} .
  \label{eq:ci-norm}
\end{equation}
With the label indicator $l^{c}_{x} = 1$ if image $x$ belongs to class $c$ and $0$ otherwise, the class focus $\phi^{cd}$, how strongly unit $d$ concentrates on a class $c \in \mathcal{C}$, is the share of that unit's total activation mass the class carries,
\begin{equation}
  \phi^{cd} = \frac{\sum_{x \in \mathcal{X}_{\mathrm{train}}} l^{c}_{x}\, f^{d}_{x,\mathrm{norm}}}{\sum_{x \in \mathcal{X}_{\mathrm{train}}} f^{d}_{x,\mathrm{norm}}}, \qquad \forall\, c \in \mathcal{C} .
  \label{eq:ci-focus}
\end{equation}
Taking for each unit the class it focuses on most strongly and averaging over the $N_{\mathrm{prot}}^{*}$ selected prototypes gives the class-dependence; class-independence is its complement to $1$,
\begin{equation}
  \mathrm{CI} = 1 - \frac{1}{N_{\mathrm{prot}}^{*}} \sum_{d=1}^{N_{\mathrm{prot}}^{*}} \max_{c \in \mathcal{C}}\, \phi^{cd} .
  \label{eq:class-independence}
\end{equation}
A unit that fires for a single class has $\max_{c} \phi^{cd} = 1$ and contributes nothing, whereas one spread evenly over all classes has $\max_{c} \phi^{cd} = 1/N_c$, so $\mathrm{CI} \to 1 - 1/N_c$; higher $\mathrm{CI}$ marks more general, class-shared prototypes. Because this mean can hide a few single-class units behind many general ones, we also report the per-prototype minimum, $\mathrm{CI}_{\min} = 1 - \max_{d} \max_{c}\, \phi^{cd}$, the generality of the least-general selected prototype. Mean class-independence is saturated among the methods that share prototypes, but this minimum separates them: it is $0.1$ for ComFe, a prototype bound to one class, against $97$ for ProtoQPM (Table~\ref{tab:interp}). A non-prototypical model such as DINO-QPM is scored identically over its $N_f^{*}$ selected feature dimensions, matching the plain-feature treatment used for Simulability (Appendix~\ref{app:simulability}).

\subsection{Structural Grounding}
\label{app:structural-grounding}
Structural grounding checks whether the decision layer's implied class relationships recover true class similarity: classes that are genuinely similar should be represented alike. From the decision matrix $\boldsymbol{W}$ (rows indexed by class), we read a model class similarity as the cosine between class weight rows,
\begin{equation}
  S^{\mathrm{mod}}_{ij} = \frac{\boldsymbol{W}_{i} \cdot \boldsymbol{W}_{j}}{\lVert \boldsymbol{W}_{i} \rVert\, \lVert \boldsymbol{W}_{j} \rVert},
  \label{eq:sg-model-sim}
\end{equation}
so two classes are similar precisely when they share prototypes. We compare it to a ground-truth class similarity $S^{\mathrm{gt}}$ (from CUB part/attribute annotations), restrict to the set $\mathcal{T}_{K}$ of the $K = 25$ most similar class pairs under $S^{\mathrm{gt}}$, following \citet{norrenbrockQPMDiscreteOptimization2025}, and report the share of that similarity the decision layer recovers,
\begin{equation}
  \mathrm{SG} = \frac{\sum_{(i,j) \in \mathcal{T}_{K}} S^{\mathrm{mod}}_{ij}}{\sum_{(i,j) \in \mathcal{T}_{K}} S^{\mathrm{gt}}_{ij}} .
  \label{eq:structural-grounding}
\end{equation}
A block-diagonal prototype head assigns every prototype to one class, so distinct classes share no prototypes, $S^{\mathrm{mod}}_{ij} = 0$ for $i \neq j$, and $\mathrm{SG} = 0$ identically: such a model cannot even express that two classes are related. Only a shared, class-independent decision (the QPM family, \citealp{norrenbrockQPMDiscreteOptimization2025}) can. Structural Grounding only reads $\boldsymbol{W}$, so it is invariant to prototype projection, and needs a ground-truth class similarity: the CUB attributes, and human labels on Stanford Cars (make, body type) and FGVC-Aircraft (family, manufacturer).

\paragraph{Beyond CUB-200-2011.} The human-label similarities are built per class pair. On Stanford Cars a pair scores $0.5$ for the same make plus $0.5$ for the same body type, both read from the class name (the $15$ of $196$ classes whose name states no body type score on the make only). On FGVC-Aircraft a pair scores $1$ for the same family, $0.5$ for the same manufacturer only, and $0$ otherwise. Table~\ref{tab:sg-datasets} extends structural grounding to Stanford Cars and FGVC-Aircraft with these human labels. ProtoQPM's structural grounding is positive on all three datasets. The class-bound prototype methods share no prototypes, so their structural grounding is $0$ by construction, and ProtoPool reaches only $0.4$ to $0.6$. The prototype-free DINO-QPM is on par on CUB-200-2011 and Stanford Cars and higher on FGVC-Aircraft.

\begin{table}[t]
  \centering
  \small
  \setlength{\tabcolsep}{3pt}
  \begin{tabular}{l ccc}
    \toprule
    Method & CUB & Cars & Airc.\ \\
    \midrule
    DINO-QPM & 42.8\stdv{5.4} & 29.7\stdv{2.0} & \textbf{46.5}\stdv{3.1} \\
    \midrule
    Class-bound prototype methods & 0.0 & 0.0 & -- \\
    ProtoPool & 0.4\stdv{0.1} & 0.6\stdv{0.2} & -- \\
    \rowcolor{oursrow}ProtoQPM (Ours), $(200, 6)$ & 43.6\stdv{5.4} & 30.4\stdv{2.6} & 32.5\stdv{4.2} \\
    \rowcolor{oursrow}ProtoQPM (Ours), $(100, 5)$ & \textbf{49.7}\stdv{7.0} & \textbf{36.5}\stdv{2.4} & 40.6\stdv{3.4} \\
    \bottomrule
  \end{tabular}
  \caption{\textbf{Structural grounding beyond CUB-200-2011.} Mean $\pm$ standard deviation over five seeds. Ground-truth class similarity from human labels: attributes on CUB-200-2011, make and body type on Stanford Cars, family and manufacturer on FGVC-Aircraft. The competitors were run on CUB-200-2011 and Stanford Cars only.}
  \label{tab:sg-datasets}
\end{table}

\section{CoFS Variants}
\label{app:cofs-variants}
This appendix first completes the conservation-weight ablation of the main text with its spatial-diversity side (Figure~\ref{fig:cofs-tradeoff}), then studies two alternatives to all-pairs conservation: random pair subsampling, a cheaper unbiased estimate, and selective pair ranking, which trades accuracy for prototype Simulability.

\subsection{Conservation Weight and Spatial Diversity}
\label{app:cofs-tradeoff}
The main text ablates the conservation weight $\lambda_{\mathrm{CoFS}}$ (Figure~\ref{fig:cofs-lambda}), where a larger $\lambda_{\mathrm{CoFS}}$ lifts backbone alignment (LCKA) and Simulability together at no cost to accuracy up to $\lambda_{\mathrm{CoFS}} = 1$. We attribute this to the following mechanism. CoFS conserves the frozen backbone's pairwise patch-similarity geometry inside the adapter, so a larger $\lambda_{\mathrm{CoFS}}$ keeps the adapter space close to that geometry and raises LCKA almost by construction. Because that backbone geometry is itself a strong proxy for perceived visual similarity, the property the independent reference measures, prototypes read out of the conserved space fire where patches are genuinely visually similar, so Simulability rises together with LCKA. As we further detail in Appendix~\ref{app:simulability}, aligning the general space structure to the frozen backbone and combining this with our $\mathcal{L}_{\mathrm{PG}}$ implies the formation of prototype-locally sensible structure.

\begin{figure}[t]
  \centering
  \includegraphics[width=0.49\linewidth]{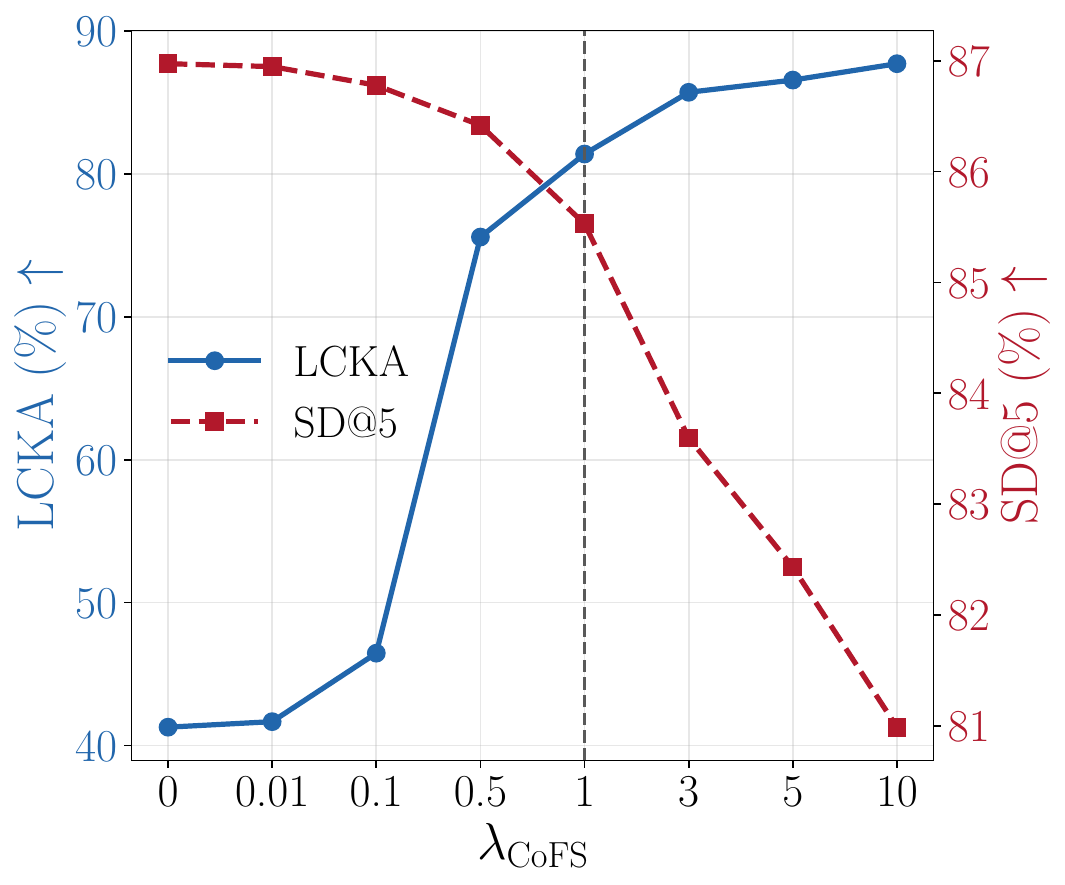}\hfill
  \includegraphics[width=0.49\linewidth]{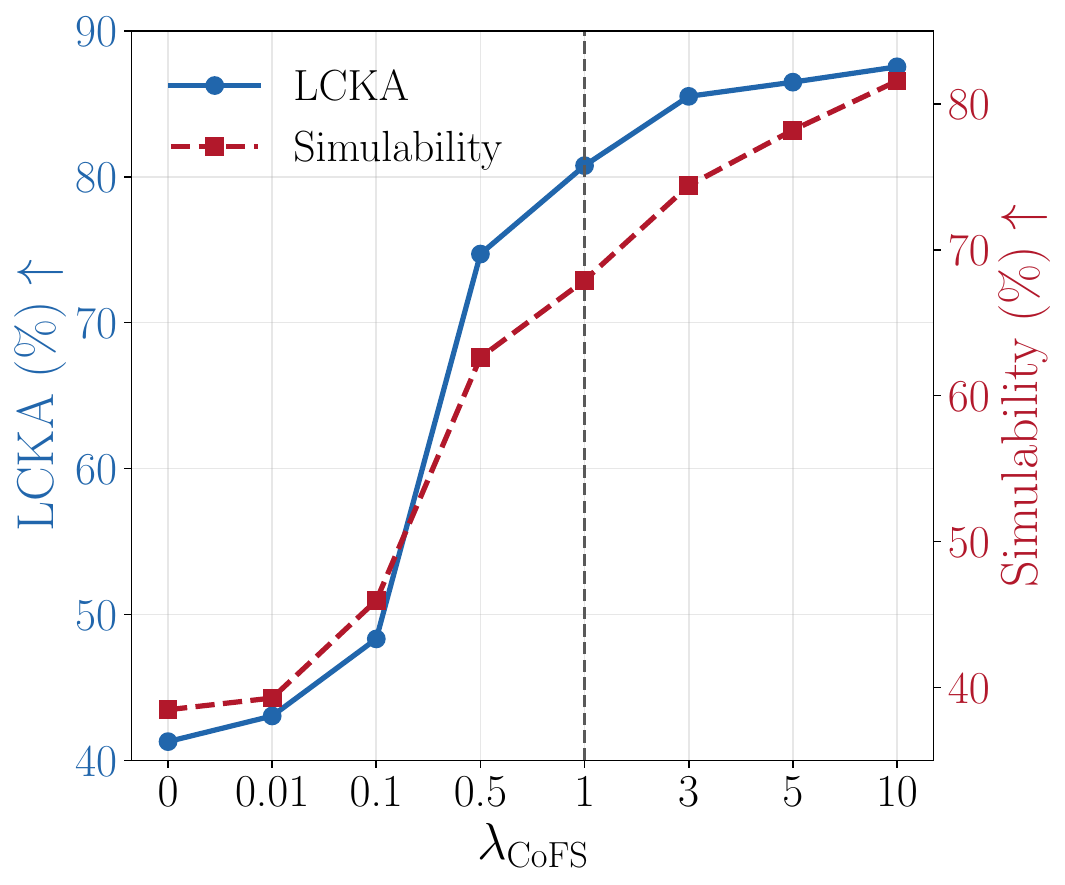}
  \caption{\textbf{Ablating $\lambda_{\mathrm{CoFS}}$ (CUB-200-2011).} Left: backbone alignment (LCKA, left axis) against spatial diversity (SD@5, right axis) at full conservation ($\eta = 1$). Right: LCKA (left axis) and Simulability (right axis) under quarter random-pair subsampling ($\eta = 0.25$), the companion to the $\eta = 1$ sweep of Figure~\ref{fig:cofs-lambda}. The dashed line marks the operating point $\lambda_{\mathrm{CoFS}} = 1$.}
  \label{fig:cofs-tradeoff}
\end{figure}

The trade-off appears in spatial diversity (Figure~\ref{fig:cofs-tradeoff}): SD@5 falls as $\lambda_{\mathrm{CoFS}}$ rises. Relaxing conservation instead frees the adapter to reshape the space and spread the selected directions across more spatially distinct regions, buying diversity at the cost of drifting from the backbone (lower LCKA) and from perceived similarity (lower Simulability). Lower diversity here is not necessarily worse. A single patch can carry several distinct meanings, so prototypes that peak on the same patch can still separate along different directions of its representation, encoding different reasons instead of duplicating one. Keeping the adapter faithful to the backbone's rich similarity geometry helps preserve those distinct directions at a shared location, so a low SD@5 under strong alignment need not mean the prototypes are redundant, and can instead mark a genuinely informative region. 

Beyond the operating point, Simulability keeps climbing with $\lambda_{\mathrm{CoFS}}$, reaching ${\sim}81$ at $\lambda_{\mathrm{CoFS}} = 10$ against ${\sim}68$ at $\lambda_{\mathrm{CoFS}} = 1$ for under a point of projected accuracy ($89.1 \to 88.2$; Figure~\ref{fig:cofs-lambda}). 

\subsection{Random Pair Subsampling}
\begin{figure*}[!t]
  \centering
  \includegraphics[width=\textwidth]{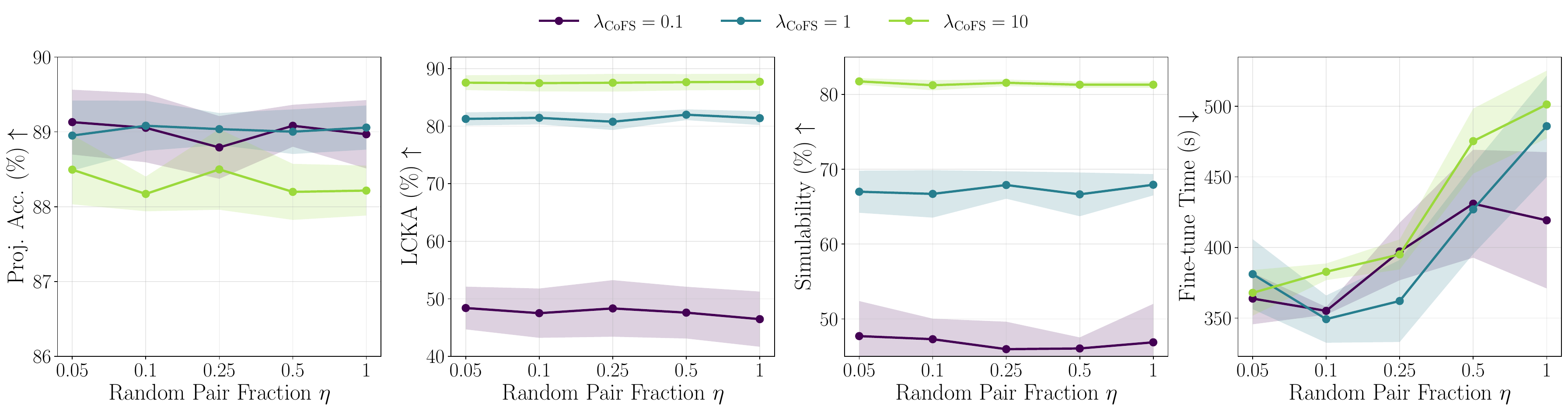}
  \caption{\textbf{Random pair subsampling (CUB-200-2011).} Projected accuracy, LCKA, and Simulability against the random pair fraction $\eta$, one line per conservation weight $\lambda_{\mathrm{CoFS}} > 0$: every metric is flat along $\eta$ at every weight. Right: median fine-tune time against $\eta$, one line per $\lambda_{\mathrm{CoFS}}$, which falls as the subsample shrinks. Shaded bands are $\pm 1$ standard deviation.}
  \label{fig:cofs-eta}
\end{figure*}

Because the number of pairs grows quadratically with the batch's patch count, evaluating $\mathcal{L}_{\mathrm{CoFS}}$ (Eq.~\ref{eq:cofs}) over every pair can be costly. We can instead take $\Pi$ to be a uniform random fraction $\eta$ of all pairs, resampled each batch; this is an unbiased estimate of the all-pairs objective, with $\eta = 1$ recovering it exactly. The right panel of Figure~\ref{fig:cofs-tradeoff} recomputes this LCKA and Simulability sweep under quarter random-pair subsampling ($\eta = 0.25$): it is indistinguishable from the all-pairs sweep of Figure~\ref{fig:cofs-lambda}, so the whole alignment--Simulability curve, is available at a quarter of the conservation pairs. Figure~\ref{fig:cofs-eta} sweeps $\eta$ at each conservation weight. Every quality metric is flat along $\eta$: projected accuracy, LCKA, and Simulability are unchanged from all pairs ($\eta = 1$) down to a twentieth of them ($\eta = 0.05$) at every $\lambda_{\mathrm{CoFS}}$, confirming that the random subsample is a low-variance estimate of the all-pairs objective. The subsample is also markedly cheaper in training time (right): median fine-tune time falls from $488$\,s at $\eta = 1$ to $356$\,s at $\eta = 0.1$, a ${\sim}27\%$ reduction, so the pair budget can be cut sharply at no measurable quality cost. We use full conservation ($\eta = 1$) in the main model, trading the available saving for exactness. On ImageNet the main model instead uses $\eta = 0.25$, taking the fine-tune saving at scale since sampling leaves quality unchanged (all-pairs conservation runs there too, only slower): comparing an $\eta = 1$ against an $\eta = 0.25$ fine-tune run, the sampling reduces fine-tune time by roughly $1.5\times$ (about a third, ${\sim}5$--$6$\,h per seed on DINOv2-B/14).

\subsection{Selective Pair Ranking}
The main model conserves the similarity of every patch pair (Eq.~\ref{eq:cofs}). We also explored a selective variant, swept at $(200, 10)$, that spends the conservation budget only on the pairs where drift is most harmful, prioritising them with a ranking matrix. Let $y_i$ be the label of the image patch $i$ belongs to, write $\mathrm{Sim}(\boldsymbol{p}, \boldsymbol{F}_i)$ for patch $i$'s similarity to prototype $\boldsymbol{p}$, with $\hat{p}_i = \arg\max_{\boldsymbol{p}\in\boldsymbol{P}} \mathrm{Sim}(\boldsymbol{p}, \boldsymbol{F}_i)$ its top prototype; as CoFS is applied in fine-tuning, $\boldsymbol{P}$ is the set of $N_{\mathrm{prot}}^{*}$ selected prototypes. Each pair is scored by
\begin{equation}
  \begin{split}
    R_{ij} ={} & \max_{\boldsymbol{p}\,\in\,\mathcal{A}_n(ij)} \mathrm{Sim}(\boldsymbol{p}, \boldsymbol{F}_i)\,\mathrm{Sim}(\boldsymbol{p}, \boldsymbol{F}_j)\\
               & {}\cdot \Delta_{ij}\big(1 - \mathbf{1}[y_i = y_j]\big),
  \end{split}
  \label{eq:cofs-rank}
\end{equation}
where $\mathbf{1}[\cdot]$ is the indicator function, $\mathcal{A}_n(i)$ is the set of patch $i$'s $n$ most similar prototypes, and $\mathcal{A}_n(ij) = \mathcal{A}_n(i) \cap \mathcal{A}_n(j)$. The maximum runs over the prototypes the two patches share in these sets and is $0$ when they share none, so it folds in both the shared-prototype requirement and how strongly the pair jointly drives that prototype, which we write $\hat{p}_{ij}$. For large $n$ (here $n > 10$) we replace this joint maximum by $\mathrm{Sim}(\hat{p}_i, \boldsymbol{F}_i)\,\mathrm{Sim}(\hat{p}_j, \boldsymbol{F}_j)$, the product of each patch's strongest similarity, which upper-bounds it, and bucket the pair by $\hat{p}_i$, removing the per-pair maximisation. The parameter $n$ relaxes how strictly the two patches must agree: for $n = 1$, $\mathcal{A}_1(i) = \{\hat{p}_i\}$ and $R_{ij}$ is non-zero only when the patches share their top prototype ($\hat{p}_i = \hat{p}_j$). We keep only the pairs with $R_{ij} > 0$: different-class patches that share a top-$n$ prototype and that the adapter has pulled closer than the backbone ($\Delta_{ij} > 0$), the drift that would let a prototype conflate the two classes. We group these by their shared prototype $\hat{p}_{ij}$ and, for each prototype, keep the top fraction $\varphi$ of them by $R_{ij}$; their union forms the selection $\mathcal{R}$, and the variant averages $|\Delta_{ij}|$ over $\mathcal{R}$.

\begin{figure}[!t]
  \centering
  \includegraphics[width=\linewidth]{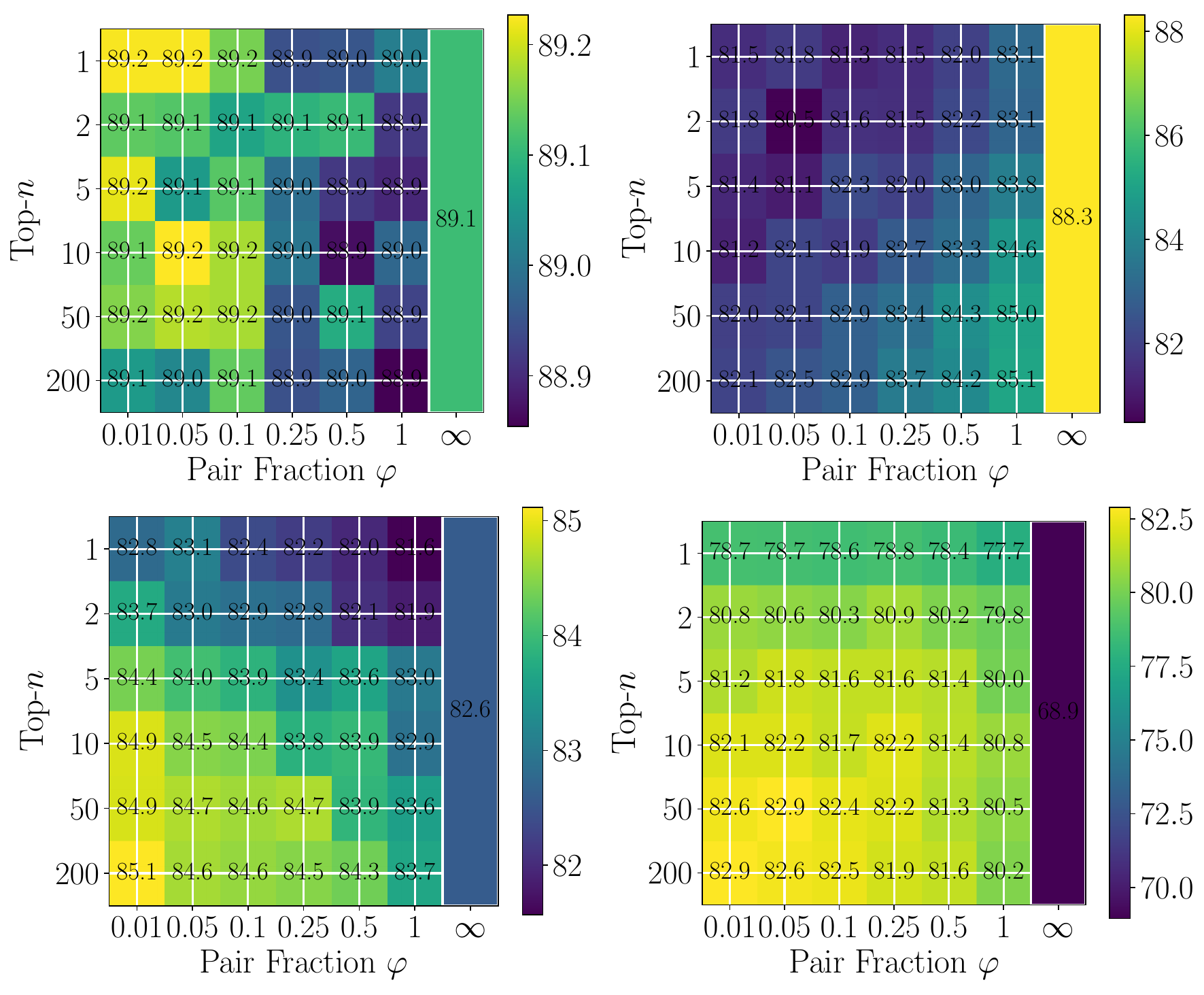}
  \caption{\textbf{Selective pair ranking (CUB-200-2011).} Fine-tune accuracy (top left), projected accuracy (top right), LCKA (bottom left), and Simulability (bottom right) across the per-prototype fraction $\varphi$ (columns) and the top-$n$ relaxation (rows); the $\infty$ column is full all-pairs conservation. Runs are at $N_{\mathrm{prot}}^{*}=200$, $N_{\mathrm{prot}}^{c}=10$. Brighter is higher.}
  \label{fig:cofs-kn}
\end{figure}

Across a sweep of the per-prototype fraction $\varphi$ and the top-$n$ relaxation (at $\lambda_{\mathrm{CoFS}} = 1$), every selective configuration underperforms full all-pairs conservation on projected accuracy, which rises monotonically as the selection is relaxed toward all pairs ($\varphi \to 1$, $n \to N_{\mathrm{prot}}^{*}$); the unrestricted all-pairs limit (the $\infty$ column in Figure~\ref{fig:cofs-kn}) is best on projected accuracy on both datasets, with backbone alignment (LCKA) comparable across configurations ($\infty \approx 82.6$, within the $81.6$--$85.1$ spread of the selective cells). Simulability, however, runs the other way, and reveals a lever on the accuracy--Simulability trade-off. After projection, the selective configurations make the grounded prototypes markedly more simulable than full conservation: the $\infty$ column is the \emph{lowest} in the Simulability panel (${\sim}69$), against ${\sim}80$ for the selective cells. Selecting which pairs to conserve, instead of conserving all, thus spends a few points of projected accuracy to make the interpretable, patch-grounded prototypes substantially more predictable. 

\subsection{Visualising Feature Conservation}
\label{app:cofs-qualitative}
\begin{figure*}[p]
  \centering
  \includegraphics[width=\linewidth]{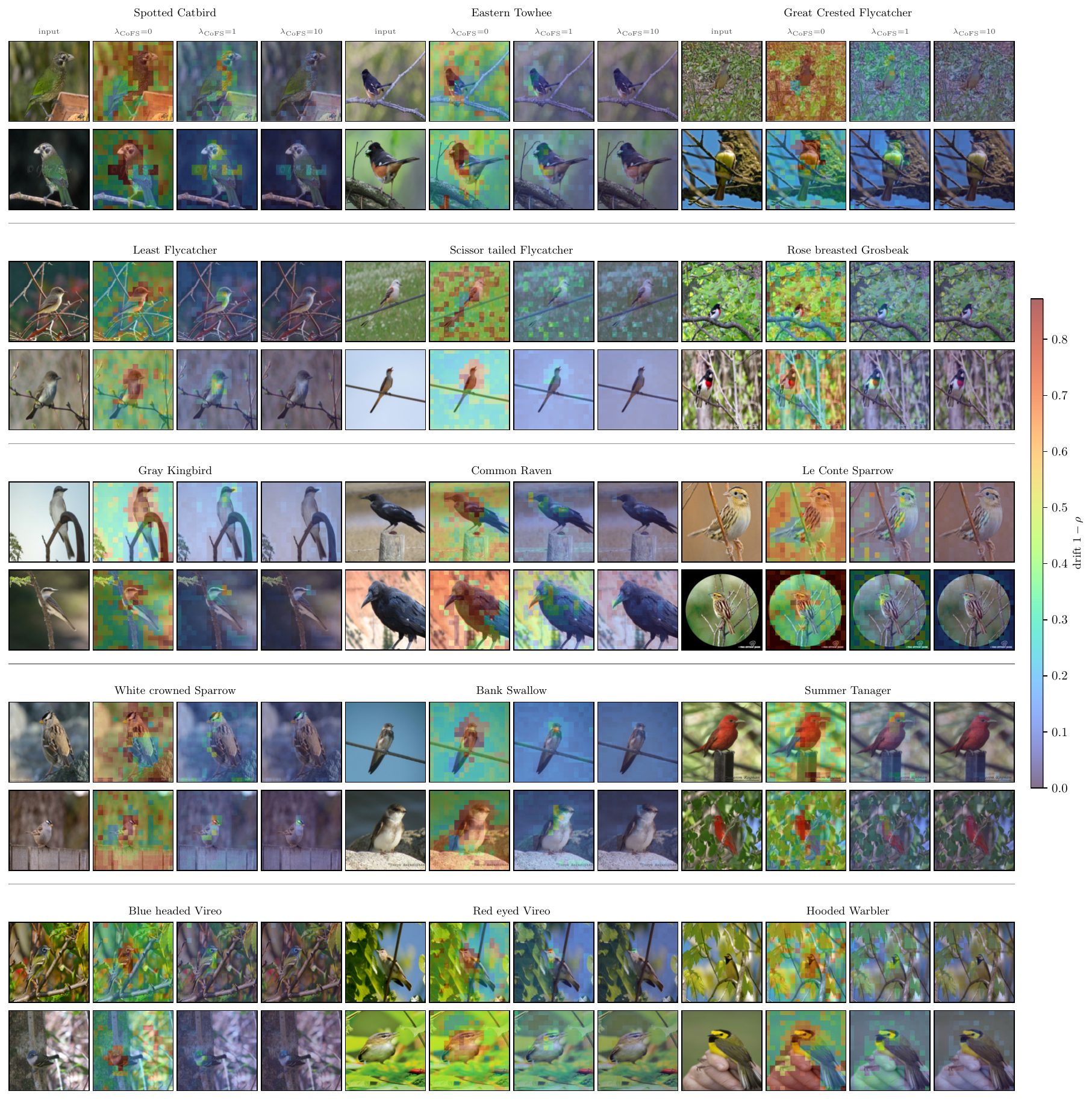}
  \caption{\textbf{Feature drift with and without CoFS (CUB-200-2011).} Fifteen randomly selected classes, two samples each; within each block the columns are, left to right, the input image and its per-patch drift under three conservation strengths, $\lambda_{\mathrm{CoFS}} = 0$ (no conservation), $\lambda_{\mathrm{CoFS}} = 1$ and $\lambda_{\mathrm{CoFS}} = 10$. \emph{Relational feature drift} at a patch is $1-\rho$, where $\rho$ is the Pearson correlation between that patch's profile of cosine similarities to a fixed reference set of $1{,}500$ patches (sampled from $120$ images) computed in the frozen backbone's feature space and the same profile computed in the fine-tuned adapter's space. Bright patches are those whose neighbourhood-similarity structure has moved far from the backbone; dark patches are left essentially as the backbone represented them. Without CoFS the adapter drifts strongly and broadly, across background and bird alike; at $\lambda_{\mathrm{CoFS}} = 1$ it stays close to the backbone almost everywhere and drifts only on the small, class-discriminative regions it must reshape, preserving the backbone's general feature geometry while still adapting where classification requires; and at $\lambda_{\mathrm{CoFS}} = 10$ it barely departs from the backbone anywhere, only reshaping where absolutely necessary.}
  \label{fig:cofs-drift}
\end{figure*}

The conservation objective is easiest to read directly in feature space. Figure~\ref{fig:cofs-drift} visualises, per patch, how far the fine-tuned representation has drifted from the frozen backbone across conservation strengths, on a random sample of CUB-200-2011 classes. Without conservation the adapter reshapes the representation broadly, over background and bird alike; at the operating point ($\lambda_{\mathrm{CoFS}} = 1$) it stays close to the backbone almost everywhere and moves only on the discriminative regions the classifier must adapt; and under strong conservation ($\lambda_{\mathrm{CoFS}} = 10$) it barely drifts anywhere. This is the per-image, spatial counterpart of the aggregate backbone-alignment gap that LCKA (Appendix~\ref{app:lcka}) measures.

\begin{figure*}[p]
  \centering
  \includegraphics[width=\linewidth]{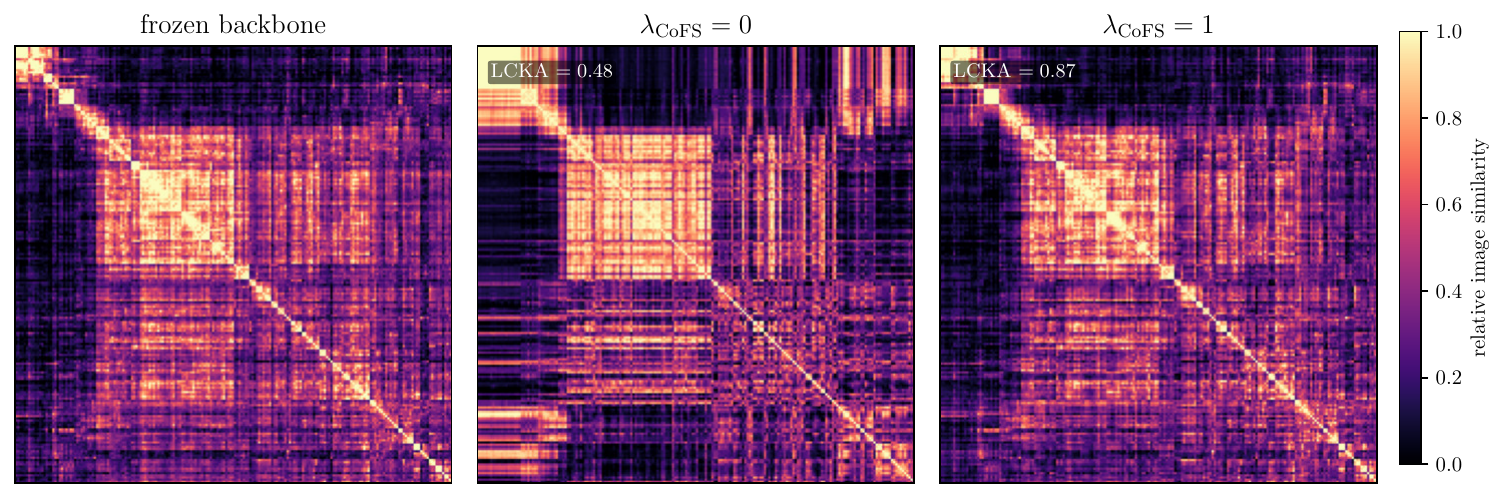}
  \caption{\textbf{Representational similarity, backbone-geometry lens (CUB-200-2011).} Each panel is the matrix of pairwise cosine similarities between the mean-pooled patch features of the same $200$ randomly drawn images, for the frozen backbone (left), the model fine-tuned without conservation ($\lambda_{\mathrm{CoFS}} = 0$, middle), and with it ($\lambda_{\mathrm{CoFS}} = 1$, right). Rows and columns are ordered once, by hierarchical (Ward) clustering of the \emph{frozen backbone's} similarities, and that single order is applied to all three panels, so bright off-diagonal blocks mark groups of images the backbone considers mutually similar. $\lambda_{\mathrm{CoFS}} = 1$ reproduces the backbone's block structure almost exactly, whereas $\lambda_{\mathrm{CoFS}} = 0$ scrambles it, with several images collapsing to resemble everything (the bright streaks). This is the structural, per-matrix view of the backbone alignment that LCKA (annotated per panel; Appendix~\ref{app:lcka}) summarises as one number. }
  \label{fig:rsm-a}

  \vspace{1.2em}
  \includegraphics[width=\linewidth]{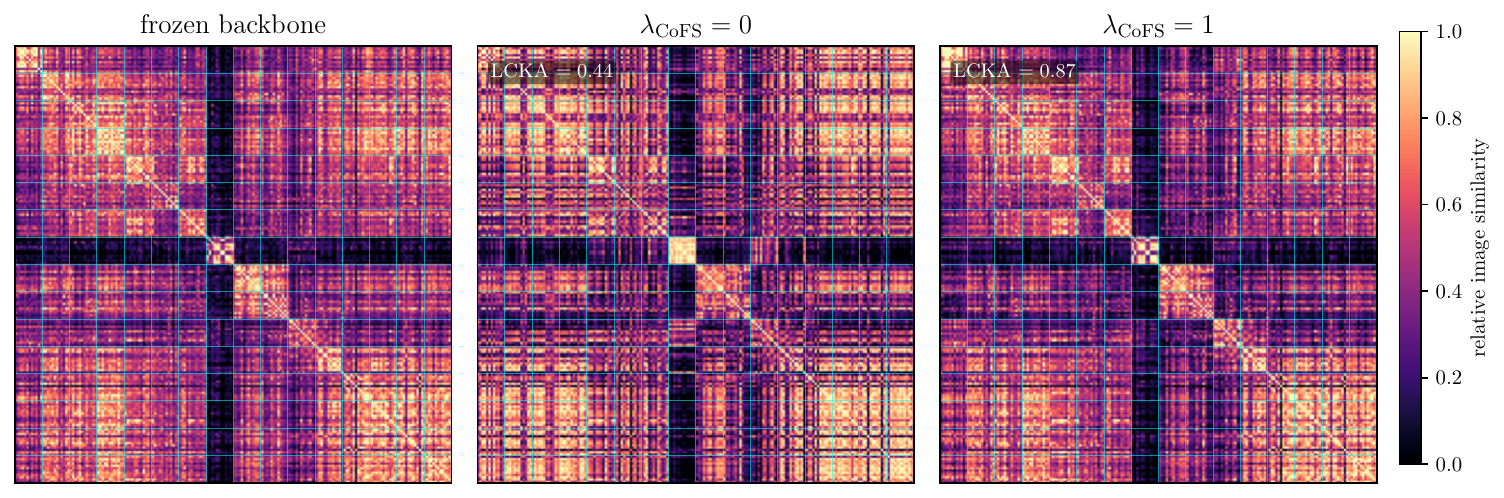}
  \caption{\textbf{Representational similarity, class-coherence lens (CUB-200-2011).} Each panel is the matrix of pairwise cosine similarities between the mean-pooled patch features of $16$ randomly selected classes with $12$ random images each, for the frozen backbone (left), $\lambda_{\mathrm{CoFS}} = 0$ (middle) and $\lambda_{\mathrm{CoFS}} = 1$ (right). Rows and columns are ordered by class (cyan lines mark class boundaries), so the on-diagonal blocks are semantic: a sharp bright block means images of one class stay mutually more similar than images of different classes. $\lambda_{\mathrm{CoFS}} = 1$ keeps these class blocks crisp, matching the backbone, whereas $\lambda_{\mathrm{CoFS}} = 0$ blurs them and leaks similarity off-diagonal, so within-class coherence in feature space degrades without conservation. LCKA between each fine-tuned space and the frozen backbone is annotated per panel (Appendix~\ref{app:lcka}).}
  \label{fig:rsm-b}
\end{figure*}

The same conservation is visible in the global structure of the feature space. Figures~\ref{fig:rsm-a} and~\ref{fig:rsm-b} compare image-to-image similarity matrices of the frozen backbone against the two fine-tuned models under two orderings, the backbone's own geometry and class membership: $\lambda_{\mathrm{CoFS}} = 1$ reproduces the backbone's similarity structure whereas $\lambda_{\mathrm{CoFS}} = 0$ scrambles it.

\begin{figure*}[t]
  \centering
  \includegraphics[width=\linewidth]{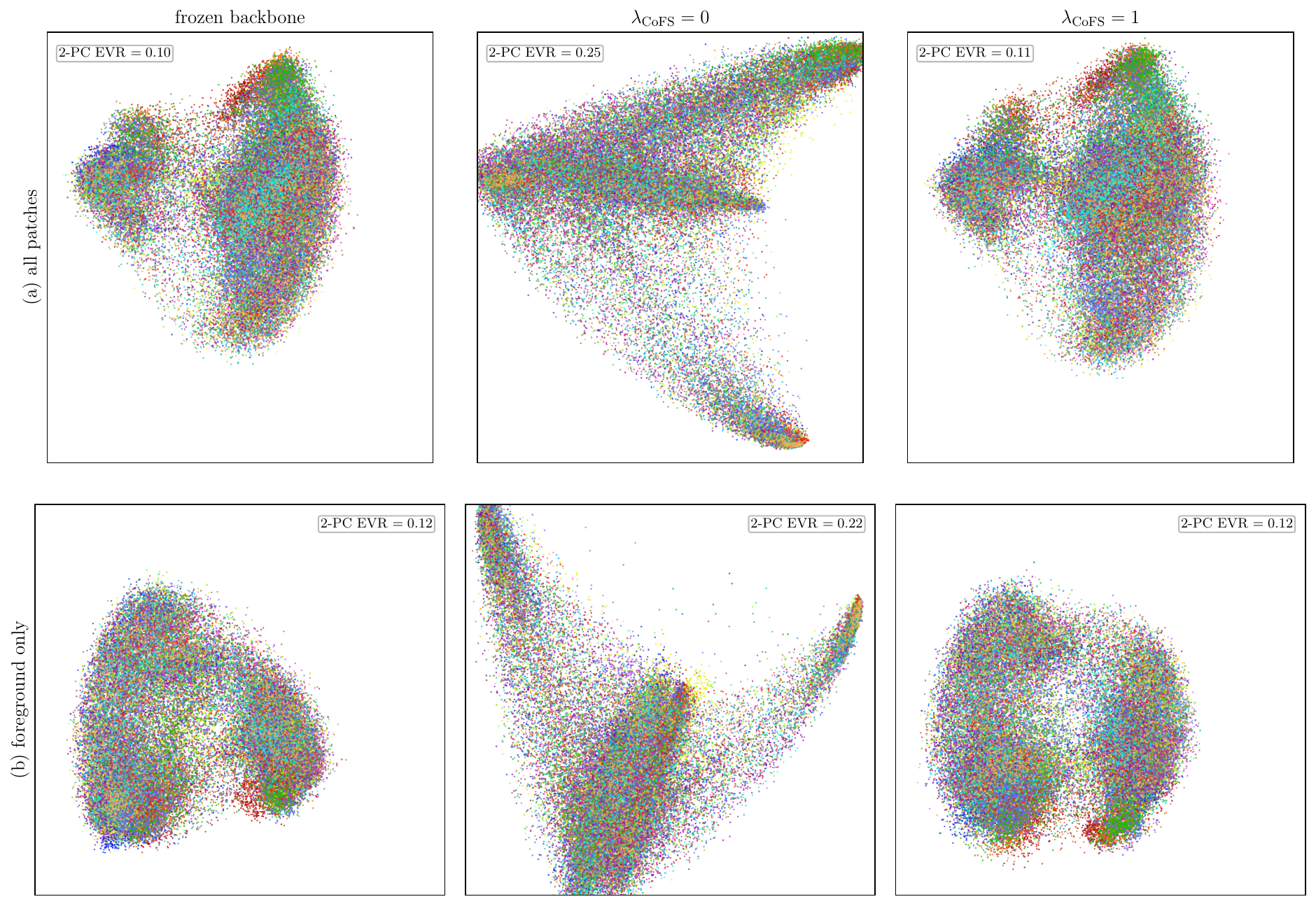}
  \caption{\textbf{Patch-feature geometry under PCA, with and without background (CUB-200-2011).} Each panel scatters the first two principal components of individual patch features for the frozen backbone (left), ProtoQPM fine-tuned without conservation ($\lambda_{\mathrm{CoFS}} = 0$, middle), and with it ($\lambda_{\mathrm{CoFS}} = 1$, right), over $40$ randomly selected classes; each panel shows a uniform random subsample of $60{,}000$ patches (the same patches across the three columns of a row, so points correspond), coloured by class. PCA is fit separately in each space, and the two fine-tuned clouds are rotated onto the backbone by orthogonal Procrustes (rotation and reflection only, so spread is preserved and the panels read against one another). Row \textbf{(a)} uses all patches (background included); row \textbf{(b)} uses only foreground (on-bird) patches, those whose patch centre falls inside the bird's bounding box in the CUB-200-2011 annotations. In both rows $\lambda_{\mathrm{CoFS}} = 1$ reproduces the backbone's compact, near-isotropic cloud, whereas $\lambda_{\mathrm{CoFS}} = 0$ collapses onto a few dominant directions and stretches into anisotropic filaments, its two leading components capturing a markedly larger variance fraction (2-PC EVR, printed per panel). We observe similar phenomena with and without background included.}
  \label{fig:cofs-pca}
\end{figure*}

\begin{figure*}[t]
  \centering
  \includegraphics[width=\linewidth]{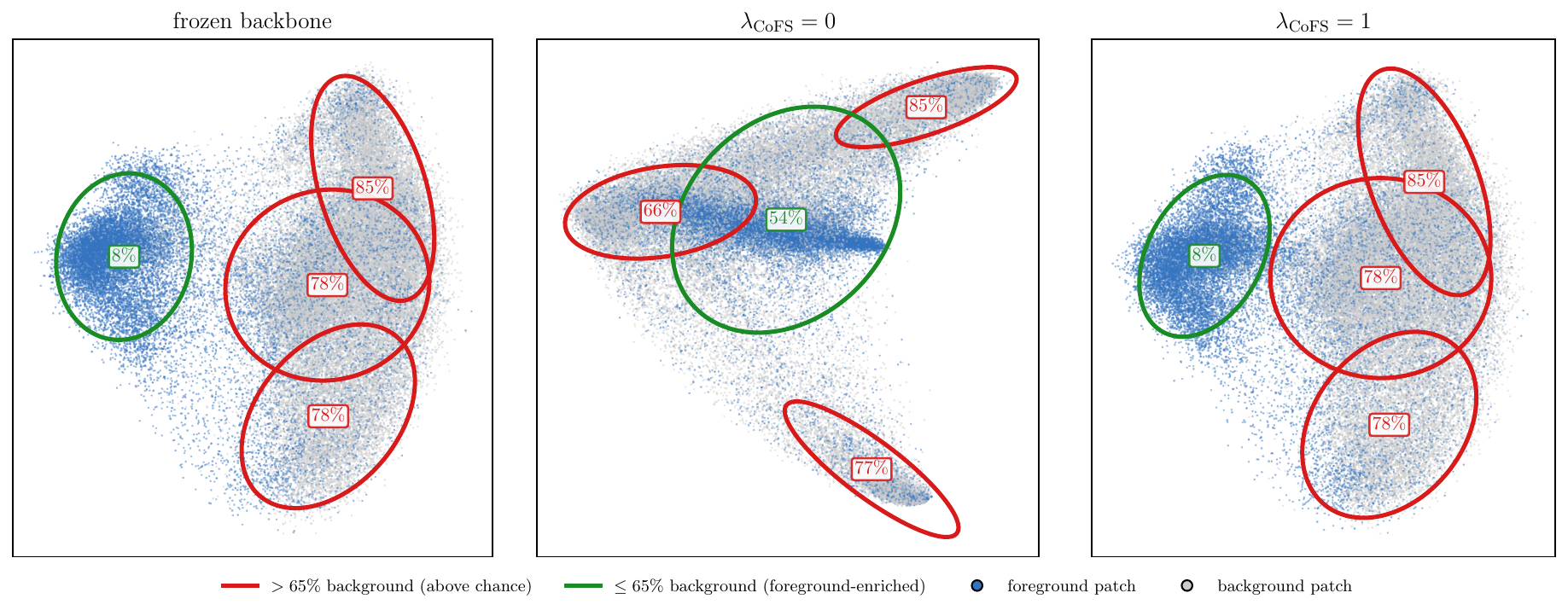}
  \caption{\textbf{Foreground/background separability under PCA (all patches, CUB-200-2011).} The all-patch PCA projection of Figure~\ref{fig:cofs-pca}(a), with each patch coloured foreground (on-bird, blue) or background (grey) from the CUB-200-2011 bounding-box annotations: a patch is foreground when its centre falls inside the bird's bounding box, and background otherwise. A full-covariance Gaussian mixture is fit independently to each panel, with the number of components chosen by the Bayesian information criterion; each cluster is drawn as its $2\sigma$ covariance ellipse, coloured red when its background fraction exceeds the $\approx\!65\%$ chance rate and green when the cluster is foreground-enriched, and annotated with that fraction. Clustered independently, the frozen backbone and $\lambda_{\mathrm{CoFS}} = 1$ recover near-identical structure, four clusters with the same background fractions ($8/78/78/85\%$), including a near-pure foreground cluster ($8\%$ background) in each.}
  \label{fig:cofs-pca-bg}
\end{figure*}

It shows up again in the geometry of the patch-feature cloud itself. Figure~\ref{fig:cofs-pca} projects the individual patch features of the frozen backbone and the two fine-tuned models onto their first two principal components, over all patches (row a) and over foreground patches alone (row b): without conservation the cloud collapses onto a few dominant directions and stretches into anisotropic filaments, whereas with conservation it keeps the backbone's compact, near-isotropic spread. The collapse is strongest with the near-uniform background included but persists on the foreground patches alone. Coloured by class, the points largely intermingle instead of forming class-pure clusters, in the backbone and the fine-tuned models alike: at the patch level the features stay shared across classes, which is exactly what ProtoQPM's general, class-independent prototypes require, since a prototype must respond to parts common to many classes, and patch features cleanly separated by class would force class-specific prototypes. The same projection marked by foreground and background (Figure~\ref{fig:cofs-pca-bg}) shows the frozen backbone and $\lambda_{\mathrm{CoFS}} = 1$ recovering near-identical structure, each with a compact, near-pure foreground cluster, while $\lambda_{\mathrm{CoFS}} = 0$ does not adhere to a comparable structure.

\section{Understanding Simulability}
\label{app:simulability}
This section shines a light on Simulability, the design choices in Equation~\ref{eq:simu-rho}, how the metric behaves under feature conservation, and what it measures: agreement with the reference can be inherited from the global structure of the adapted space or be prototype-local, acquired by the prototypes alone (Appendix~\ref{app:simul-decomp}), a split whose mechanism is visible in feature space (Appendix~\ref{app:simul-mechanism}) and which survives the two limits of the reference proxy, its shared lineage with the evaluated backbone and, where the two coincide, its circularity (Appendix~\ref{app:simul-refs}).

\paragraph{ImageNet.} On the fine-grained benchmarks Simulability uses the full training split. ImageNet's ${\sim}1.28$M training images ($256$ patches each) make a full pass infeasible in both host memory and time, so we estimate Simulability over a random subsample of $50{,}000$ training images, large enough to give stable estimates. The DINOv3 reference patch features for the sampled images are precomputed once and cached to an on-disk, per-image feature store, so evaluation reads them instead of re-running the reference backbone on every pass; this affects only runtime, not the reported values.

\paragraph{Extending to other models.} A model without explicit prototypes (e.g.\ DINO-QPM) is scored by taking each selected feature dimension $d$'s plain activation value on patch $j$, its raw feature-space coordinate $\boldsymbol{F}_{jd}$, in place of the prototype similarity $\mathrm{Sim}(\boldsymbol{p}_i, \boldsymbol{F}_j)$ in Eq.~\ref{eq:simu-rho}. ComFe needs the same substitution for a different reason, the one that also keeps it out of LCKA (Appendix~\ref{app:lcka}): it has prototypes, but they are vectors in the frozen space $\mathcal{Z}$, which carries none of its dataset-specific adaptation, that work being outsourced into its head. Scoring them there would report the frozen backbone and not what ComFe learned, so we take its units to be the channels of its prototype-assignment maps, the representation its classifier reasons over, each channel's value on a patch standing in for the prototype similarity. In both cases the correlation is taken on the raw activation, without the prototype layer's rectification, so a unit is judged on its full response pattern across the sampled patches.

\paragraph{DINOv3 as a human proxy.} Simulability (Section~\ref{sec:metrics}) uses a frozen DINOv3 backbone as a fixed stand-in for human visual similarity. Self-supervised features, and DINO features in particular, are a well-supported proxy for this: their representational geometry aligns with human similarity judgments \citep{muttenthaler2023human}, they underpin perceptual-similarity metrics that match human judgments \citep{zhang2018lpips, ghildyal2025foundation}, and their patch-level structure predicts how people group and segment a scene \citep{adeli2023affinity, adeli2026humanlike}. The alignment is partial: vision models still diverge from human perception in documented ways such as texture-over-shape bias and adversarial sensitivity \citep{geirhos2019texture, wichmann2023adequate}. We therefore read DINOv3 not as ground-truth human similarity but as a single, model-independent reference held constant across every prototype, so Simulability reports relative predictability, not an absolute human score. Two limits shape how the numbers should be read: the reference shares its training lineage with the evaluated backbone, and where the two coincide the comparison becomes circular. DINOv3 is also not the most human-aligned reference available, since DreamSim \citep{fu2023dreamsim} is fine-tuned on human similarity judgments directly. We examine all three in Appendix~\ref{app:simul-refs}.

\begin{figure}[!tb]
  \centering
  \includegraphics[width=\columnwidth]{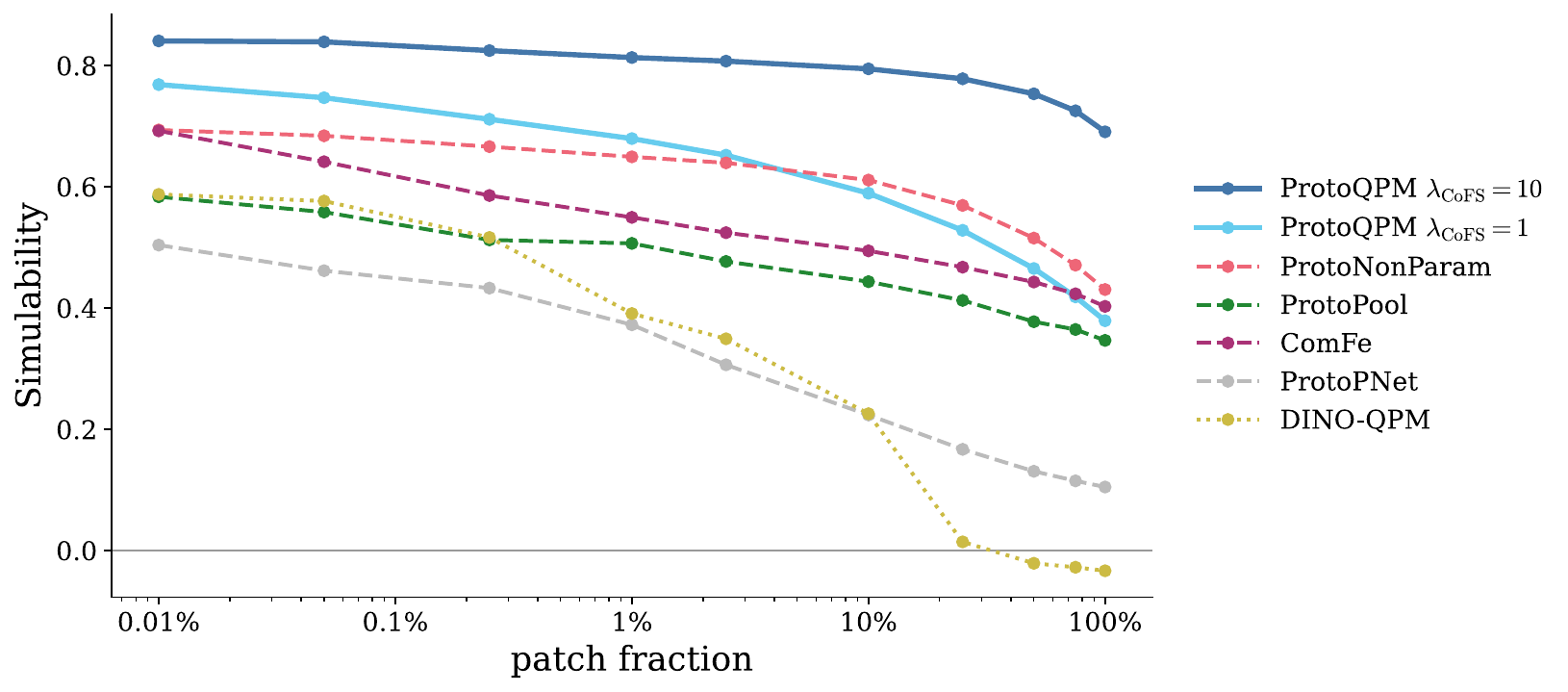}
  \caption{\textbf{Simulability across the patch fraction (CUB-200-2011).} One series per method, from $0.01\%$ to all patches. Scores decay and compress as the fraction widens and the split's bands approach the tertiles; the method ordering is broadly stable across the ladder. At $100\%$ the non-prototypical DINO-QPM degrades to chance while every prototype-based method stays clearly positive even though they also decrease markedly in value.}
  \label{fig:simul-spectrum}
\end{figure}

\paragraph{The patch set and the patch fraction.} Sampling the patch set $\mathcal{M}$ across activation levels, the prototype's highest-, lowest-, and middle-activating patches in equal thirds, not only where it fires most, avoids a near-constant activation range for most of the models over which the rank correlation would be uninformative. Figure~\ref{fig:simul-spectrum} sweeps the patch fraction across the full range. We use a small patch fraction of $1\%$ where the three bands of $\mathcal{M}$ are drawn from the extreme high, extreme low and median of the activation distribution, so they are strongly separated in activation and the ordering the correlation is asked to reproduce is well imposed. Expectedly, as can be seen in Figure~\ref{fig:simul-spectrum}, the scores decay and compress toward the indistinct background as the fraction grows for most of the models, so a small fraction keeps the metric discriminative. The full landscape also separates prototypical from non-prototypical methods: at $100\%$ the non-prototypical DINO-QPM degrades to chance while every prototype-based method stays clearly positive. 

\begin{figure}[!tb]
  \centering
  \includegraphics[width=0.8\columnwidth]{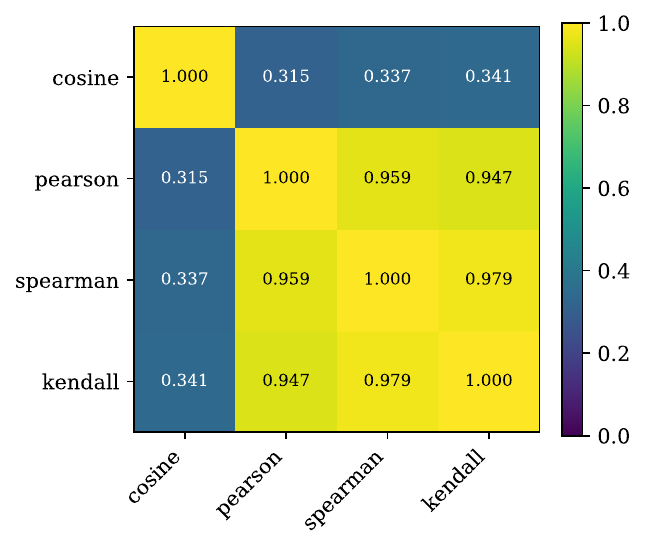}
  \caption{\textbf{Cross-measure agreement.} Agreement between Simulability computed under cosine, Pearson, Spearman and Kendall. We calculate the Pearson correlation between each measure pair over $220$ trained models, spanning six frozen backbones, four datasets, six methods and four conservation strengths, at five seeds per configuration. The axes are not fully crossed: the competitors and the conservation ladder cover two of the datasets, and the non-prototypical DINO-QPM uses a single backbone. The centred and rank measures agree almost perfectly with one another; cosine is the outlier against all three.}
  \label{fig:simul-measures}
\end{figure}

\paragraph{The correlation measure.} We take a rank correlation (Spearman) instead of the raw, uncentred cosine the activation maps themselves use. Across the cells evaluated under all four candidate measures (Figure~\ref{fig:simul-measures}), the centred and rank measures are interchangeable, while cosine is the outlier. To capture the ordering and not the raw activation level we want a rank measure, and we take Spearman because it is a function of the squared rank differences: a patch the prototype ranks highest that the reference places far away counts heavily, whereas Kendall's $\tau$ charges the same for every discordant pair however far apart it sits.

\begin{figure*}[!p]
  \centering
  \includegraphics[width=\linewidth]{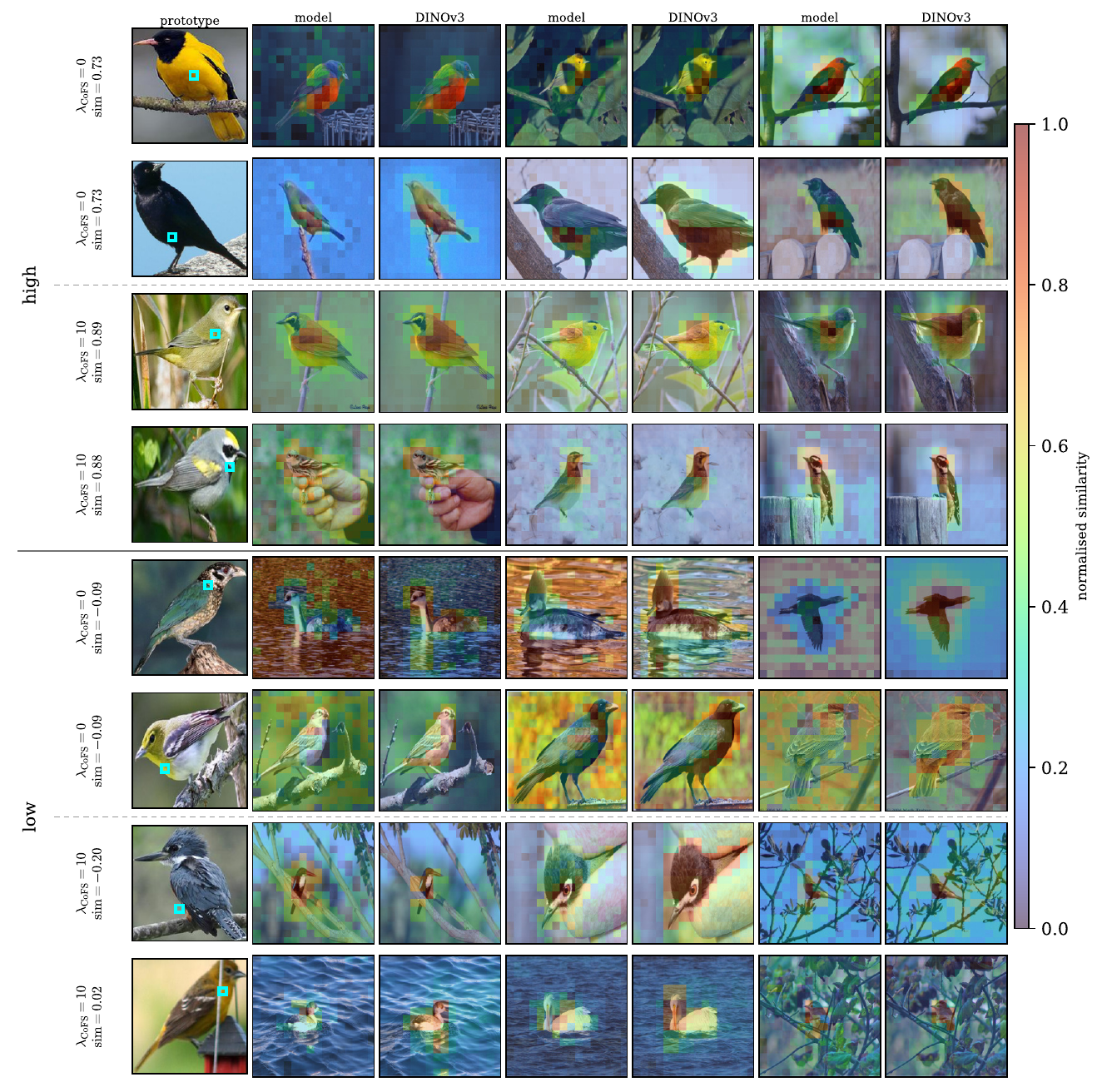}
  \caption{\textbf{What high vs low prototype Simulability looks like, and how conservation changes it (CUB-200-2011).} Rows are individual prototypes, grouped into high- and low-Simulability blocks (solid rule) and, within each, the $\lambda_{\mathrm{CoFS}} = 0$ and $\lambda_{\mathrm{CoFS}} = 10$ models (two prototypes each, dashed rule). The first column displays each prototype with its patch boxed in cyan; the remaining columns pair, for three images, the model's activation map with the reference (in this case DINOv3), both min--max normalised. The three images shown are those where the two maps agree most (high rows) and least (low rows). Each row is annotated with its per-prototype Simulability. High prototypes agree tightly with DINOv3 at both conservation strengths; the $\lambda_{\mathrm{CoFS}} = 0$ low prototypes drift off the object while DINOv3 stays on it, whereas the $\lambda_{\mathrm{CoFS}} = 10$ low prototypes remain coarsely aligned, so their low score reflects a fine top-patch ranking, not a spatial mismatch. The second low-$\lambda_{\mathrm{CoFS}}{=}10$ row is drawn from a different seed because at $\lambda_{\mathrm{CoFS}} = 10$ genuinely low prototypes are almost non-existent.}
  \label{fig:simul-prototypes}
\end{figure*}

\paragraph{High and low Simulability under conservation.} Conservation is visible in the prototypes the classifier reads out of the aligned space. Figure~\ref{fig:simul-prototypes} contrasts the most and least simulable prototypes at $\lambda_{\mathrm{CoFS}} = 0$ and $\lambda_{\mathrm{CoFS}} = 10$. High-Simulability prototypes fire exactly where DINOv3 judges patches similar to the prototype's own patch, at both conservation strengths. The low prototypes show what conservation does: without it a low prototype's activation drifts off the object entirely, onto water or background, while DINOv3 stays on the bird; under strong conservation even the least simulable prototype still lands coarsely on the same region as DINOv3, because CoFS has aligned the whole feature space to the backbone. What makes it \emph{low} is then a finer disagreement in the ranking of its top patches, not a gross spatial mismatch. Furthermore, low-Simulability prototypes are genuinely rare at high conservation, with a single seed having only one prototype below $0.1$ at $\lambda_{\mathrm{CoFS}} = 10$ (against seven at $\lambda_{\mathrm{CoFS}} = 0$) and almost none falling below zero across five seeds, which is why the second low-$\lambda_{\mathrm{CoFS}}{=}10$ row is drawn from a different seed.

\paragraph{What enters the score.} Simulability is computed from the similarities $\mathrm{Sim}(\boldsymbol{p}_i, \boldsymbol{F}_j)$ before the ReLU, which only restricts our decision layer to positive reasoning. It is an evaluation metric and enters no training loss: $\lambda_{\mathrm{CoFS}}$ controls the alignment with the backbone, and Simulability rises with it (Figure~\ref{fig:cofs-lambda}, left).

\subsection{Global Alignment and the Prototype-Local Residual}
\label{app:simul-decomp}
Simulability can be satisfied at two structural levels. Globally, the whole adapted space can align with the reference's similarity structure; agreement is then globally induced. Prototype-locally, a single prototype can sit in a region whose neighbourhood structure agrees with the reference even when the space as a whole does not. The implication runs one way: global alignment sets the level any real patch reaches, but being grounded in a patch does not carry a prototype there on its own, while prototype-local structure leaves the rest of the space unconstrained. Note, it is not necessarily forced that prototypes reach as high Simulability as random patches, as we demonstrate as well.

We use random real training patches, one per prototype so the two columns average over the same number of units, scored as indicators, to probe the space: their mean Simulability is the global-alignment baseline, what globally induced structure alone delivers to any real patch that lands in it. What the prototypes reach beyond that is the prototype-local residual (Simulability $-$ random patch). Reading the methods through this comparison shows where each one's Simulability comes from (Table~\ref{tab:simul-decomp}).

\begin{table*}[!t]
  \centering
  \small%
  \setlength{\tabcolsep}{4pt}
  \renewcommand{\arraystretch}{1.1}
  \begin{tabular}{l cc | cc || cc}
    \toprule
    & \multicolumn{2}{c}{Simulability} & \multicolumn{2}{c}{random patch} & \multicolumn{2}{c}{prototype-local residual} \\
    \cmidrule(lr){2-3}\cmidrule(lr){4-5}\cmidrule(lr){6-7}
    method & CUB & Cars & CUB & Cars & CUB & Cars \\
    \midrule
    ProtoNonParam & 64.9 & 67.4 & 47.1 & 54.9 & {\boldmath$+17.8$} & {\boldmath$+12.5$} \\
    ProtoPool     & 50.6 & 48.4 & 50.8 & 56.8 & $-$0.2 & $-$8.4 \\
    ProtoPNet     & 37.2 & 28.7 & 42.9 & 24.5 & $-$5.7 & $+$4.2\\
    ComFe & 54.9 & 35.5 & 50.1 & 49.3 & $+$4.9 & $-$13.7 \\
    \rowcolor{oursrow}ProtoQPM (Ours), $\lambda_{\mathrm{CoFS}}{=}10$ & \textbf{81.3} & \textbf{79.2} & \textbf{84.5} & \textbf{83.8} & $-$3.2 & $-$4.6 \\
    \rowcolor{oursrow}ProtoQPM (Ours), $\lambda_{\mathrm{CoFS}}{=}1$  & 67.9 & 68.1 & 81.8 & 81.2 & $-$13.9 & $-$13.2 \\
    \bottomrule
  \end{tabular}
  \caption{\textbf{Global alignment and the prototype-local residual (CUB-200-2011 and Stanford Cars).} Simulability, the random-patch baseline, and the prototype-local residual: the random patch is what globally induced structure alone achieves, and the residual is Simulability relative to it. The random-patch column is a mean over one random training patch per prototype, matched to each method's own unit count and scored identically. Highest values per column are marked bold. }
  \label{tab:simul-decomp}
\end{table*}

ProtoQPM's Simulability is globally inherited: $\mathcal{L}_{\mathrm{CoFS}}$ aligns the adapted space globally to its frozen backbone, which itself imposes structure the reference aligns with as well. Interestingly, the residual is negative over both datasets, indicating a random patch has a better aligned neighbourhood similarity structure to the reference. Conceptually this makes sense, as prototypes are what carry a very important part of the dataset-specific decision process. We should therefore not expect the prototypes themselves to agree completely with the reference in an already globally aligned space; globally inherited means the prototypes hold no surplus over their random-patch counterparts.

$\mathcal{L}_{\mathrm{CoFS}}$ thus makes the space simulable, setting the level any real patch reaches, and $\mathcal{L}_{\mathrm{PG}}$ makes the prototypes simulable within it, by placing them among many similar patches: without it the prototypes lose $32$ to $36$ points, random patches none. Projection alone does not create Simulability: every row of Table~\ref{tab:pg} is projected, yet without $\mathcal{L}_{\mathrm{PG}}$ the prototypes reach only $36.5$ against $79.9$ for a random real patch. The remaining gap comes from the adapter: with it, prototypes drift four to five times as far as random patches (next paragraph); without it, in the frozen-space control (Appendix~\ref{app:frozen-control}), they reach the random-patch level. Under the non-DINO SigLIP\,2 reference the prototypes always lie above that level, by up to $13$ points (Appendix~\ref{app:simul-refs}).

The two conservation strengths in the table separate the two terms. The random-patch baseline is already near its ceiling at $\lambda_{\mathrm{CoFS}} = 1$ and moves little at $\lambda_{\mathrm{CoFS}} = 10$, while the prototypes close most of their gap to it. The drift of Figure~\ref{fig:cofs-drift} says where that leaves the prototypes: Conservation holds the adapter near the backbone almost everywhere and spends its budget on the small class-discriminative regions;  drift at the prototypes is four to five times its value at a random pool patch, on both datasets and at both conservation strengths, so prototypes are indeed selected into the regions the adapter reshapes most. Raising $\lambda_{\mathrm{CoFS}}$ from $1$ to $10$ cuts that excess drift by about $60\%$, the same direction in which the residual closes. 

ProtoNonParam's residual is the highest among the compared methods over both datasets. It therefore is the case worth explaining: it has little global structure to inherit, yet its prototypes achieve high Simulability. It pays for that route, since prototype-local agreement holds only for prototypes themselves while an aligned space covers every patch's similarity structure. Appendix~\ref{app:simul-mechanism} examines that route in feature space.

\begin{table*}[!t]
  \centering
  \small
  \setlength{\tabcolsep}{4pt}
  \begin{tabular}{l cc cc cc}
    \toprule
    \multirow{2}{*}{Method} & \multicolumn{2}{c}{DINOv3} & \multicolumn{2}{c}{SigLIP\,2} & \multicolumn{2}{c}{random patch, SigLIP\,2} \\
    \cmidrule(lr){2-3}\cmidrule(lr){4-5}\cmidrule(lr){6-7}
     & CUB & Cars & CUB & Cars & CUB & Cars \\
    \midrule
    DINO-QPM & 39.1 & 44.8 & 31.8\stdv{1.5} & 28.8\stdv{6.3} & 33.3 & 26.0 \\
    \midrule
    ProtoPNet & 37.2 & 28.7 & 10.1\stdv{2.6} & 12.1\stdv{3.5} & 11.3 & -- \\
    ProtoNonParam & 64.9 & 67.4 & 15.9\stdv{1.1} & 22.0\stdv{1.2} & 12.9 & -- \\
    ProtoPool & 50.6 & 48.4 & 24.4\stdv{1.5} & 20.3\stdv{4.8} & 21.6 & -- \\
    \rowcolor{oursrow}ProtoQPM (Ours), $(200,6)$ & 67.9 & 68.1 & 54.0\stdv{1.3} & 52.7\stdv{2.0} & 50.8 & 47.2 \\
    \rowcolor{oursrow}ProtoQPM (Ours), $(200,6)$, $\lambda_{\mathrm{CoFS}}{=}10$ & \textbf{81.3} & \textbf{79.2} & \textbf{64.3}\stdv{0.8} & \textbf{60.6}\stdv{1.1} & 52.5 & 47.8 \\
    \rowcolor{oursrow}ProtoQPM (Ours), $(100,5)$ & 67.6 & 65.3 & 55.1\stdv{0.8} & 50.9\stdv{2.3} & 48.7 & 46.3 \\
    \rowcolor{oursrow}ProtoQPM (Ours), $(100,5)$, $\lambda_{\mathrm{CoFS}}{=}10$ & 79.7 & 77.3 & 62.4\stdv{1.2} & 57.8\stdv{1.3} & 51.4 & 47.5 \\
    \bottomrule
  \end{tabular}
  \caption{\textbf{Simulability under a non-DINO reference.} The DINOv3 reference of the paper against the SigLIP\,2 image encoder, on CUB-200-2011 and Stanford Cars, with the random-patch level under SigLIP\,2 (mean $\pm$ standard deviation over five seeds for the SigLIP\,2 columns).}
  \label{tab:simul-siglip}
\end{table*}

\subsection{The Mechanism in Feature Space}
\label{app:simul-mechanism}
\begin{figure*}[!t]
  \centering
  \includegraphics[width=\linewidth]{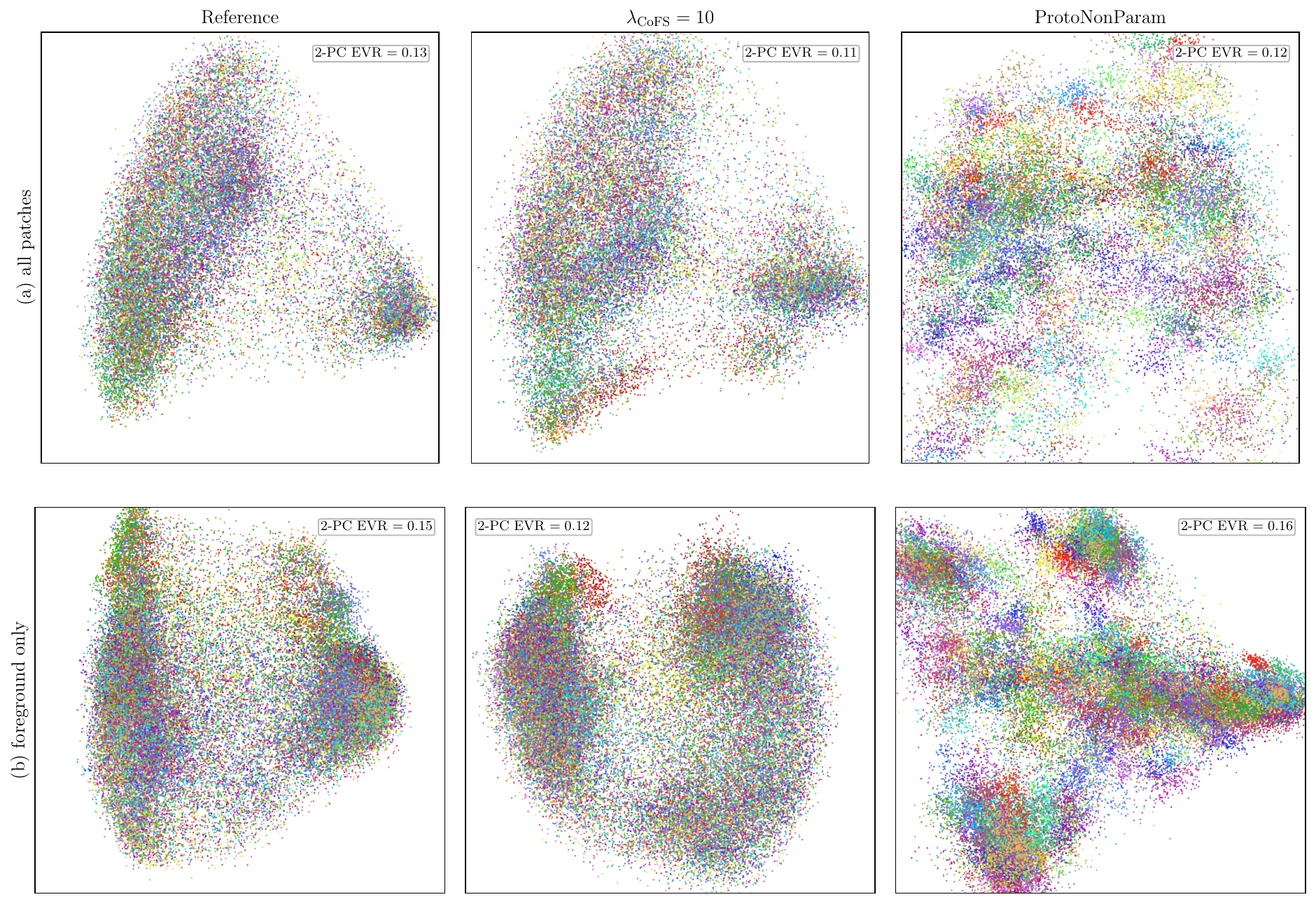}
  \caption{\textbf{Patch-feature PCA against the Simulability reference (CUB-200-2011): all patches (a) and foreground only (b)} We compare $\lambda_{\mathrm{CoFS}} = 10$ and ProtoNonParam; same pipeline and pool as Figure~\ref{fig:cofs-pca}, points coloured by class, per-panel 2-PC explained-variance ratio. \textbf{Visible here:} the conserved space shares the reference's anatomy, a class-intermixed cloud resolving into the same two island-like structures with matching dense regions in both rows, while ProtoNonParam reorganises the same patches into a mosaic of small class-pure clumps. On foreground patches alone (b) the two-island structure survives in both reference and ProtoQPM, yet ProtoQPM's space and the reference differ markedly, while ProtoQPM's space and its own frozen backbone (Figure~\ref{fig:cofs-pca}) look much more alike there. }
  \label{fig:simul-space}
\end{figure*}

\begin{figure*}[!t]
  \centering
  \includegraphics[width=\linewidth]{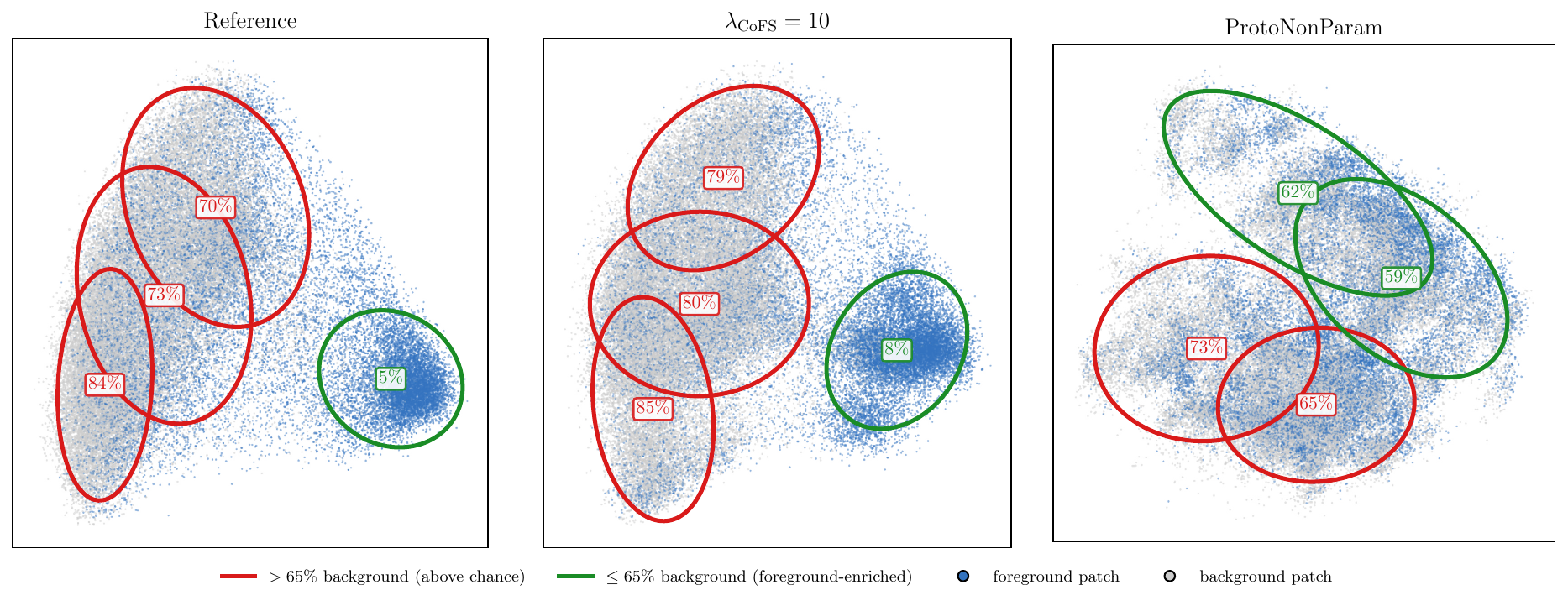}
  \caption{\textbf{Foreground/background separability against the Simulability reference (CUB-200-2011)}: a Gaussian mixture fit independently per panel of Figure~\ref{fig:simul-space}(a), each cluster drawn as its $2\sigma$ ellipse and annotated with its background fraction, foreground (on-bird) patches in blue, as in Figure~\ref{fig:cofs-pca-bg}. Visible here: the reference and the conserved space recover the same cluster anatomy, three background-dominated regions and one near-pure foreground cluster in the matching position, while ProtoNonParam mixes foreground and background everywhere, even the foreground clusters containing large amounts of background patches.}
  \label{fig:simul-space-bg}
\end{figure*}

Table~\ref{tab:simul-decomp} separates two origins of Simulability, both represented by one model each. This subsection resolves both in feature space, at the two scales the decomposition distinguishes. We project the same pool of patches into each model's own space and into the reference: first across the whole space to get a global overview of it, then across the patch set a single prototype is scored on, which is what the residual is defined over. In the first view (Figures~\ref{fig:simul-space} and~\ref{fig:simul-space-bg}) we inspect the global view, also taking into account class and foreground/background correspondences. In the second view we examine near-prototype space behaviour as opposed to the general space and compare the real prototypes with random-patch prototypes to see how prototype-local vs.\ globally induced Simulability can be understood. Throughout we compare ProtoQPM at $\lambda_{\mathrm{CoFS}} = 10$ with ProtoNonParam, the two methods whose origins differ most.

\paragraph{The space as a whole.} Figures~\ref{fig:simul-space} and~\ref{fig:simul-space-bg} show the global-level space comparison. ProtoQPM's conserved adapter space aligns far more closely with the reference's anatomy than ProtoNonParam's: a class-intermixed cloud with the same foreground/background layout, several background-dominated regions and a single near-pure foreground cluster in the matching position. As can be expected, even though comparable in general structure, the match is not as close as with its own frozen backbone (Figures~\ref{fig:cofs-pca} and~\ref{fig:cofs-pca-bg}). Neither space is a single blob: both splits of Figure~\ref{fig:simul-space} resolve into two island-like structures. Over all patches these are the foreground and background populations, as can be seen in Figure~\ref{fig:simul-space-bg}; over foreground patches alone a two-island structure persists in the reference and in the conserved space alike, yet what fills it differs markedly between them, which is where the gap to its own frozen backbone shows. ProtoNonParam reorganises the same patches into a mosaic of small class-pure clumps, and mixes foreground with background throughout, with no cluster the reference would recognise as an object region. This is what the baseline of Appendix~\ref{app:simul-decomp} measures: a random patch dropped into ProtoQPM's space lands in geometry the reference already agrees with, while in ProtoNonParam's it lands in geometry the reference does not share, which is why their baselines differ so sharply.
This view shows what is available to be inherited, but it cannot show what a prototype adds. The next view therefore narrows to a comparison of prototype patches and random patches.

\begin{figure*}[!tp]
  \centering
  \includegraphics[width=0.75\linewidth]{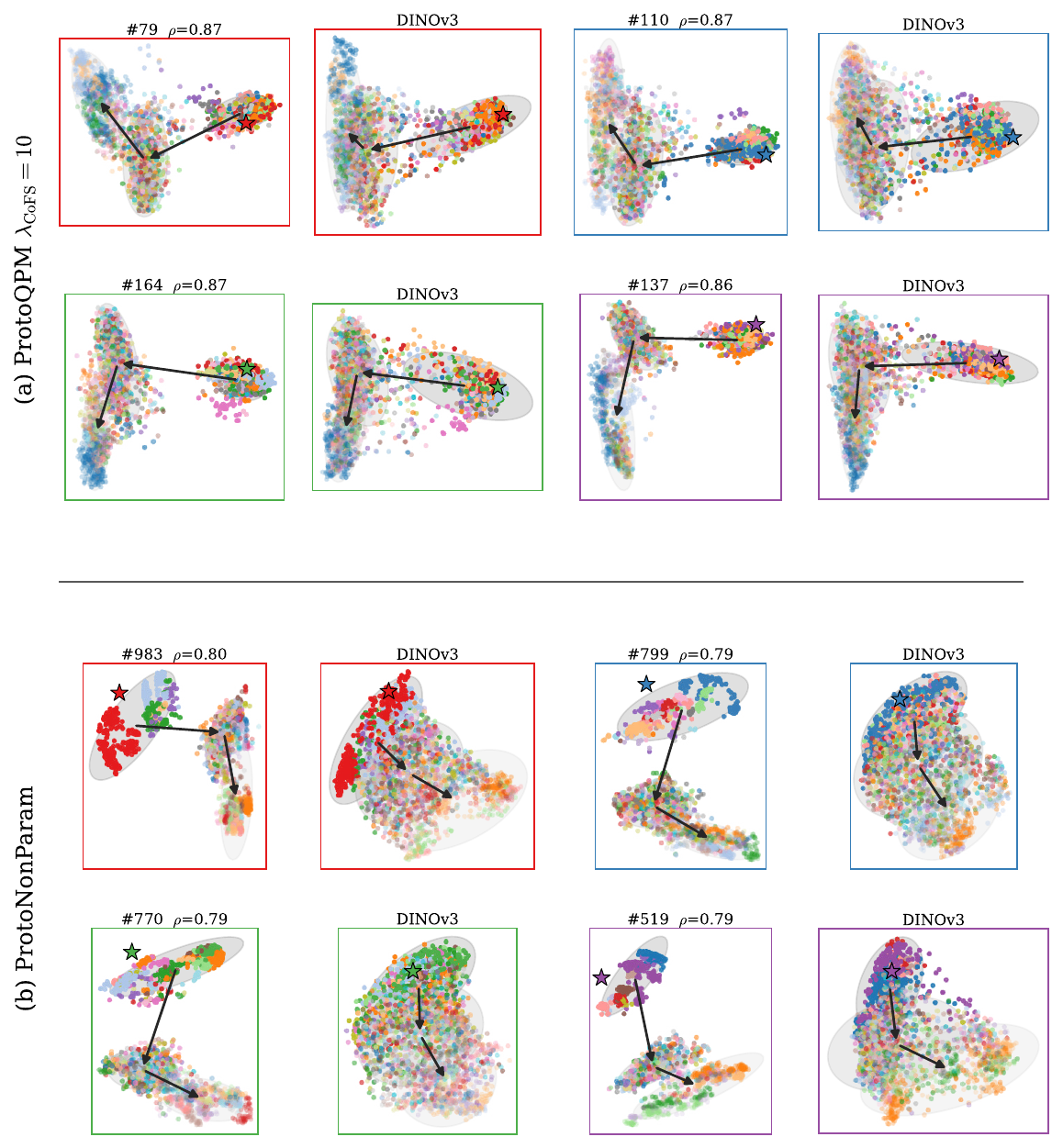}
  \caption{\textbf{Simulability patch sets in model and reference space: prototypes (CUB-200-2011).} The $1\%$ split (highest, middle and lowest activation thirds) of the four most simulable prototypes of ProtoQPM $\lambda_{\mathrm{CoFS}} = 10$ (a) and of ProtoNonParam (b), each prototype as a panel pair, the model's own space beside the same patches in DINOv3, Procrustes-aligned (rotation and reflection only, so spread is preserved) to a shared backbone orientation. Colour: the patch's class, the prototype's own class in its identity colour (also star and frame); each prototype carries its prototype index. Opacity: activation regime, strong to faint for high/middle/low. Grey ellipses mark the regimes' regions; the arrow runs through their centres from high to low, the direction along which the prototype's activation falls off. The views follow the metric's procedure on a reduced pool, a fixed random subsample of the training images, each shown prototype's patch set the metric's own deterministic split of it; by the Glivenko--Cantelli theorem the subsample's patch distribution converges to the full training distribution, so the bulk structure on display is that of the full pool, and only per-prototype extremes are slower-converging tail statistics. \textbf{We observe} that both models keep the activation regimes ordered in DINOv3, their reference: high at the prototype, low furthest from it, as in the model's own space and measured by every prototype's Simulability. What separates them is the classes. For ProtoQPM the same classes surround the prototype in both spaces, as a prototype is positioned just like a normal patch, and the class groups hold their positions relative to one another across the panel. For ProtoNonParam, where prototypes place as outliers, only a limited set of classes corresponds close to the prototype, and beyond that its classes rearrange between the two spaces, even here, where its Simulability is high. This is not surprising, as ProtoQPM has markedly higher global alignment than ProtoNonParam.}
  \label{fig:simul-local-cofs}
\end{figure*}

\begin{figure*}[!tp]
  \centering
  \includegraphics[width=0.75\linewidth]{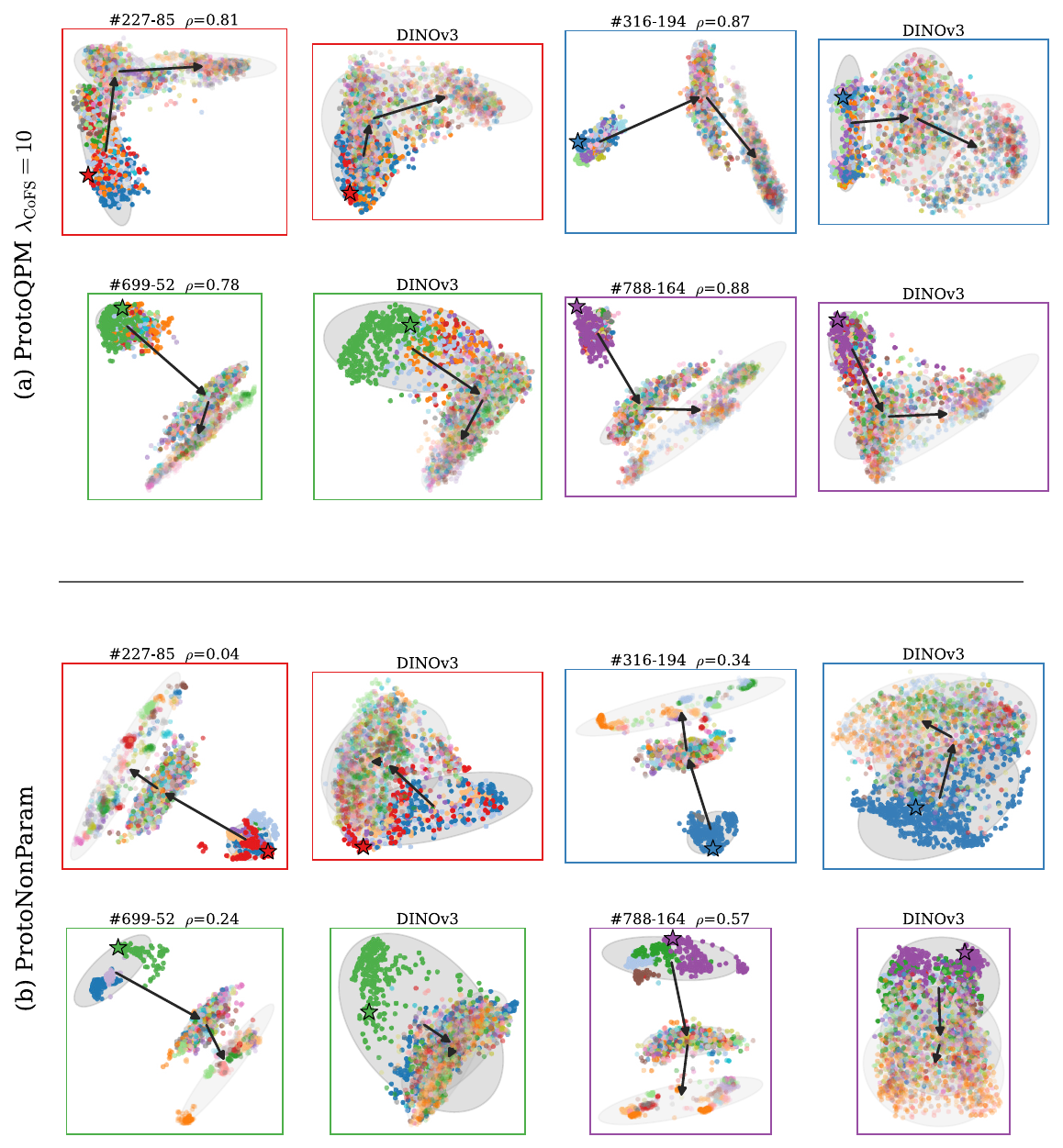}
  \caption{\textbf{Simulability patch sets in model and reference space: random-patch prototypes (CUB-200-2011).} Same construction and encoding as Figure~\ref{fig:simul-local-cofs}, for the same two models, with four random-patch prototypes in place of each model's prototypes. A random-patch prototype is its own anchor, as in the metric's random-patch null, and carries its pool coordinates as image-patch. The four are one fixed seeded draw and are not picked by score, which would bias the null upward; the same four appear in both blocks, ordered by pool index, so each sits in the same position in (a) as in (b). \textbf{We observe} that only ProtoQPM keeps the activation regimes ordered in DINOv3 once the prototypes are replaced by random-patch prototypes: ProtoNonParam's regimes overlap instead, and its per-panel $\rho$ drops with them. The classes separate the two as before. ProtoQPM's classes still surround the random-patch prototype alike in both spaces and hold their positions across the panel, while ProtoNonParam's classes rearrange further still, now close to it as well. A random patch inherits whatever ordering its space already provides, and only ProtoQPM's space is aligned with the reference.}
  \label{fig:simul-local-pnp}
\end{figure*}

\paragraph{The space around prototypes.} For the prototypes (Figure~\ref{fig:simul-local-cofs}) both models keep the activation regimes ordered in the reference, high at the prototype and low furthest from it, so both are simulable, and they part on the classes: ProtoQPM's classes surround the prototype alike in both spaces and hold their positions relative to one another across the panel, while ProtoNonParam's classes correspond only close to the prototype and rearrange beyond it, even here, where its Simulability is high. Replacing the prototypes with random-patch prototypes (Figure~\ref{fig:simul-local-pnp}) separates both models outright. ProtoQPM's random-patch prototypes keep the ordering, and its classes keep their positions, exactly as its prototypes do. ProtoNonParam's lose the ordering, its regimes overlapping in the reference and its per-panel $\rho$ dropping with them, while its classes now rearrange close to the random-patch prototype too. Its prototypes therefore hold an ordering that its space does not hand to an arbitrary patch, which is its positive residual, and the price of that route made visible: the agreement exists at the prototypes and nowhere else.

The two views recombine into the columns of Table~\ref{tab:simul-decomp}. The space sets the baseline, since whatever geometry the reference recognises is handed to any real patch that lands in it, and grounded prototypes are such patches. The prototypes set the residual, since where the space offers nothing an ordering can only come from a prototype that happens to sit in an agreeing region. ProtoQPM takes the first route and ProtoNonParam the second; both achieve simulable prototypes, but they differ in how other patches behave.

\subsection{Behaviour Across References and Backbones}
\label{app:simul-refs}
We vary the backbone and the reference in turn, to see how far the numbers depend on the proxy itself.

\begin{figure}[!tb]
  \centering
  \includegraphics[width=\columnwidth]{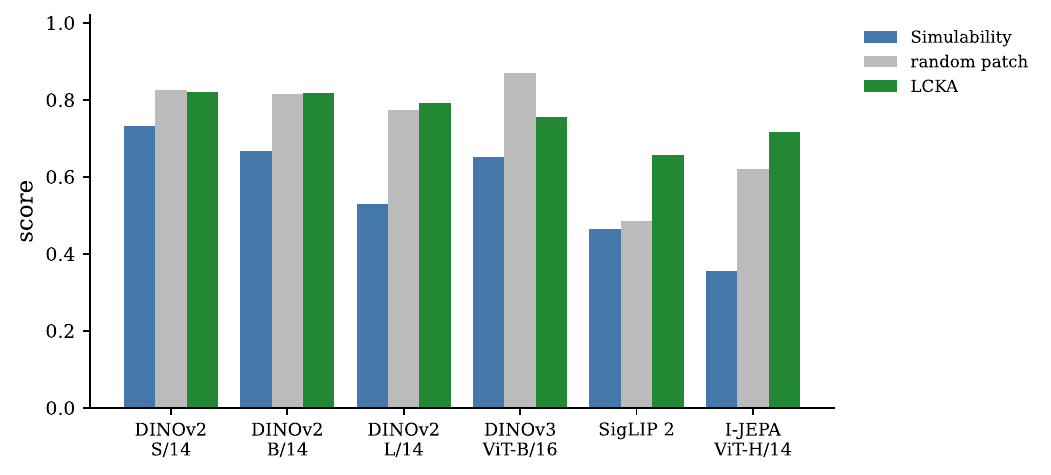}
  \caption{\textbf{Simulability across six frozen backbones with $\lambda_{\mathrm{CoFS}}=1$ (CUB-200-2011).} Simulability, the baseline (random patch), and LCKA per backbone. ProtoQPM's Simulability is globally inherited on every backbone, the Simulability bar staying at or below the random-patch bar (a prototype-local residual at or below zero); LCKA and Simulability align closest inside the DINO-family, even though the other two backbones closely follow LCKA as well.}
  \label{fig:simul-backbones}
\end{figure}

\paragraph{Varying the backbone.} Holding the reference fixed, Figure~\ref{fig:simul-backbones} plots Simulability along different backbones, two outside the DINO family, and shows two things: among the six, ProtoQPM's Simulability stays globally inherited, its bar at or below the random-patch bar, so its residual stays at or below zero throughout. Further, DINOv3 shares its training lineage and architecture family with the DINOv2 backbone, so Simulability partly reflects DINO-family self-consistency on top of reference alignment. We use LCKA as the control: it scores the adapter against the model's own frozen backbone, so it involves no external reference and cannot inherit any direct relatedness to DINOv3, and it shares none of Simulability's machinery, seeing neither the prototypes, the patch split nor the rank correlation. If Simulability were only registering DINO lineage, Simulability and LCKA would diverge outside the family: an adapter with a space faithful to SigLIP~2 or I-JEPA would score low on Simulability despite its high LCKA. As Figure~\ref{fig:simul-backbones} shows it does not: Simulability follows LCKA on all six, most tightly inside the DINO family but closely for SigLIP~2 and I-JEPA as well, so the general similarity in structure is not DINO-family specific. As every model we evaluate has the same underlying backbone, it does not pose a problem either way for our collective evaluation.

\begin{figure}[!tbp]
  \centering
  \includegraphics[width=\columnwidth]{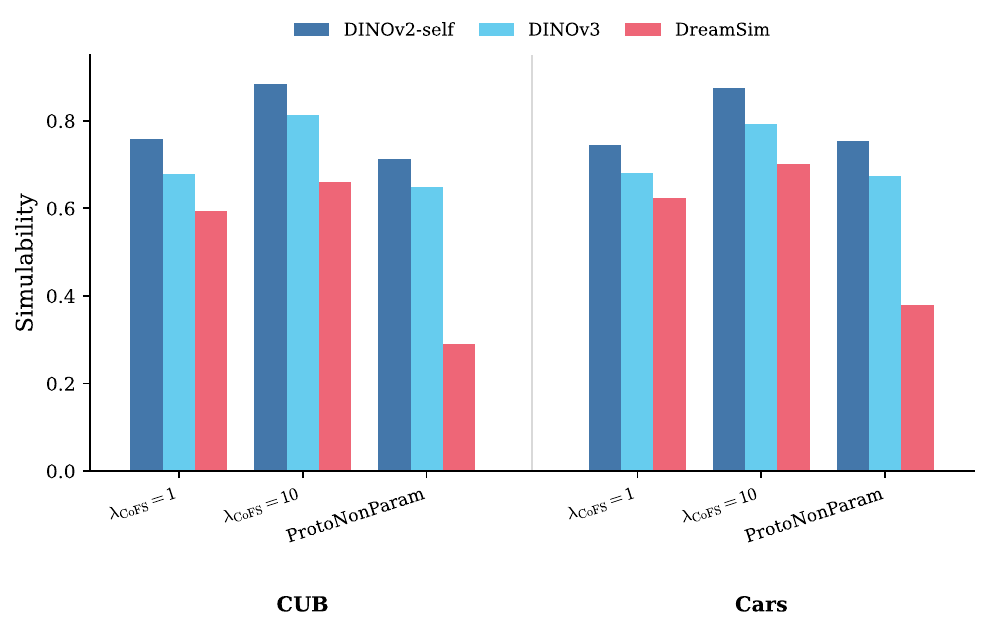}
  \caption{\textbf{Simulability under the three references} (DINOv2 self-reference, DINOv3 as reported, DreamSim), CUB-200-2011 and Stanford Cars. As expected, we observe highest Simulability in the self-reference case for all methods; ProtoQPM maintains its Simulability under the human-aligned DreamSim far better than ProtoNonParam.}
  \label{fig:simul-refarms}
\end{figure}

\paragraph{Varying the reference.} Whenever the evaluated backbone is itself DINOv3 the reference coincides with the backbone: the Simulability of the DINOv3-backbone rows in the per-backbone tables (Tables~\ref{tab:backbone-sizes-full}, \ref{tab:backbone-finetune}, \ref{tab:backbone-dense}, \ref{tab:dino-qpm-backbones}, and~\ref{tab:uncrop-cub}) is thus reference-circular and indicative only, and we read the cross-backbone Simulability trend from the non-DINOv3 backbones. Holding the backbone fixed, Figure~\ref{fig:simul-refarms} spans the circularity axis from a DINOv2 self-reference, the degenerate case in which the reference is the evaluated backbone itself, through the reported DINOv3 to DreamSim \citep{fu2023dreamsim}, fine-tuned on human similarity judgments. Simulability is highest under the self-reference for every method, as expected, and ProtoQPM holds its Simulability under the human-aligned DreamSim far better than ProtoNonParam.

Simulability also keeps its ranking under a reference outside the DINO family, the SigLIP\,2 image encoder \citep{tschannenSigLIP2025}, on both CUB-200-2011 and Stanford Cars (Table~\ref{tab:simul-siglip}). Under SigLIP\,2 a random real patch reaches only about $50$, and ProtoQPM's prototypes lie above that level in every configuration, by up to $13$ points; paired over the five seeds, every difference between ProtoQPM and a compared method is significant ($p \le 1.5\times10^{-3}$).

\section{Prototype Budget: Extended Analysis}
\label{app:feature-budget}
\begin{figure}[t]
  \centering
  \includegraphics[width=\linewidth]{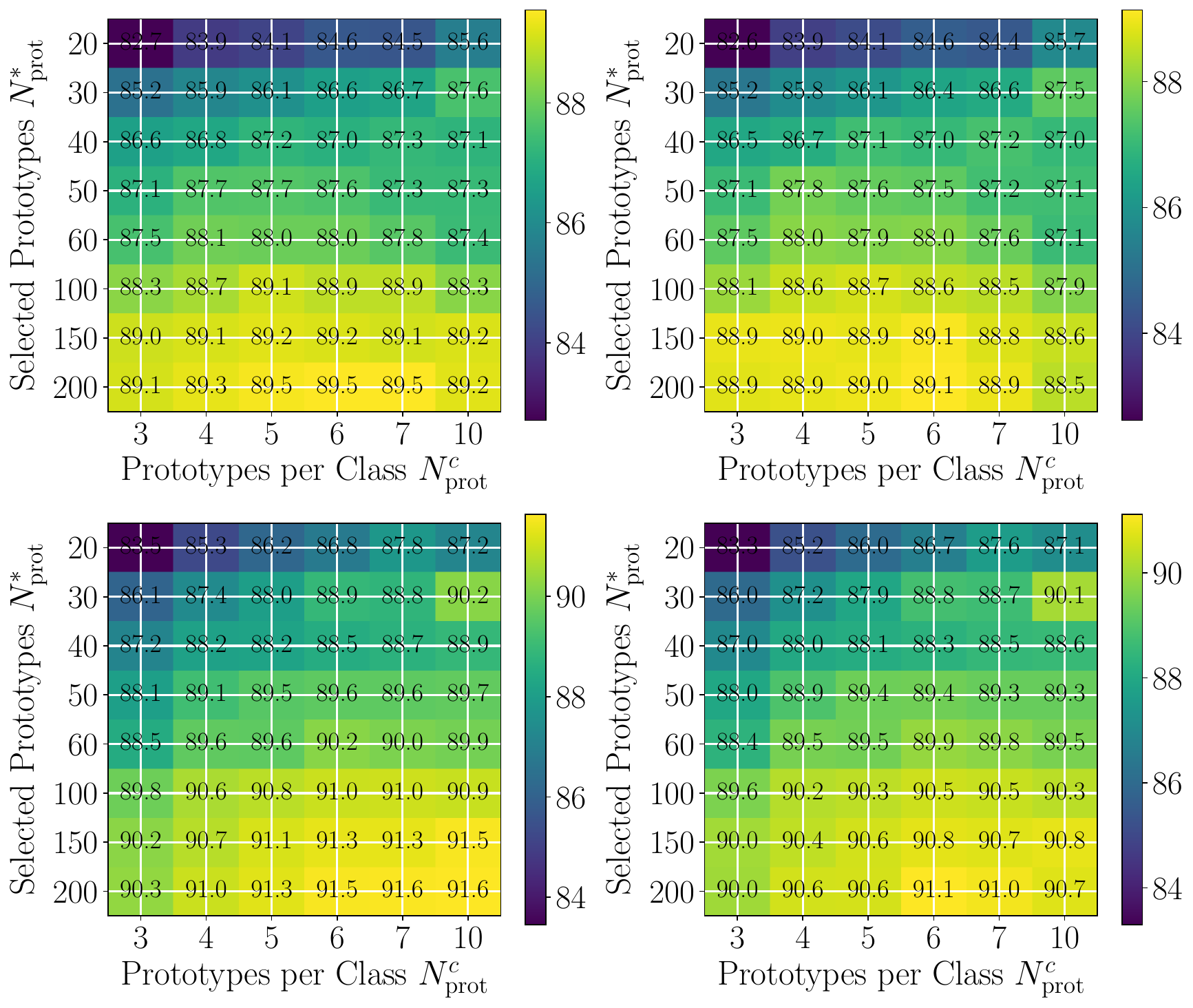}
  \caption{\textbf{Fine-tune vs.\ projected accuracy (\%).} Across the prototype budget ($N_{\mathrm{prot}}^{*}$ rows, $N_{\mathrm{prot}}^{c}$ columns), CUB-200-2011 (top row) and Stanford Cars (bottom row); fine-tune accuracy left, projected right. }
  \label{fig:budget-ftacc}
\end{figure}

\begin{figure}[t]
  \centering
  \includegraphics[width=\linewidth]{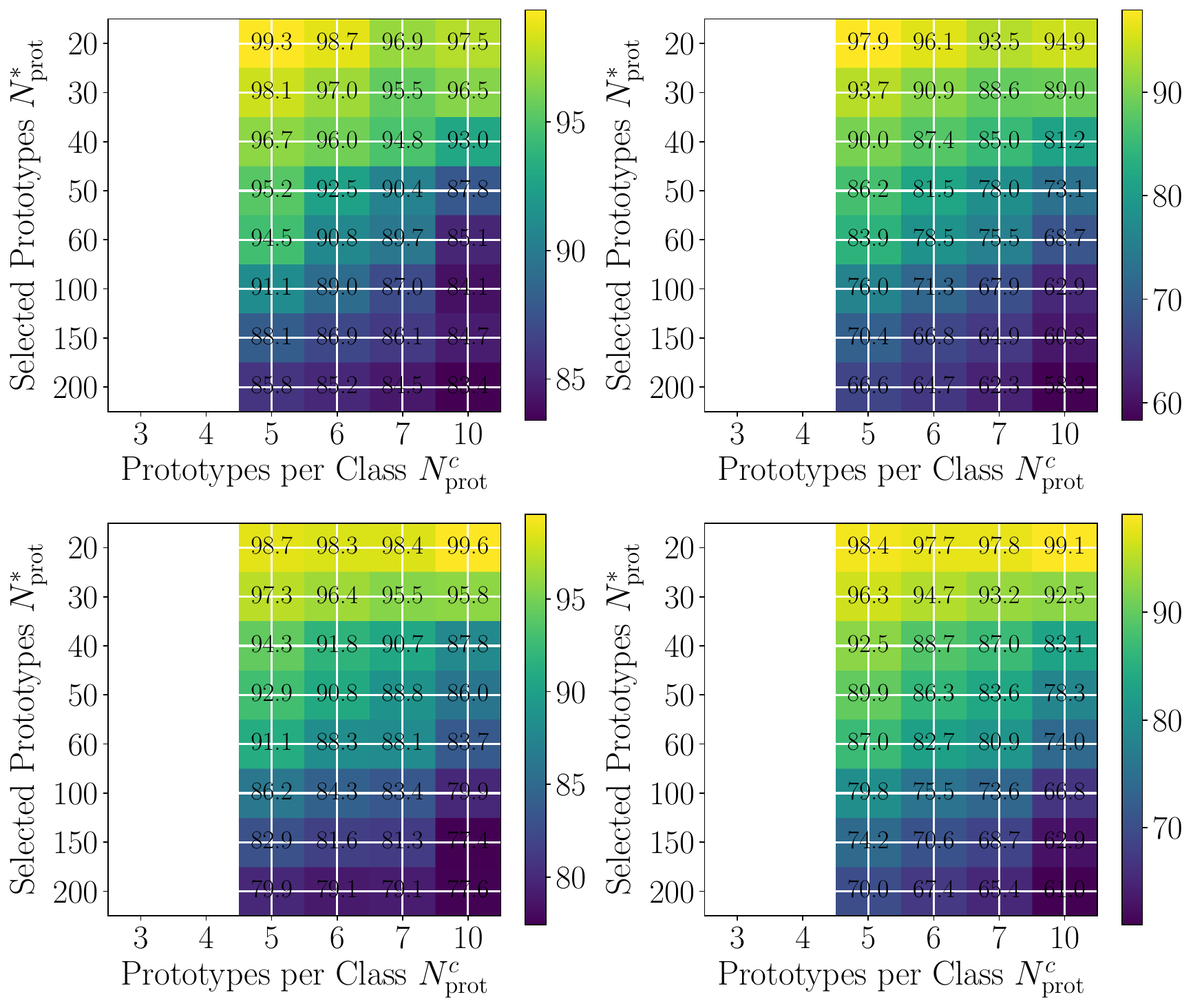}
  \caption{\textbf{Spatial diversity across the prototype budget.} SD@5 (left) and SID@5 (right) for CUB-200-2011 (top row) and Stanford Cars (bottom row). Brighter is higher. $N_{\mathrm{prot}}^{c}<5$ columns are blank because SD@5/SID@5 require at least five prototypes per class.}
  \label{fig:budget-diversity}
\end{figure}

\begin{figure}[t]
  \centering
  \includegraphics[width=\linewidth]{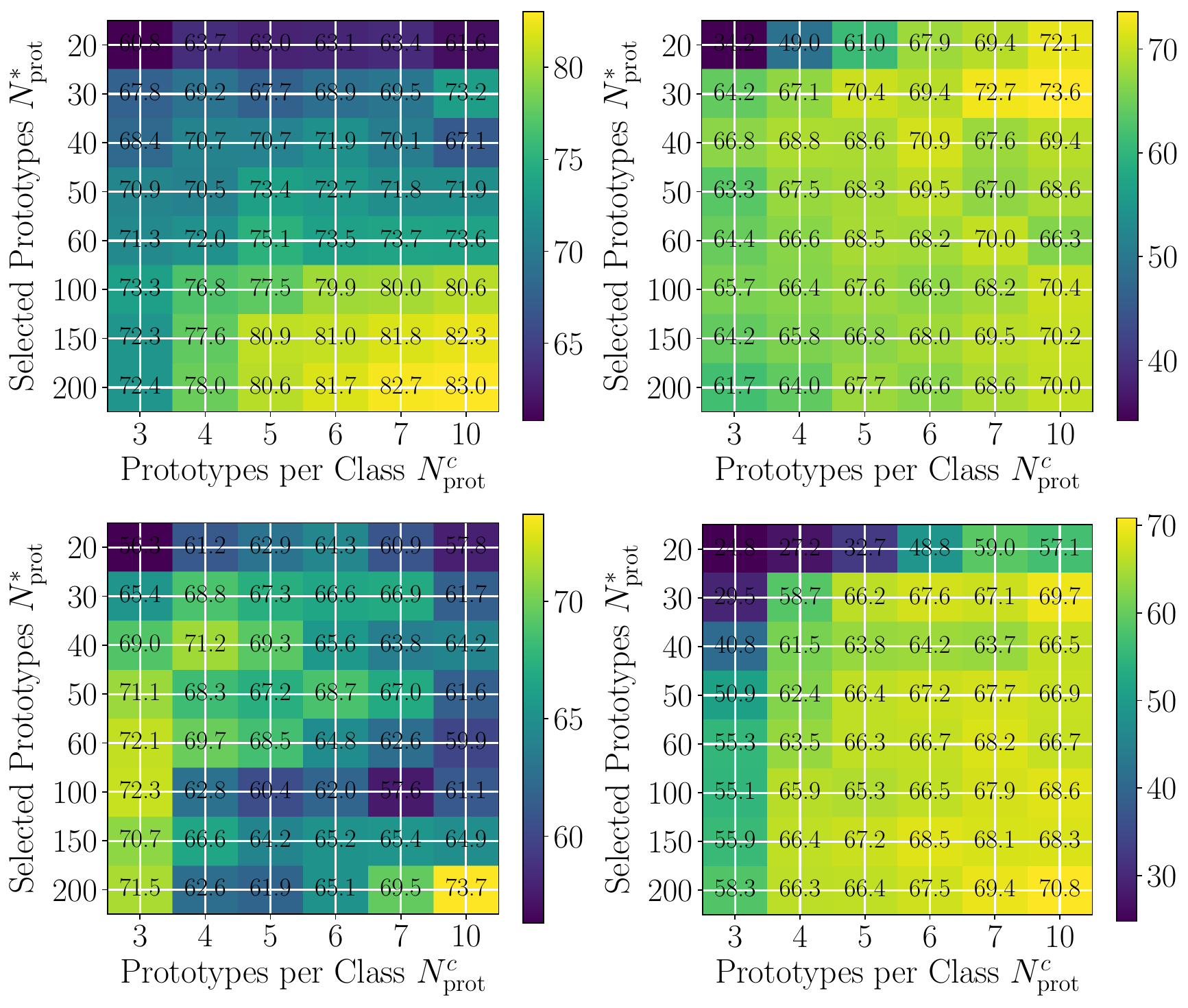}
  \caption{\textbf{Alignment and Simulability across the prototype budget.} LCKA (left) and Simulability on CUB-200-2011 (top) and Stanford Cars (bottom), across the prototype budget ($N_{\mathrm{prot}}^{*}$ rows, $N_{\mathrm{prot}}^{c}$ columns). }
  \label{fig:budget-cars}
\end{figure}

This appendix extends the CUB-200-2011 prototype-budget ablation of the main text (Figure~\ref{fig:ablation-budget}) to Stanford Cars and reports the full spatial-diversity metrics. Figure~\ref{fig:budget-ftacc} places fine-tune accuracy next to projected accuracy for both datasets, Figure~\ref{fig:budget-diversity} groups the spatial-diversity metrics (SD@5 and SID@5) for both datasets, and Figure~\ref{fig:budget-cars} reports LCKA and Simulability for both datasets across the budget. The budget ablation is its own sweep, so settings it shares with the main experiments are independent reruns, not the same numbers. Small differences between the two follow from the runs sharing seeds but not hardware, several GPU operations being nondeterministic across devices (Appendix~\ref{app:implementation}).

Accuracy is governed almost entirely by the total budget $N_{\mathrm{prot}}^{*}$ on both datasets: on Cars projected accuracy climbs from $83.3\%$ at the smallest budget to $91.1\%$ at the largest and then saturates, while the prototypes-per-class $N_{\mathrm{prot}}^{c}$ shifts it by only about a point (Figure~\ref{fig:budget-ftacc}). Fine-tune and projected accuracy track each other across the whole grid, so grounding the prototypes in real patches costs little everywhere, not only at the operating points.
Read against the class count, the sweep says how far the pool can be compressed. On CUB-200-2011, halving it from $200$ to $100$ prototypes, from roughly one per class to one per two, costs $0.3$ points of projected accuracy ($89.0 \to 88.7$ at $N_{\mathrm{prot}}^{c} = 5$); a quarter of the class count costs $1.4$ ($87.6$) and a tenth $4.9$ ($84.1$). Stanford Cars behaves similarly across the same four budgets ($90.6 \to 90.3 \to 89.4 \to 86.0$).

The prototypes-per-class count matters mainly when the pool is small. At $N_{\mathrm{prot}}^{*} = 20$ on CUB-200-2011, moving $N_{\mathrm{prot}}^{c}$ from $3$ to $10$ is worth $3.1$ points ($82.6 \to 85.7$): with so few prototypes selected, a class needs several of them to be described at all. At $N_{\mathrm{prot}}^{*} = 200$ the same move barely registers, and runs slightly \emph{downwards}, the pool now being large enough that a class finds the evidence it needs whichever few it is assigned. 

The interpretability metrics behave consistently across datasets. On Cars, Simulability shows the clearest budget dependence, improving markedly with both prototype counts (Figure~\ref{fig:budget-cars}). Backbone alignment and spatial diversity trade off along the total budget: as $N_{\mathrm{prot}}^{*}$ grows, LCKA rises (Figures~\ref{fig:ablation-budget} and~\ref{fig:budget-cars}) while spatial diversity (SD@5, SID@5) falls from its peak at the most compact settings (Figure~\ref{fig:budget-diversity}). The LCKA rise is weaker on Cars than on CUB-200-2011. 

This budget trade-off between alignment and diversity mirrors the one seen for the conservation weight (Appendix~\ref{app:cofs-tradeoff}): as the total budget $N_{\mathrm{prot}}^{*}$ grows, more selected directions span more of the backbone's geometry and LCKA rises. At the same time a class's top-weighted prototypes are drawn from a larger, more spatially, yet not necessarily semantically, redundant pool and increasingly peak on the same salient region. Therefore, SD@5 falls from its peak at the most compact settings with increasing budget. As already emphasised, the narrowing need not be a loss: several prototypes sharing a peak patch can encode distinct reasons, not redundancy (Appendix~\ref{app:spatial-diversity}). 

Under CoFS a single weight lifts alignment and Simulability together, whereas across the budget they follow different axes, LCKA mainly the total count $N_{\mathrm{prot}}^{*}$ and Simulability mainly the per-class count $N_{\mathrm{prot}}^{c}$, so LCKA and Simulability do not move in step here as they do there.

\paragraph{Full-map diversity (SID@5).} Figure~\ref{fig:budget-diversity} also reports SID@5, the spatial-diversity score introduced by QPM~\citep{norrenbrockQPMDiscreteOptimization2025} and reused by DINO-QPM~\citep{zimmermann2026dino-qpm}. Where our SD@5 counts only each prototype's single peak patch (Eq.~\ref{eq:sd}), SID@5 aggregates over the full similarity map, rewarding prototypes whose response stays spread out instead of collapsing onto one patch. It is not classification-relevant for our model, which reads prototypes through max pooling and so sees only the peak; we include it purely as a representative full-map view of prototype behaviour. Read this way it declines more steeply with the total budget than SD@5, and would fall further still without the above-mean masking we apply to the maps, which suppresses diffuse off-peak response and keeps each map localised.

\section{Prototype Grounding Loss}
\label{app:pg}
\begin{figure}[t]
  \centering
  \includegraphics[width=\linewidth]{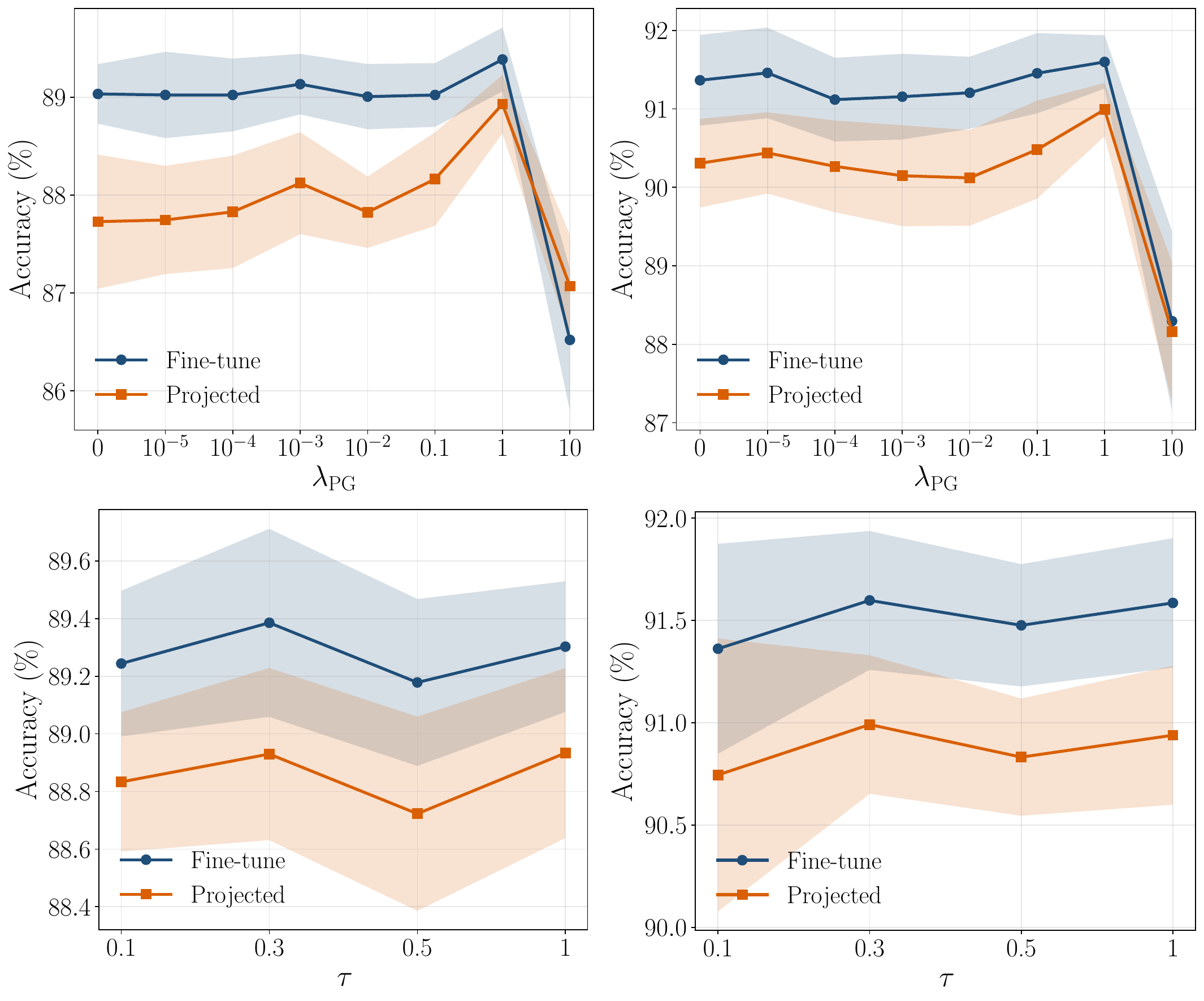}
  \caption{\textbf{Prototype-grounding ablations.} Fine-tune vs.\ projected accuracy on CUB-200-2011 (left) and Stanford Cars (right). \emph{Top:} grounding weight $\lambda_{\mathrm{PG}}$ at $\tau = 0.3$; the projection gap closes as $\lambda_{\mathrm{PG}}$ grows, is best near $\lambda_{\mathrm{PG}} = 1$, and both collapse at over-grounding $\lambda_{\mathrm{PG}} = 10$. \emph{Bottom:} temperature $\tau$ at $\lambda_{\mathrm{PG}} = 1$. Bands are $\pm 1$ standard deviation.}
  \label{fig:pg}
\end{figure}

The prototype grounding loss $\mathcal{L}_{\mathrm{PG}}$ (Eq.~\ref{eq:pg}) pulls each selected prototype toward its most similar training patch during fine-tuning, with weight $\lambda_{\mathrm{PG}}$ and temperature $\tau$, so that the final projection step, which replaces every prototype with its nearest patch, barely changes accuracy; without it, projection opens a gap between the fine-tuned and projected models. The main text (Table~\ref{tab:pg}) compares no grounding with $\lambda_{\mathrm{PG}} = 1$; here we give the full sweep. Figure~\ref{fig:pg} (top) gives the full grounding-weight sweep at $\tau = 0.3$: accuracy is stable for small $\lambda_{\mathrm{PG}}$, the projected model rises toward the fine-tuned one as $\lambda_{\mathrm{PG}}$ approaches $1$ (closing the projection gap), and over-grounding at $\lambda_{\mathrm{PG}} = 10$ collapses both. Its bottom row sweeps the temperature $\tau$.

\section{Generality Across Backbones}
\label{app:backbones}
We test whether ProtoQPM's behaviour generalises beyond the main DINOv2-B/14 setting along two axes: across six frozen backbones (the three DINOv2 sizes S/14, B/14, and L/14, plus DINOv3 ViT-B/16, SigLIP\,2, and I-JEPA ViT-H/14) on all four fine-grained datasets at the $(200, 6)$ budget, and to large-scale ImageNet-1k. We tell the backbone story from two compact comparisons, then turn to dataset scale (Appendix~\ref{app:imagenet-scale}); the per-stage tables with the full interpretability suite are collected in Appendix~\ref{app:full-backbone-tables}.

\subsection{Comparing the Approaches}
\begin{table*}[!t]
  \centering
  \setlength{\tabcolsep}{5pt}
  \renewcommand{\arraystretch}{1.2}
  \begin{tabular}{ll cc>{\columncolor{oursrow}}c !{\vrule} cc}
    \toprule
    & & \multicolumn{3}{c}{ProtoQPM Stages (Ours)} & \multicolumn{2}{!{\vrule}c}{Reference} \\
    \cmidrule(lr){3-5}\cmidrule(lr){6-7}
    Dataset & Backbone & Dense & Fine-tune & Projected & Lin. Probe & DINO-QPM \\
    \midrule
    \multirow{6}{*}{\shortstack[l]{CUB-200-2011\\ \citep{wahCaltechUCSDBirds2002011Dataset2011}}}
       & S/14            & 85.3\stdv{0.3} & 86.4\stdv{0.3} & 85.8\stdv{0.4} & \textbf{87.2}\stdv{0.2} & \underline{86.9}\stdv{0.1} \\
       & B/14            & 89.5\stdv{0.2} & 89.5\stdv{0.3} & 89.1\stdv{0.3} & \underline{89.7}\stdv{0.1} & \textbf{90.2}\stdv{0.1} \\
       & L/14            & 89.4\stdv{0.3} & 85.5\stdv{0.3} & 85.0\stdv{0.4} & \textbf{90.4}\stdv{0.0} & \underline{90.0}\stdv{0.1} \\
       \cmidrule(lr){2-7}
       & DINOv3 ViT-B/16 & 88.3\stdv{0.2} & 88.5\stdv{0.2} & 88.3\stdv{0.3} & \textbf{90.0}\stdv{0.1} & \underline{88.8}\stdv{0.1} \\
       & SigLIP\,2       & \underline{80.8}\stdv{0.3} & 79.7\stdv{0.3} & 78.8\stdv{0.5} & 78.1\stdv{0.2} & \textbf{84.7}\stdv{0.1} \\
       & I-JEPA ViT-H/14 & 61.4\stdv{1.6} & \underline{62.6}\stdv{0.7} & 60.8\stdv{1.0} & 42.6\stdv{0.3} & \textbf{70.2}\stdv{0.4} \\
    \midrule\midrule
    \multirow{6}{*}{\shortstack[l]{Stanford Cars\\ \citep{krause3DObjectRepresentations2013}}}
       & S/14            & 84.6\stdv{0.6} & \underline{85.5}\stdv{0.2} & 84.4\stdv{0.3} & 85.4\stdv{0.2} & \textbf{89.6}\stdv{0.1} \\
       & B/14            & \underline{92.5}\stdv{0.2} & 91.6\stdv{0.4} & 91.1\stdv{0.4} & 91.3\stdv{0.1} & \textbf{93.7}\stdv{0.1} \\
       & L/14            & \underline{94.1}\stdv{0.2} & 90.3\stdv{0.8} & 89.6\stdv{0.9} & 93.3\stdv{0.0} & \textbf{94.6}\stdv{0.1} \\
       \cmidrule(lr){2-7}
       & DINOv3 ViT-B/16 & 93.8\stdv{0.2} & 93.4\stdv{0.1} & 93.3\stdv{0.1} & \underline{94.2}\stdv{0.0} & \textbf{94.3}\stdv{0.1} \\
       & SigLIP\,2       & \underline{94.7}\stdv{0.2} & 93.8\stdv{0.2} & 93.5\stdv{0.3} & 92.2\stdv{0.1} & \textbf{95.0}\stdv{0.1} \\
       & I-JEPA ViT-H/14 & 41.8\stdv{1.7} & \underline{43.2}\stdv{1.1} & 38.9\stdv{1.0} & 19.3\stdv{0.1} & \textbf{44.8}\stdv{1.4} \\
    \midrule\midrule
    \multirow{6}{*}{\shortstack[l]{Stanford Dogs\\ \citep{khosla2011stanforddogs}}}
       & S/14            & 79.5\stdv{0.3} & \underline{82.4}\stdv{0.1} & 81.5\stdv{0.2} & 81.9\stdv{0.2} & \textbf{83.4}\stdv{0.2} \\
       & B/14            & 86.3\stdv{0.3} & \underline{87.6}\stdv{0.3} & 86.9\stdv{0.4} & 86.9\stdv{0.0} & \textbf{88.3}\stdv{0.2} \\
       & L/14            & 87.3\stdv{0.2} & 86.9\stdv{0.2} & 85.8\stdv{0.5} & \textbf{89.6}\stdv{0.1} & \underline{89.4}\stdv{0.1} \\
       \cmidrule(lr){2-7}
       & DINOv3 ViT-B/16 & 85.7\stdv{0.4} & \underline{87.6}\stdv{0.1} & 87.4\stdv{0.2} & 87.5\stdv{0.1} & \textbf{88.0}\stdv{0.2} \\
       & SigLIP\,2       & 81.1\stdv{0.5} & \underline{81.9}\stdv{0.2} & 81.0\stdv{0.4} & 77.3\stdv{0.1} & \textbf{84.0}\stdv{0.2} \\
       & I-JEPA ViT-H/14 & \underline{80.3}\stdv{0.2} & 79.6\stdv{0.3} & 79.2\stdv{0.4} & 76.8\stdv{0.1} & \textbf{80.6}\stdv{0.3} \\
    \midrule\midrule
    \multirow{6}{*}{\shortstack[l]{FGVC-Aircraft\\ \citep{maji2013fgvc}}}
       & S/14            & 75.2\stdv{0.3} & \underline{76.9}\stdv{0.7} & 75.2\stdv{0.6} & 69.1\stdv{0.3} & \textbf{80.1}\stdv{0.7} \\
       & B/14            & \underline{84.2}\stdv{0.8} & 82.6\stdv{0.9} & 81.5\stdv{1.0} & 72.0\stdv{0.4} & \textbf{87.6}\stdv{0.5} \\
       & L/14            & \underline{88.9}\stdv{0.6} & 83.1\stdv{1.0} & 81.7\stdv{1.0} & 73.3\stdv{0.1} & \textbf{91.5}\stdv{0.2} \\
       \cmidrule(lr){2-7}
       & DINOv3 ViT-B/16 & 87.1\stdv{0.3} & \underline{87.4}\stdv{0.7} & 87.0\stdv{0.6} & 83.1\stdv{0.2} & \textbf{88.1}\stdv{0.3} \\
       & SigLIP\,2       & 81.4\stdv{0.3} & \underline{82.0}\stdv{0.3} & 80.5\stdv{0.6} & 76.6\stdv{0.2} & \textbf{84.7}\stdv{0.5} \\
       & I-JEPA ViT-H/14 & \textbf{64.2}\stdv{0.6} & 60.5\stdv{1.3} & 56.6\stdv{2.0} & 25.4\stdv{0.1} & \underline{61.3}\stdv{1.4} \\
    \bottomrule
  \end{tabular}
  \caption{\textbf{Accuracy across the pipeline.} Test accuracy at the three \emph{ProtoQPM stages} (dense, fine-tune, and the final projected model, shaded) and the \emph{Reference} models that use no prototypes (linear probe, DINO-QPM). Per row the highest accuracy is in bold and the second highest underlined. The per-stage tables with the full interpretability suite are in Appendix~\ref{app:full-backbone-tables}.}
  \label{tab:backbone-ladder}
\end{table*}

Table~\ref{tab:backbone-ladder} reports every stage of both branches together, making it easy to see how the interpretable model compares to its references along the pipeline. The feature-based branch holds up everywhere: DINO-QPM (the MLP adapter and BLDD binary decision layer, no prototypes) matches the linear probe at every backbone, and clearly exceeds it where the raw features are weak, so the adapter, feature selection, and binary decision layer cost nothing against the raw-feature floor. ProtoQPM stays close to this reference but does give up some accuracy to it, and this gap is not in the grounding: the fine-tune-to-projected step, which grounds the selected prototypes onto real patches, barely moves accuracy on the DINOv2 and DINOv3 backbones. That the projected model stays this close to the fine-tuned one across every backbone is the prototype grounding loss $\mathcal{L}_{\mathrm{PG}}$ (Appendix~\ref{app:pg}) marginalising the gap. The accuracy the prototypes cost is real, and where it falls depends on the backbone.

The three DINOv2 sizes on CUB-200-2011 show the pattern most cleanly. At the small backbone the prototypes cost accuracy already at the dense stage, where the prototype model sits below the prototype-free DINO-QPM before any selection or grounding, and fine-tuning does not close that gap. As the backbone grows to base and then large, the dense stage catches up to DINO-QPM, so the prototype representation itself becomes essentially free, but the cost reappears at fine-tuning, when the prototypes are QP-selected and the binary decision layer is fit, and there it can reach several points. So the accuracy ProtoQPM trades for interpretability moves with backbone scale, from the prototype representation at the small backbone to the prototype-selection step at the large one. The same split holds across the other datasets and the non-DINOv2 backbones, where the gap is often wider than on CUB, several points on the weaker SigLIP\,2 and I-JEPA. ProtoQPM remains a competitive interpretable alternative throughout, but the cost is genuine, and seeing where it falls points to how it might be closed.

The remaining accuracy gap arises in the prototype mechanism in combination with the BLDD layer. The adapter topology was tuned once, on DINOv2-B/14 and CUB-200-2011, for both DINO-QPM and ProtoQPM, each settling at its own optimal depth there: four MLP layers for DINO-QPM and two for ProtoQPM, whose prototype layer adds capacity of its own. Deepening ProtoQPM to match DINO-QPM does not close the gap, and at matched two-layer depth DINO-QPM still leads, so adapter capacity does not explain the gap (Appendix~\ref{app:mlp}, Table~\ref{tab:adapter-depth}).

The no-CLS backbones sharpen this reading. On SigLIP\,2, which exposes no global CLS token, the projected model already exceeds the pooled-patch linear probe on every dataset (e.g.\ CUB-200-2011 $78.8$ vs $78.1$) yet still trails DINO-QPM by several points, so a missing global descriptor does not explain this residual. Whether this cost is specific to our adapter-and-prototype design or common to prototype methods more broadly we cannot yet say, since the prototype competitors are run only on DINOv2-B/14; testing them on backbones such as SigLIP\,2 is an interesting direction for future work. Were the cost design-specific, the modular split between the MLP transformation and the prototype layer offers a lever: the prototype mechanism could be adapted, or merged with other prototype approaches, over the same aligned features. We localise this cost but stop short of a full mechanistic account: whether it stems from the compression to few prototypes, from the pooling and thresholding that turn patch similarities into scores, or from the assignment of prototypes to classes is left to future work.

One lever we do test directly is whether a global descriptor could supply accuracy the patch prototypes lack, which the next subsection probes through the CLS token.

\subsection{CLS Token vs.\ Pooled Patches}
\label{app:cls-token}
ProtoQPM classifies from the spatial patch features and never reads the global feature vector, so it cannot use the backbone's CLS token; its global descriptor is effectively the pooled patch representation. The linear probe, in contrast, reads the backbone's global vector, which for the CLS-bearing backbones (DINOv2, DINOv3) is the CLS token. The comparison above already shows this global descriptor is not what lets the reference models reach their accuracy: DINO-QPM matches the linear probe using only pooled patch features, with no CLS token. The question we ask here is the forward-looking one: could the CLS token, if a model could read it, add accuracy \emph{on top of} the pooled patches and help close the small residual gap at the largest backbone?

DINO-QPM is the natural place to test this. Like ProtoQPM it defaults to the pooled patch descriptor, but because its classifier consumes a single global descriptor, the CLS token slots in by simply swapping the descriptor, whereas ProtoQPM's patch-prototype mechanism has no comparable entry point for it. We run DINO-QPM with either descriptor and compare the CLS token $\boldsymbol{z}_{\mathrm{cls}}$ against the pooled descriptor $\boldsymbol{z}_{\mathrm{pool}}$ (the mean of the patch tokens); the patch feature maps are identical between the two, so any difference is attributable to the global descriptor alone. Table~\ref{tab:cls-token} runs this on the DINOv2 sizes across all four datasets; the no-CLS backbones (SigLIP\,2, I-JEPA) are excluded, since $\boldsymbol{z}_{\mathrm{cls}}$ is undefined for them.

Pooled patches beat the CLS token in every cell, and the margin widens with backbone size, most sharply at DINOv2-L/14 on FGVC-Aircraft ($91.5$ vs.\ $64.6$, where the CLS run is also unstable). So for the feature-based model there is no free accuracy in the global descriptor. This is only an indicator for the prototype case: a prototype model reads its evidence through patch prototypes and might exploit a global token through a different mechanism than the pooled-descriptor swap tested here. But the DINO-QPM result gives no reason to expect the CLS token to carry accuracy the pooled patches lack, directly incorporating it into the prototype model to improve accuracy is yet left for future work.

\begin{table}[!ht]
  \centering
  \setlength{\tabcolsep}{0.6mm}
  \renewcommand{\arraystretch}{1.2}
  \small
  \begin{tabular}{ll cc cc}
    \toprule
    \multirow{2}{*}{Dataset} & \multirow{2}{*}{Size}
      & \multicolumn{2}{c}{DINO-QPM} & \multirow{2}{*}{\shortstack{ProtoQPM\\(Ours)}} & \multirow{2}{*}{\shortstack{Linear\\Probe}} \\
    \cmidrule(lr){3-4}
      & & $\boldsymbol{z}_{\mathrm{cls}}$ & $\boldsymbol{z}_{\mathrm{pool}}$ & & \\
    \midrule
    \multirow{3}{*}{CUB-200-2011}
      & S/14 & 86.4\stdv{0.4} & \underline{86.9}\stdv{0.1} & 85.8\stdv{0.4} & \textbf{87.2}\stdv{0.2} \\
      & B/14 & 88.6\stdv{0.7} & \textbf{90.2}\stdv{0.1} & 89.1\stdv{0.3} & \underline{89.7}\stdv{0.1} \\
      & L/14 & 85.5\stdv{1.3} & \underline{90.0}\stdv{0.1} & 85.0\stdv{0.4} & \textbf{90.4}\stdv{0.0} \\
    \midrule
    \multirow{3}{*}{Stanford Cars}
      & S/14 & 85.0\stdv{0.4} & \textbf{89.6}\stdv{0.1} & 84.4\stdv{0.3} & \underline{85.4}\stdv{0.2} \\
      & B/14 & 91.0\stdv{0.4} & \textbf{93.7}\stdv{0.1} & 91.1\stdv{0.4} & \underline{91.3}\stdv{0.1} \\
      & L/14 & 91.8\stdv{0.5} & \textbf{94.6}\stdv{0.1} & 89.6\stdv{0.9} & \underline{93.3}\stdv{0.0} \\
    \midrule
    \multirow{3}{*}{Stanford Dogs}
      & S/14 & \underline{81.9}\stdv{0.1} & \textbf{83.4}\stdv{0.2} & 81.5\stdv{0.2} & \underline{81.9}\stdv{0.2} \\
      & B/14 & \underline{87.4}\stdv{0.2} & \textbf{88.3}\stdv{0.2} & 86.9\stdv{0.4} & 86.9\stdv{0.0} \\
      & L/14 & 89.0\stdv{0.3} & \underline{89.4}\stdv{0.1} & 85.8\stdv{0.5} & \textbf{89.6}\stdv{0.1} \\
    \midrule
    \multirow{3}{*}{FGVC-Aircraft}
      & S/14 & 73.7\stdv{1.8} & \textbf{80.1}\stdv{0.7} & \underline{75.2}\stdv{0.6} & 69.1\stdv{0.3} \\
      & B/14 & 77.3\stdv{1.4} & \textbf{87.6}\stdv{0.5} & \underline{81.5}\stdv{1.0} & 72.0\stdv{0.4} \\
      & L/14 & 64.6\stdv{11.8} & \textbf{91.5}\stdv{0.2} & \underline{81.7}\stdv{1.0} & 73.3\stdv{0.1} \\
    \bottomrule
  \end{tabular}%
  \caption{\textbf{CLS token vs.\ pooled patches.} DINO-QPM accuracy (\%) with the global descriptor set to the CLS token ($\boldsymbol{z}_{\mathrm{cls}}$) vs.\ the mean of the patch tokens ($\boldsymbol{z}_{\mathrm{pool}}$), across the DINOv2 sizes and four datasets, testing whether the CLS token could add accuracy over the pooled descriptor. The reference columns repeat ProtoQPM projected accuracy (Table~\ref{tab:backbone-sizes-full}) and linear-probe accuracy (Table~\ref{tab:linear-probe-backbones}). Within each row the best of the four approaches is in bold and the second best underlined.}
  \label{tab:cls-token}
\end{table}

\subsection{Scaling to ImageNet}
\label{app:imagenet-scale}
Beyond the four fine-grained benchmarks, ProtoQPM runs unchanged on large-scale ImageNet-1k, the same pipeline at both reported budgets, extending the generality tested above from the backbone axis to dataset scale. The larger scale is another informative test of two of these properties: how faithfully the adapter preserves the frozen backbone (alignment) and how readable the learned units remain (Simulability). Table~\ref{tab:cosine-cka} gathers both, contrasting ProtoQPM with the non-prototypical DINO-QPM baseline on CUB-200-2011 and on ImageNet.

Consider alignment first. Because these feature spaces are largely angular, with direction carrying the meaning, the CKA kernel matched to their geometry is the cosine kernel, whereas standard linear CKA additionally scores per-patch magnitude, an axis of little semantic weight here (Appendix~\ref{app:lcka}). The two agree on CUB, where both rank ProtoQPM's conserved adapter far above the deeper, conservation-free DINO-QPM adapter, so at fine-grained scale the choice is immaterial. At ImageNet scale the kernels diverge: linear CKA collapses for both models to values far below the CUB range ($4.8$ for ProtoQPM, $6.7$ for DINO-QPM), too low to be informative about angular alignment, because at thousand-class breadth the per-patch magnitude it also scores, which the conservation loss never constrains, dominates the number and leaves it uninformative about angular alignment. The cosine kernel, which measures the angular alignment CoFS actually conserves, places ProtoQPM well clear of the baseline while still cleanly separating the two models, so it is not a kernel that merely inflates every score. A genuine but far smaller residual remains: cosine alignment on ImageNet sits below CUB, so backbone alignment is truly somewhat lower at scale, though the linear number overstates that drop by an order of magnitude. We therefore report the standard linear LCKA where it is valid, on the fine-grained benchmarks, where it agrees with the matched cosine kernel on CUB (Table~\ref{tab:cosine-cka}), and turn to the cosine kernel only at ImageNet scale, where linear CKA becomes magnitude-dominated.

Consider Simulability next. ProtoQPM's grounded prototypes stay more simulable than the raw feature dimensions the DINO-QPM baseline scores at both scales. On ImageNet Simulability falls for both models, but DINO-QPM's collapses to near-zero, whereas ProtoQPM's grounded prototypes retain a modest but non-trivial value: anchoring each unit in a concrete training patch keeps it more readable against the reference than an abstract feature dimension as the label space broadens. ProtoQPM's relative advantage is therefore largest where the label space is broadest, even as absolute Simulability declines for both.

\begin{table}[t]
\centering
\small
\setlength{\tabcolsep}{1mm}
\begin{tabular}{llccc}
\toprule
Model & Dataset & Linear & Cosine & Simul. \\
\midrule
ProtoQPM & CUB-200-2011 & $81.4$\stdv{0.8} & $89.0$\stdv{0.2} & $67.9$\stdv{1.3} \\
DINO-QPM & CUB-200-2011 & $27.2$\stdv{1.8} & $47.7$\stdv{4.1} & $39.1$\stdv{2.3} \\
\midrule
ProtoQPM & ImageNet & $4.8$\stdv{0.1} & $48.6$\stdv{0.6} & $19.2$\stdv{1.7} \\
DINO-QPM & ImageNet & $6.7$\stdv{0.3} & $11.6$\stdv{0.6} & $3.6$\stdv{0.7} \\
\bottomrule
\end{tabular}%
\caption{\textbf{Backbone alignment and Simulability} for ProtoQPM and the non-prototypical DINO-QPM baseline on CUB-200-2011 and ImageNet. Linear and cosine CKA measure how much of the frozen backbone's geometry the adapter preserves; the magnitude-invariant cosine kernel recovers on ImageNet the ProtoQPM-over-baseline ordering that linear CKA loses, while ProtoQPM stays the more simulable of the two, the relative gap widening at scale.}
\label{tab:cosine-cka}
\end{table}

Table~\ref{tab:imagenet-results} reports accuracy alongside class-independence and spatial diversity on ImageNet-1k. ProtoQPM's projected accuracy is on par with the linear probe and within a few points of the prototype-free DINO-QPM baseline, echoing the small accuracy gaps seen on the fine-grained datasets. Class-independence and spatial diversity both stay in the same healthy regime as at small scale, so the prototype mechanism carries its fine-grained behaviour to thousand-class breadth intact.

\begin{table}[t]
\centering
\small
\setlength{\tabcolsep}{4pt}
\renewcommand{\arraystretch}{1.1}
\begin{tabular}{l ccc}
\toprule
Method & Top-1 Acc.\ $\uparrow$ & CI\ $\uparrow$ \\
\midrule
Linear Probe & 81.1\stdv{0.1} & 99.8\stdv{0.0}  \\
DINO-QPM & 84.4\stdv{0.1} & 97.9\stdv{0.1} \\
\rowcolor{oursrow}\textbf{ProtoQPM (Ours)} & 81.5\stdv{0.3} & 99.4\stdv{0.0} \\
\bottomrule
\end{tabular}
\caption{\textbf{ImageNet-1k results.} Top-1 accuracy and class-independence for ProtoQPM, the linear probe, and the non-prototypical DINO-QPM baseline.}
\label{tab:imagenet-results}
\end{table}

\subsection{A Dermatology Benchmark: Fitzpatrick17k}
\label{app:fitzpatrick}
To test a domain closer to regulated use, we add Fitzpatrick17k \citep{groh2021fitzpatrick}, a dermatology benchmark, on a random split ($12{,}751$ training and $3{,}826$ test images) with the five seeds and the DINOv2-B/14 backbone of the main experiments; ProtoQPM runs at $(100, 5)$ and DINO-QPM at $(50, 5)$. ProtoQPM beats a linear probe on the same backbone: its projected accuracy is $52.7$ against $44.9$ (Table~\ref{tab:fitzpatrick}), with markedly more simulable prototypes. As on the fine-grained datasets, the prototype-free DINO-QPM stays more accurate. Table~\ref{tab:fitzpatrick-skin} splits accuracy by Fitzpatrick skin type: ProtoQPM is more accurate than the linear probe for every type.

\begin{table*}[t]
  \centering
  \small
  \setlength{\tabcolsep}{5pt}
  \begin{tabular}{l ccccc}
    \toprule
    Model & Acc. & Simul. & LCKA & CI & CI min \\
    \midrule
    Linear probe & 44.9\stdv{0.2} & 34.7 & 100.0 & 96.0 & 95.5 \\
    \midrule
    DINO-QPM, dense & 55.7\stdv{0.8} & -- & -- & 93.6 & 83.9 \\
    DINO-QPM, fine-tuned & \textbf{59.6}\stdv{0.2} & 16.4\stdv{2.2} & 13.1\stdv{0.4} & 77.5\stdv{0.5} & 58.4 \\
    \midrule
    \rowcolor{oursrow}ProtoQPM, dense & 49.9\stdv{0.7} & 23.1 & -- & 94.1 & 89.6 \\
    \rowcolor{oursrow}ProtoQPM, fine-tuned & 55.0\stdv{0.7} & 36.5\stdv{1.9} & 57.9\stdv{1.3} & 93.2 & 85.3 \\
    \rowcolor{oursrow}ProtoQPM, projected & 52.7\stdv{0.5} & \textbf{52.0}\stdv{1.3} & 57.9\stdv{1.3} & 93.2\stdv{0.4} & 83.3 \\
    \bottomrule
  \end{tabular}
  \caption{\textbf{Fitzpatrick17k.} Accuracy and interpretability metrics along the pipeline, for ProtoQPM at $(100, 5)$, DINO-QPM at $(50, 5)$ and the linear probe; mean $\pm$ standard deviation over five seeds where available. The linear probe's LCKA is $100$ by construction.}
  \label{tab:fitzpatrick}
\end{table*}

\begin{table}[t]
  \centering
  \small%
  \setlength{\tabcolsep}{3pt}
  \begin{tabular}{l c cccc}
    \toprule
    \multirow{2}{*}{Type} & \multirow{2}{*}{\shortstack{Test\\ images}} & \multirow{2}{*}{\shortstack{Linear\\ probe}} & \multirow{2}{*}{\shortstack{DINO-\\ QPM}} & \multicolumn{2}{c}{ProtoQPM} \\
    \cmidrule(lr){5-6}
     & & & & fine-tuned & projected \\
    \midrule
    1 & 682  & 36.9 & 48.5 & 44.5 & 41.9 \\
    2 & 1144 & 40.9 & 54.1 & 48.7 & 45.9 \\
    3 & 747  & 48.3 & 64.9 & 60.9 & 58.8 \\
    4 & 608  & 52.3 & 71.2 & 66.2 & 64.1 \\
    5 & 369  & 52.9 & 69.3 & 65.1 & 62.9 \\
    6 & 155  & 39.0 & 57.0 & 54.1 & 52.6 \\
    unlabelled & 121 & 50.9 & 55.9 & 51.1 & 51.6 \\
    \bottomrule
  \end{tabular}
  \caption{\textbf{Fitzpatrick17k accuracy per skin type.} Top-1 accuracy (\%) by Fitzpatrick type, mean over five seeds.}
  \label{tab:fitzpatrick-skin}
\end{table}

\subsection{Frozen-Space Control}
\label{app:frozen-control}
Placing the prototypes and the BLDD layer directly in the frozen backbone space, without the adapter, shows that the adapter is needed. Removing it degrades accuracy on CUB-200-2011 from $89.1$ to $78.0$, and after projection from $88.7$ to $28.7$ (at $(100, 5)$; paired over the five seeds, $p \le 3\times10^{-3}$).

\section{Insertion/Deletion Faithfulness}
\label{app:insertion-deletion}
To check that ProtoQPM's prototype attributions are faithful to its decisions, we run a RISE-style insertion/deletion test~\citep{petsiuk2018rise} on the CUB-200-2011 test split. For each image we form the saliency map as a class-activation (Grad-CAM~\citep{selvarajuGradCAMVisualExplanations2020}) map over the patch grid: the target class' contribution at each patch, obtained by weighting the model's per-patch prototype activations by that class' prototype weights in the linear classification layer and summing, then upsampling to pixel resolution. The \emph{insertion} pass starts from a blanked image and reveals pixels in order of decreasing saliency, recording the target-class probability after each step; the \emph{deletion} pass starts from the full image and removes the most salient pixels first. The area under the resulting probability-versus-fraction curve (insertion AUC, higher is better; deletion AUC, lower is better) measures how concentrated the evidence is on the attributed regions.

Table~\ref{tab:insertion-deletion} reports ProtoQPM at $N_{\mathrm{prot}}^{*}{=}200$ and, matched to DINO-QPM's budget so that comparison is not confounded by prototype count, at $50$ prototypes, on the projected model over the five seeds, next to the ProtoPNet family and the recent vision-language method PRISM as reported by \citet{prism2025}. The insertion AUC sits well above the deletion AUC for both budgets, so the attributed regions carry most of the evidence. ProtoQPM improves on all three ProtoPNet variants on both insertion and deletion, despite reading its decision from a single shared, class-independent weight matrix instead of class-specific part prototypes, and its grounded-prototype saliency concentrates the class evidence far more than the prototype-free DINO-QPM baseline's abstract-feature saliency (insertion $69.9$ vs.\ $43.7$, diff $54.0$ vs.\ $32.6$). It falls short of the text-supervised PRISM: competitive on insertion, but well behind on deletion, where its AUC is about twice PRISM's. The cross-paper comparison is only indicative: although we sought as comparable a backbone as the reported numbers allow, the PRISM-family results use a CLIP ViT-B/16 backbone instead of our DINOv2-B/14, so this backbone difference, not the method alone, could be influencing the gap between the two approaches.

\begin{table}[!ht]
  \centering
  \small
  \setlength{\tabcolsep}{0.6mm}
  \renewcommand{\arraystretch}{1.2}
  \begin{tabular}{l ccc}
    \toprule
    Method & Deletion $\downarrow$ & Insertion $\uparrow$ & Diff $\uparrow$ \\
    \midrule
    ProtoPNet$^{\dagger}$          & 23.10          & 46.97          & 23.87 \\
    Support-ProtoPNet$^{\dagger}$  & 20.48          & 43.92          & 23.44 \\
    Trivial-ProtoPNet$^{\dagger}$  & 18.09          & 48.58          & 30.49 \\
    PRISM$^{\dagger}$              & \textbf{\phantom{0}7.84} & \textbf{77.67} & \textbf{69.83} \\
    \midrule
    DINO-QPM                          & \textbf{11.1}\stdv{0.4} & 43.7\stdv{1.1} & 32.6\stdv{1.0} \\
    \rowcolor{oursrow}ProtoQPM ($N^{*}_{\mathrm{prot}}{=}200$, Ours) & 15.9\stdv{0.3} & \textbf{69.9}\stdv{0.4} & \textbf{54.0}\stdv{0.5} \\
    ProtoQPM ($N^{*}_{\mathrm{prot}}{=}50$, Ours)                    & 14.1\stdv{0.6} & 61.3\stdv{0.9} & 47.2\stdv{1.1} \\
    \bottomrule
  \end{tabular}
  \caption{\textbf{Insertion/deletion faithfulness on CUB-200-2011 (\%).} Pixel-level RISE AUCs (Diff $=$ Insertion $-$ Deletion); $^{\dagger}$As reported by \citet{prism2025} on a comparable ViT-B/16 backbone. Best per column within each backbone group in bold.}
  \label{tab:insertion-deletion}
\end{table}

\begin{figure}[t]
  \centering
  \includegraphics[width=0.8\linewidth]{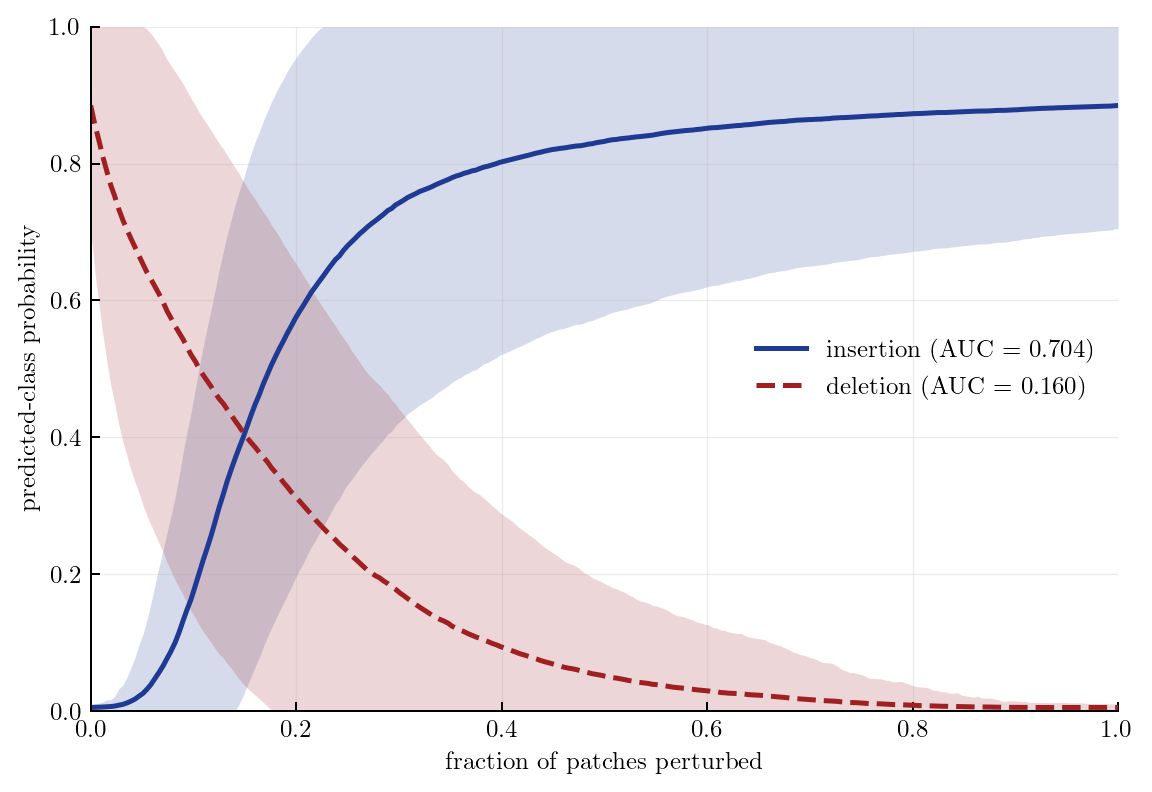}
  \caption{\textbf{Insertion/deletion curves on CUB-200-2011} (ProtoQPM). Mean predicted target-class probability as the highest-saliency patches are progressively inserted (blue, from a blank image) or deleted (red, from the full image), over the test split; shaded bands are $\pm 1$ std. Insertion AUC $70$, deletion AUC $16$.}
  \label{fig:insertion-deletion-summary}
\end{figure}

\begin{figure*}[t]
  \centering
  \includegraphics[width=0.32\linewidth]{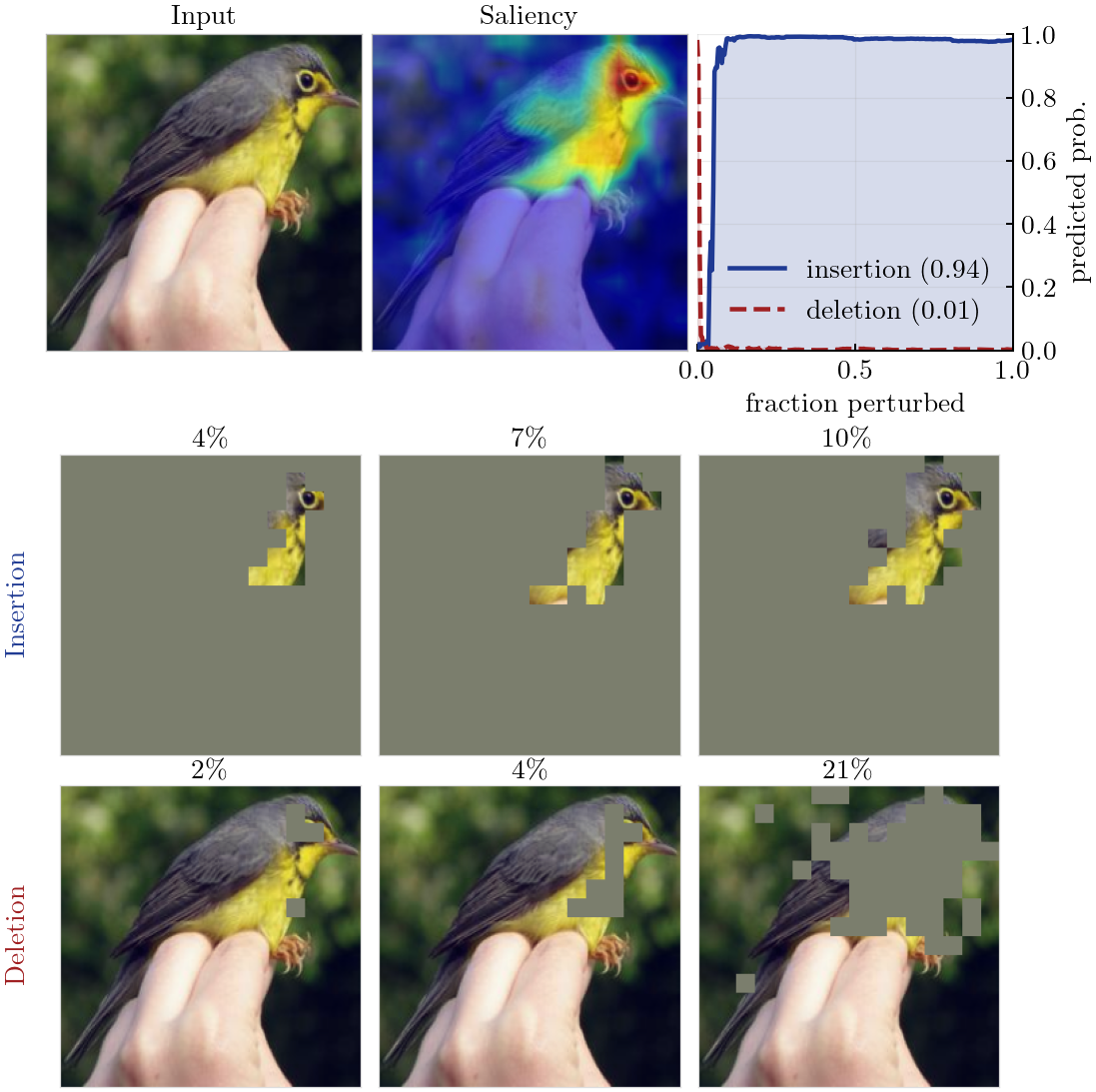}\hfill
  \includegraphics[width=0.32\linewidth]{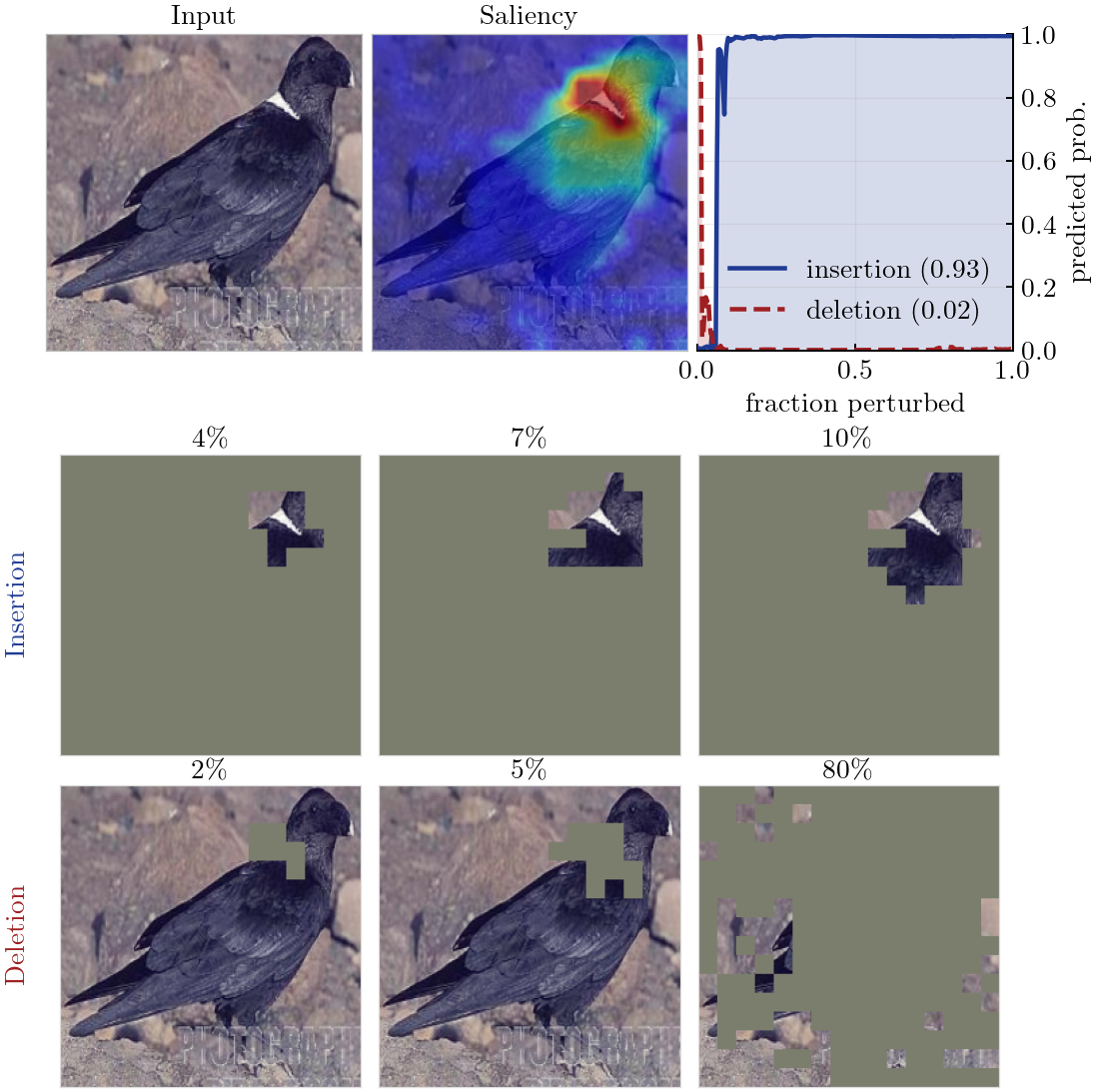}\hfill
  \includegraphics[width=0.32\linewidth]{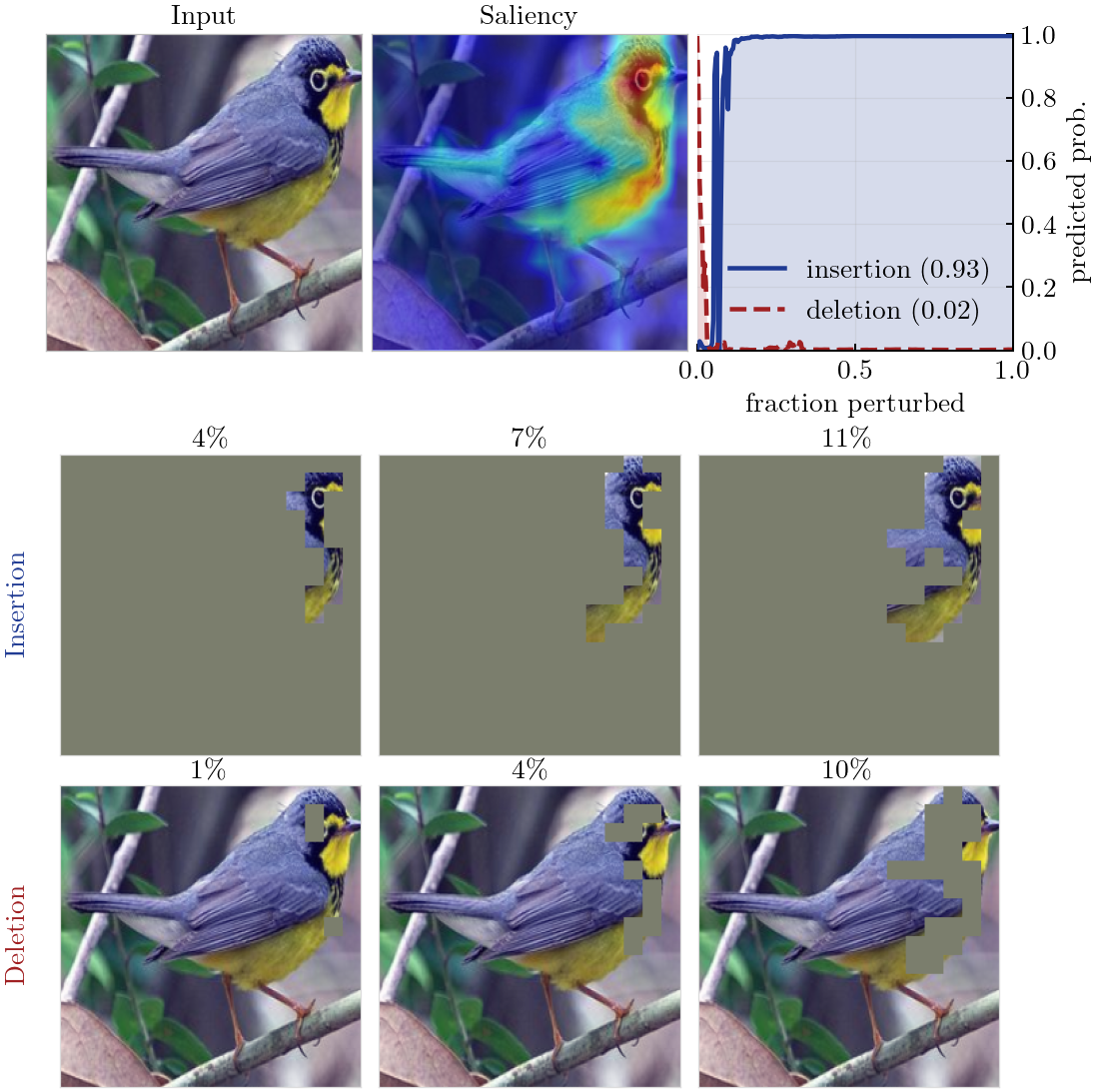}
  \caption{\textbf{Concentrated-evidence examples.} Each panel shows the input image, the ProtoQPM saliency map (the target class' prototype weights projected onto the patch grid), and the per-image insertion/deletion curves (top row); then the insertion sequence, which reveals the highest-saliency patches first with the masked region set to the dataset mean, and the deletion sequence (bottom rows). A small fraction of patches, on the bird's discriminative parts, recovers the full predicted probability, and removing them collapses it. The examples are selected from among the images with the highest insertion-deletion AUC gap.}
  \label{fig:insertion-deletion-examples}
\end{figure*}

Figure~\ref{fig:insertion-deletion-summary} plots the mean insertion and deletion curves over the test split: the target-class probability rises steeply within the first fifth of the patches on insertion and falls just as fast on deletion, so the highest-saliency patches carry most of the evidence. Figure~\ref{fig:insertion-deletion-examples} shows per-image examples where this is most pronounced. In every example panel the three insertion and three deletion snapshots are not shown at fixed fractions but at the highest-curvature points (``knees'') of that panel's probability curve, so they land at the fractions where the predicted probability changes most sharply, i.e.\ where the class evidence appears or disappears.

\subsection{Cross-Class Part Consistency}
\label{app:part-consistency}
Insertion and deletion test the class-level attribution; they do not test whether a single prototype lands on the same object part across images. We measure this with a cross-class extension of the part consistency of \citet{huang2023evaluation}. For each prototype we take the $5\%$ of test images, from all classes, on which it activates most, and call the prototype consistent if it peaks on the same annotated part in $80\%$ of them. Table~\ref{tab:part-consistency} reports the share of consistent prototypes: $53.0\%$ for ProtoQPM, against $12.5\%$ for ProtoNonParam, $4.0\%$ for ProtoPool and none for ProtoPNet and ComFe. Paired over the five seeds, ProtoQPM's lead is significant against ProtoNonParam ($+40.5$, $p < 10^{-4}$) and against ProtoPool ($p < 10^{-4}$). As a chance control, we replace each prototype's most activating images by a random $5\%$ of the test images: for every method, fewer than $0.5\%$ of the prototypes then count as consistent.

\begin{table}[t]
  \centering
  \small
  \begin{tabular}{l c}
    \toprule
    Method & Consistent prototypes (\%) \\
    \midrule
    ProtoPNet & 0.0 \\
    ComFe & 0.0 \\
    ProtoPool & 4.0 \\
    ProtoNonParam & 12.5 \\
    \rowcolor{oursrow}ProtoQPM (Ours) & \textbf{53.0} \\
    \bottomrule
  \end{tabular}
  \caption{\textbf{Cross-class part consistency (CUB-200-2011).} Share of prototypes that peak on the same annotated part in $80\%$ of their $5\%$ most activating test images from all classes.}
  \label{tab:part-consistency}
\end{table}

\section{Training Cost}
\label{app:training-cost}
Table~\ref{tab:training-cost} reports measured training wall-clock on CUB-200-2011 and Stanford Cars, over the five shared seeds, for ProtoQPM and the interpretable prototype competitors. ProtoQPM's pipeline (dense adapter, QP prototype selection, and CoFS fine-tune) finishes in under fifteen minutes on both datasets, at least an order of magnitude faster than every competitor. ComFe, though it too freezes the backbone, trains for over six hours on CUB; the block-expansion methods (ProtoPNet, ProtoNonParam, ProtoPool), which additionally train appended backbone blocks, range from a couple of hours to a full day. A frozen backbone alone does not make training cheap, and ProtoQPM is the cheapest by a wide margin. Stage times are per-job wall-clock and exclude inter-job scheduling gaps and evaluation. Backbone features are cached across stages, so prototype selection and fine-tuning reuse those from dense training and the QP solve itself takes only tens of seconds; a stage run on a cold cache would additionally pay a one-time feature load. Memory needs are equally small and allow training on consumer hardware: on CUB-200-2011 training peaks at $3.5$\,GB of GPU memory and $6.6$\,GB of host memory, and stays below $8$\,GB even during the quadratic program, a discrete optimisation of the kind also used to train sparsity-constrained networks directly \citep{rosenhahn2023optimization}. At inference the cost is that of the frozen backbone plus a small head; pruning the backbone \citep{glandorf2023hypersparse, glandorf2025pruning} could lower it further (Appendix~\ref{app:limitations}).

\begin{table*}[t]
  \centering
  \small
  \setlength{\tabcolsep}{8pt}
  \renewcommand{\arraystretch}{1.15}
  \begin{tabular}{l r r}
    \toprule
    Method / stage & CUB-200 & Stanford Cars \\
    \midrule
    ProtoQPM: dense adapter            & 329.5\stdv{6.6}\,s  & 208.1\stdv{7.5}\,s \\
    ProtoQPM: prototype selection (QP) & 35.4\stdv{3.0}\,s   & 36.4\stdv{0.4}\,s \\
    ProtoQPM: CoFS fine-tune           & 482.3\stdv{2.1}\,s  & 432.3\stdv{52.4}\,s \\
    \rowcolor{oursrow}\textbf{ProtoQPM: total} & \textbf{14.1 min} & \textbf{11.3 min} \\
    \midrule
    ComFe                              & 6.56 h & 2.18 h \\
    ProtoNonParam               & 2.56 h & 1.90 h \\
    ProtoPool                  & 3.79 h & 5.34 h \\
    ProtoPNet           & 22 h & 4.62 h \\
    \bottomrule
  \end{tabular}%
  \caption{\textbf{Training wall-clock (CUB-200-2011 and Stanford Cars).} ProtoQPM's total is the sum of its three stages. ProtoQPM's full pipeline is at least an order of magnitude faster than every competitor. }
  \label{tab:training-cost}
\end{table*}

\section{Feature Standardisation}
\label{app:normalisation}
As noted in Section~\ref{sec:prelim}, the BLDD layer inherits the GLM-Saga feature standardisation \citep{wong2021glmsaga}: it centres and scales its inputs by a per-feature mean and standard deviation, estimated once on the training set after dense training. QPM and DINO-QPM keep these statistics fixed during fine-tuning. Because our adapter additionally grounds the prototypes in real patches, the feature distribution shifts during fine-tuning, so it is natural to ask whether this standardisation is still the right choice under grounded prototypes. We ablate it on CUB-200-2011 across three modes: the inherited statistics frozen at their dense-stage values (\emph{Dense}), \emph{retrained} (learnable during fine-tuning) statistics, and \emph{no} standardisation at all (Table~\ref{tab:normalisation}).

Freezing the inherited statistics is clearly the right choice. Making them learnable destabilises fine-tuning and collapses the projected model to $22.0 \pm 11.9$, yet the fine-tune model degrades far less ($74.2$ vs.\ the frozen $89.5$), so the damage is concentrated in the projection step; dropping standardisation entirely costs only about a point on both.

\begin{table}[!ht]
  \centering
  \small%
  \setlength{\tabcolsep}{8pt}
  \renewcommand{\arraystretch}{1.2}
  \begin{tabular}{l cc}
    \toprule
    Standardisation & Fine-tune Acc.\ $\uparrow$ & Proj.\ Acc.\ $\uparrow$ \\
    \midrule
    \rowcolor{oursrow}Dense (frozen)     & 89.5\stdv{0.3} & 89.1\stdv{0.3} \\
    Retrained          & 74.2\stdv{14.0} & 22.0\stdv{11.9} \\
    None               & 87.8\stdv{0.6} & 87.7\stdv{0.6} \\
    \bottomrule
  \end{tabular}
  \caption{\textbf{Feature standardisation.} Ablation on CUB-200-2011, DINOv2-B/14: the inherited per-feature mean and standard deviation frozen at their dense-stage values (Dense, the default), retrained (learnable during fine-tuning) statistics, and no standardisation. Freezing is best and stable; making the statistics learnable destabilises fine-tuning and collapses the projected model; dropping standardisation costs a little. The default is shaded.}
  \label{tab:normalisation}
\end{table}

\section{Adapter MLP}
\label{app:mlp}
The main model's adapter is a two-layer MLP of width $2048$ with GELU activations; it produces an $N_f=512$-dimensional feature space, and the prototype layer holds $N_{\mathrm{prot}}=512$ candidate prototypes before the BLDD layer selects $N_{\mathrm{prot}}^{*}$ of them. None of these is covered by the prototype-budget study (Appendix~\ref{app:feature-budget}), which varies only the selection budget $N_{\mathrm{prot}}^{*}$ and the prototypes-per-class $N_{\mathrm{prot}}^{c}$. We ablate each here on CUB-200-2011 with DINOv2-B/14, varying one axis at a time around the main configuration over five seeds; it turns out to sit at a robust operating point.

\paragraph{Activation.} Table~\ref{tab:mlp-activation} compares GELU with ReLU at the main configuration. GELU is the better default: it gives about $1.6$ points more projected accuracy and far stronger backbone alignment (LCKA $81.4$ vs.\ $53.7$), the alignment the conservation loss is meant to preserve. ReLU reaches a somewhat higher Simulability and spatial diversity, but at a clear accuracy and alignment cost, so we keep GELU.

\begin{table*}[!t]
  \centering
  \setlength{\tabcolsep}{10pt}
  \renewcommand{\arraystretch}{1.2}
  \begin{tabular}{l cc cccc}
    \toprule
    Activation & Proj.\ Acc.\ $\uparrow$ & FT Acc.\ $\uparrow$ & CI\ $\uparrow$ & LCKA $\uparrow$ & Simul.\ $\uparrow$ & SD@5 $\uparrow$ \\
    \midrule
    GELU & \textbf{89.1}\stdv{0.3} & \textbf{89.5}\stdv{0.3} & \textbf{98.1}\stdv{0.0} & \textbf{81.4}\stdv{1.2} & 67.9\stdv{1.3} & 85.5\stdv{0.5} \\
    ReLU & 87.5\stdv{0.4} & 88.0\stdv{0.3} & 97.6\stdv{0.1} & 53.7\stdv{2.6} & \textbf{72.8}\stdv{2.3} & 86.1\stdv{2.0} \\
    \bottomrule
  \end{tabular}
  \caption{\textbf{Activation function.} GELU vs.\ ReLU in the main adapter (two layers, width $2048$, $N_f=512$, $N_{\mathrm{prot}}=512$) on CUB-200-2011 with DINOv2-B/14. Best per column in bold. GELU clearly wins on accuracy and backbone alignment. $\mathrm{SD}@5$ is reported descriptively and left out of the ranking (Appendix~\ref{app:spatial-diversity}).}
  \label{tab:mlp-activation}
\end{table*}

\begin{figure}[!t]
  \centering
  \includegraphics[width=\linewidth]{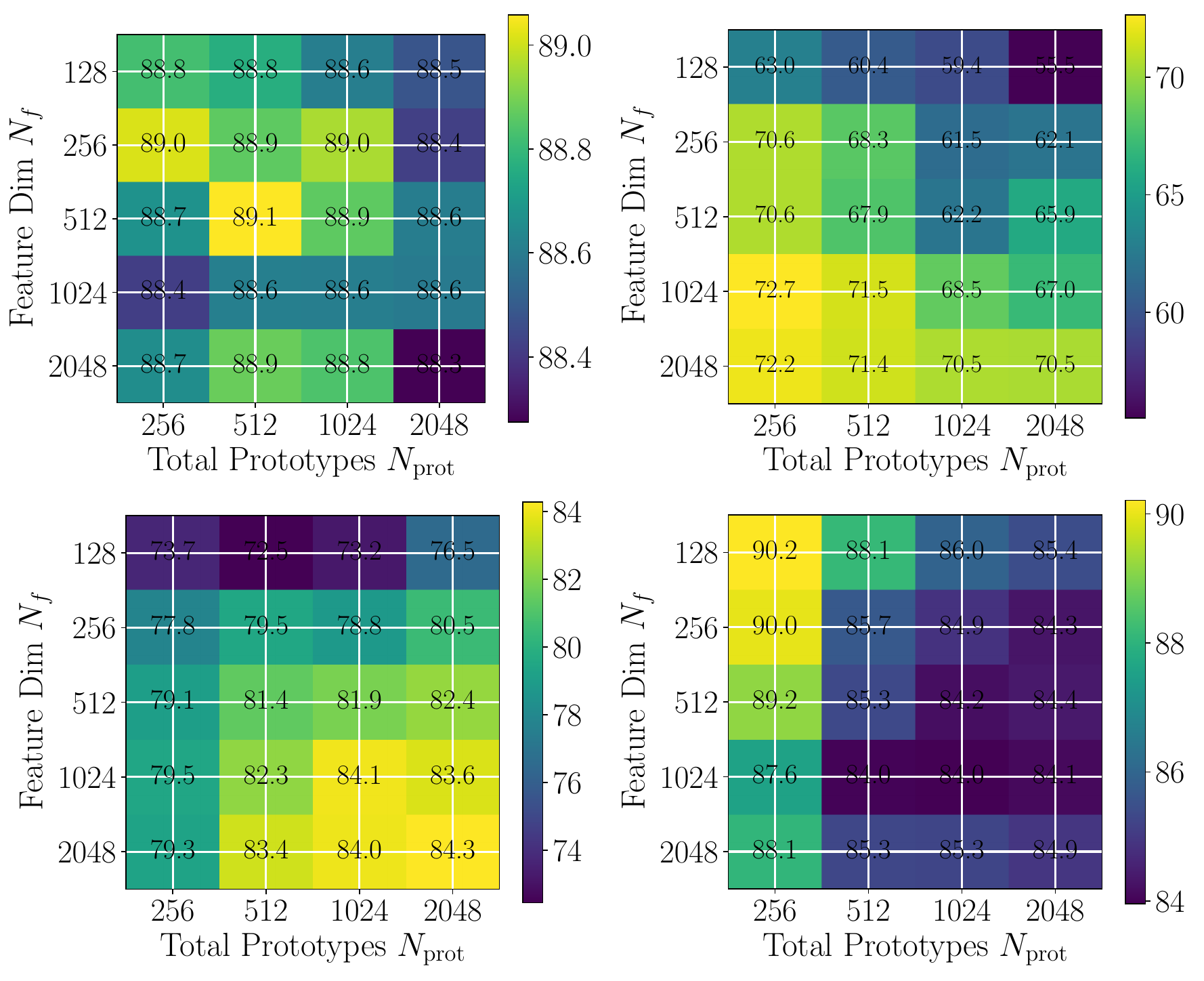}
  \caption{\textbf{Feature dimension vs.\ prototype count.} On ProtoQPM (CUB-200-2011, DINOv2-B/14), feature dimension $N_f$ on rows and total candidate prototypes $N_{\mathrm{prot}}$ on columns, at the main two-layer, width-$2048$ GELU adapter. Projected accuracy (top left) is flat throughout; Simulability (top right) and LCKA (bottom left) rise with $N_f$; Simulability falls with $N_{\mathrm{prot}}$ while LCKA rises with it; spatial diversity (bottom right) moves little. }
  \label{fig:mlp-compactness}
\end{figure}

\paragraph{Feature and prototype dimensions.} Figure~\ref{fig:mlp-compactness} sweeps the feature dimension $N_f$ against the number of candidate prototypes $N_{\mathrm{prot}}$, keeping the main two-layer GELU adapter. Projected accuracy is nearly flat across the entire grid (within $0.8$ points), so the model is insensitive to both, with the main $N_f=512$, $N_{\mathrm{prot}}=512$ setting among the best cells. The interpretability metrics vary more and readably: Simulability and LCKA rise with the feature dimension; as the candidate pool grows, Simulability falls, since a larger pool spreads the evidence over more prototypes, while LCKA rises and spatial diversity moves little. The choice of $N_f$ and $N_{\mathrm{prot}}$ is therefore not accuracy-driven; a larger $N_f$ would buy a little Simulability and alignment, but the main setting keeps the feature space compact at near-best accuracy.

\begin{figure}[!t]
  \centering
  \includegraphics[width=\linewidth]{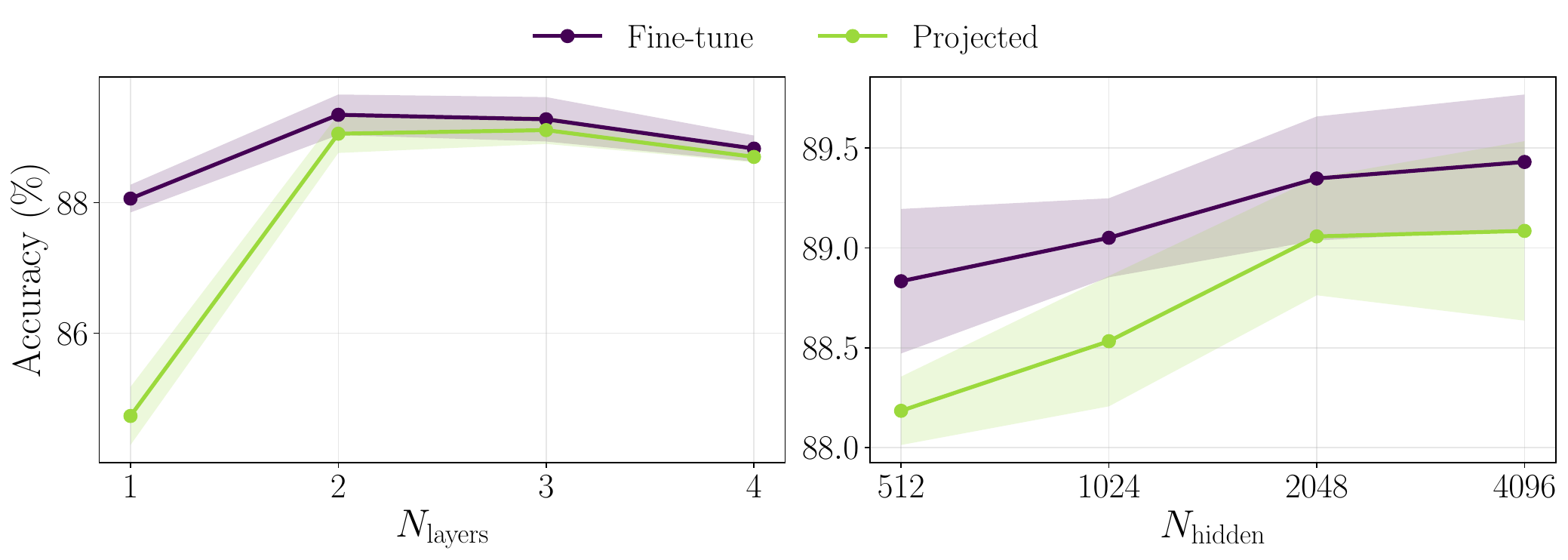}\\[4pt]
  \includegraphics[width=\linewidth]{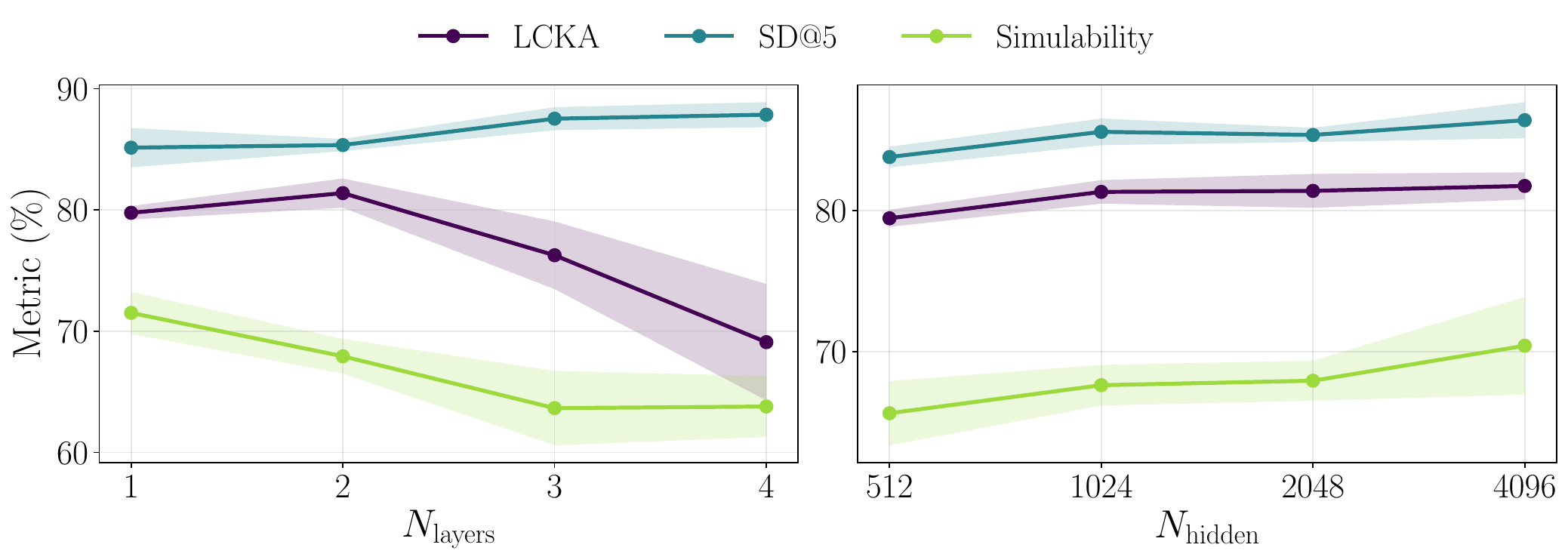}
  \caption{\textbf{Adapter depth and width.} On the projected model (CUB-200-2011, DINOv2-B/14), the left panel of each row varies the number of MLP layers and the right panel the hidden width. Top: fine-tune and projected accuracy; bottom: the interpretability metrics (LCKA, Simulability, SD@5). Bands are $\pm 1$ standard deviation over five seeds. Two layers and width $2048$ saturate accuracy while keeping alignment and Simulability near their best.}
  \label{fig:mlp-depth-width}
\end{figure}

\paragraph{Depth and width.} Figure~\ref{fig:mlp-depth-width} varies the number of MLP layers (left column) and the hidden width (right column). One layer is too shallow; two layers recover accuracy, and a third or fourth saturates it while eroding backbone alignment and Simulability, so depth beyond two only costs interpretability. Hidden width raises accuracy up to $2048$ and then saturates. Fine-tune and projected accuracy track each other throughout (top row), consistent with the cheap grounding seen elsewhere. The main two-layer, width-$2048$ adapter therefore sits at the accuracy saturation point while keeping the interpretability metrics near their best.

\paragraph{Depth does not close the gap to DINO-QPM.} The trend above is on CUB-200-2011, where ProtoQPM already matches its references. Adapter depth is nonetheless a natural suspect for the wider gap on other backbones: the DINO-QPM baseline uses a deeper four-layer adapter, and its accuracy improves substantially with depth, rising from well below the linear probe at one layer to matching it at four on CUB-200-2011 \citep{zimmermann2026dino-qpm}. ProtoQPM's two-layer adapter was fixed on that same combo, so it could plausibly be under-provisioned elsewhere. Table~\ref{tab:adapter-depth} tests this on Stanford Cars for the two DINOv2 sizes that bracket the effect. Raising ProtoQPM from two to four layers leaves projected accuracy flat on L/14 and lifts it about a point on S/14 before plateauing, in neither case reaching DINO-QPM, while backbone alignment (LCKA) falls sharply and Simulability declines more gently, the same depth-for-interpretability trade seen above. The matched-depth control is decisive: at two layers DINO-QPM still leads on both sizes ($86.9$ vs.\ $84.4$ on S/14, $94.3$ vs.\ $89.6$ on L/14), so adapter capacity does not explain it. 

\begin{table*}[!t]
  \centering
  \setlength{\tabcolsep}{10pt}
  \renewcommand{\arraystretch}{1.2}
  \begin{tabular}{cc !{\vrule} cccc}
    \toprule
    Model & Layers & Dense Acc.\ $\uparrow$ & Acc.\ $\uparrow$ & LCKA $\uparrow$ & Simul.\ $\uparrow$ \\
    \midrule
    \multicolumn{6}{l}{\textit{DINOv2-S/14}}\\
    \midrule
    \multirow{3}{*}{ProtoQPM (Ours)} & 2 & 84.6\stdv{0.6} & 84.4\stdv{0.3} & \textbf{75.9}\stdv{1.8} & \textbf{72.6}\stdv{0.8} \\
                              & 3 & \textbf{86.1}\stdv{0.3} & \textbf{85.8}\stdv{0.3} & 46.8\stdv{2.4} & 64.1\stdv{1.7} \\
                              & 4 & 85.7\stdv{0.3} & 85.5\stdv{0.4} & 33.8\stdv{6.8} & 61.8\stdv{1.4} \\
    \cmidrule(lr){1-6}
    \multirow{2}{*}{DINO-QPM} & 2 & 83.2\stdv{0.3} & 86.9\stdv{0.2} & \textbf{35.4}\stdv{0.5} & \textbf{52.2}\stdv{0.8} \\
                              & 4 & \textbf{85.2}\stdv{0.2} & \textbf{89.6}\stdv{0.1} & 21.2\stdv{0.3} & 49.6\stdv{1.1} \\
    \midrule\midrule
    \multicolumn{6}{l}{\textit{DINOv2-L/14}}\\
    \midrule
    \multirow{3}{*}{ProtoQPM (Ours)} & 2 & 94.1\stdv{0.2} & 89.6\stdv{0.9} & \textbf{75.9}\stdv{9.4} & 55.5\stdv{2.1} \\
                              & 3 & \textbf{94.2}\stdv{0.1} & 89.7\stdv{0.3} & 36.8\stdv{9.7} & \textbf{55.8}\stdv{1.0} \\
                              & 4 & 94.0\stdv{0.2} & \textbf{89.8}\stdv{0.8} & 27.3\stdv{5.9} & 52.3\stdv{0.9} \\
    \cmidrule(lr){1-6}
    \multirow{2}{*}{DINO-QPM} & 2 & 92.3\stdv{0.1} & 94.3\stdv{0.3} & \textbf{30.8}\stdv{0.8} & \textbf{45.2}\stdv{1.9} \\
                              & 4 & \textbf{93.4}\stdv{0.3} & \textbf{94.6}\stdv{0.1} & 18.5\stdv{1.6} & 42.5\stdv{1.2} \\
    \bottomrule
  \end{tabular}
  \caption{\textbf{Adapter depth on Stanford Cars.} ProtoQPM at two, three, and four adapter layers and the DINO-QPM baseline at two (matched) and four (its default) layers, on DINOv2-S/14 and L/14. \emph{Dense} is the pre-selection dense-stage accuracy; \emph{Acc.}\ is the test accuracy. Adding depth barely moves ProtoQPM's dense or final accuracy, flat on L/14 and plateauing on S/14, and never reaches DINO-QPM, while lowering LCKA and Simulability; at matched two-layer depth DINO-QPM still leads. Within each backbone and model, the best value per metric is in bold. }
  \label{tab:adapter-depth}
\end{table*}

\section{Qualitative Visualisations}
\label{app:other-vis}
This appendix collects qualitative visualisations that support the quantitative results: representative failure cases of the prototype attributions (Appendix~\ref{app:failure-cases}), and side-by-side comparisons of the prototypes assigned to similar classes, extending the two-species example of Figure~\ref{fig:teaser} (Appendix~\ref{app:class-comparison}).

\subsection{Class Comparison}
\label{app:class-comparison}
\begin{figure*}[t]
  \centering
  \includegraphics[width=\linewidth]{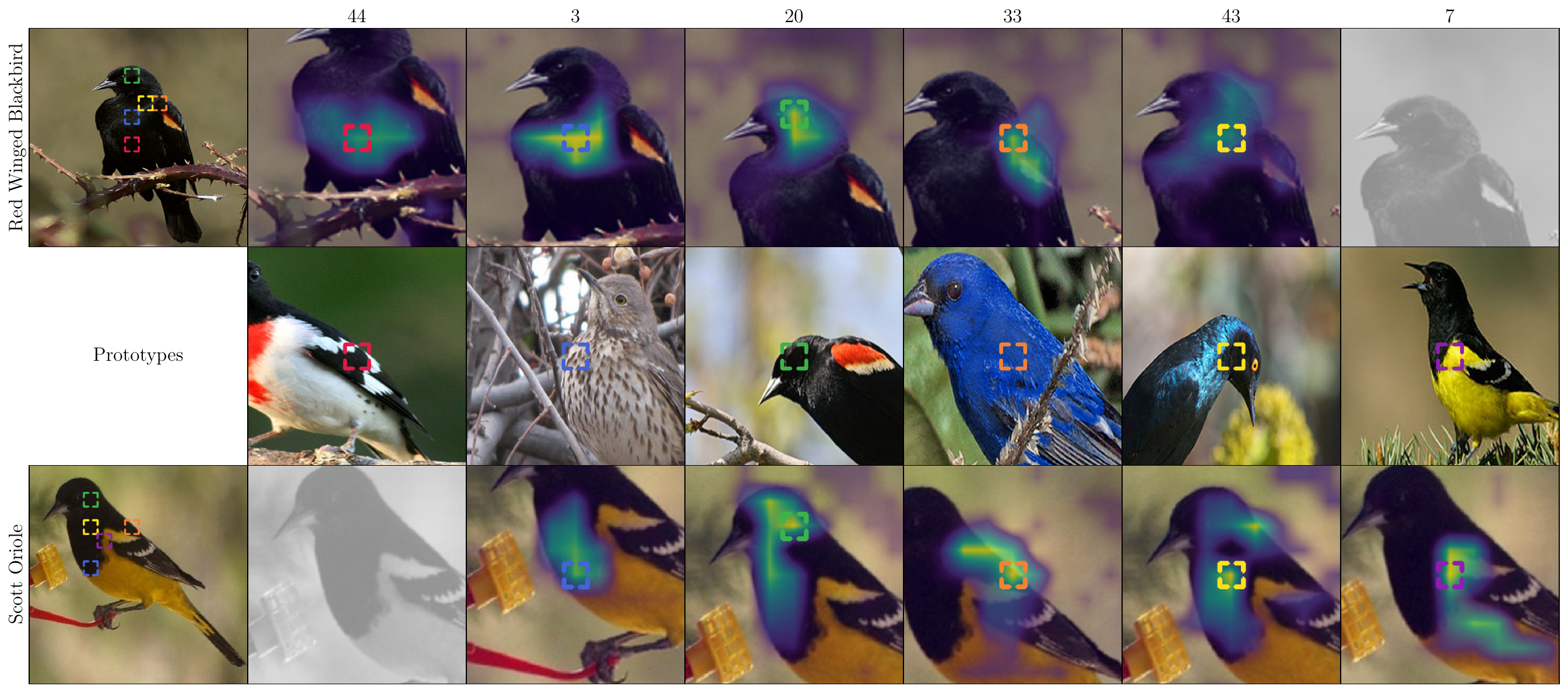}
  \caption{\textbf{Class comparison: Red-winged Blackbird (top) vs.\ Scott's Oriole (bottom)}. The two share most prototypes; the columns where only one bird shows a bracketed activation are the distinguishing concepts.}
  \label{fig:cc-cub-1}
\end{figure*}

\begin{figure*}[t]
  \centering
  \includegraphics[width=\linewidth]{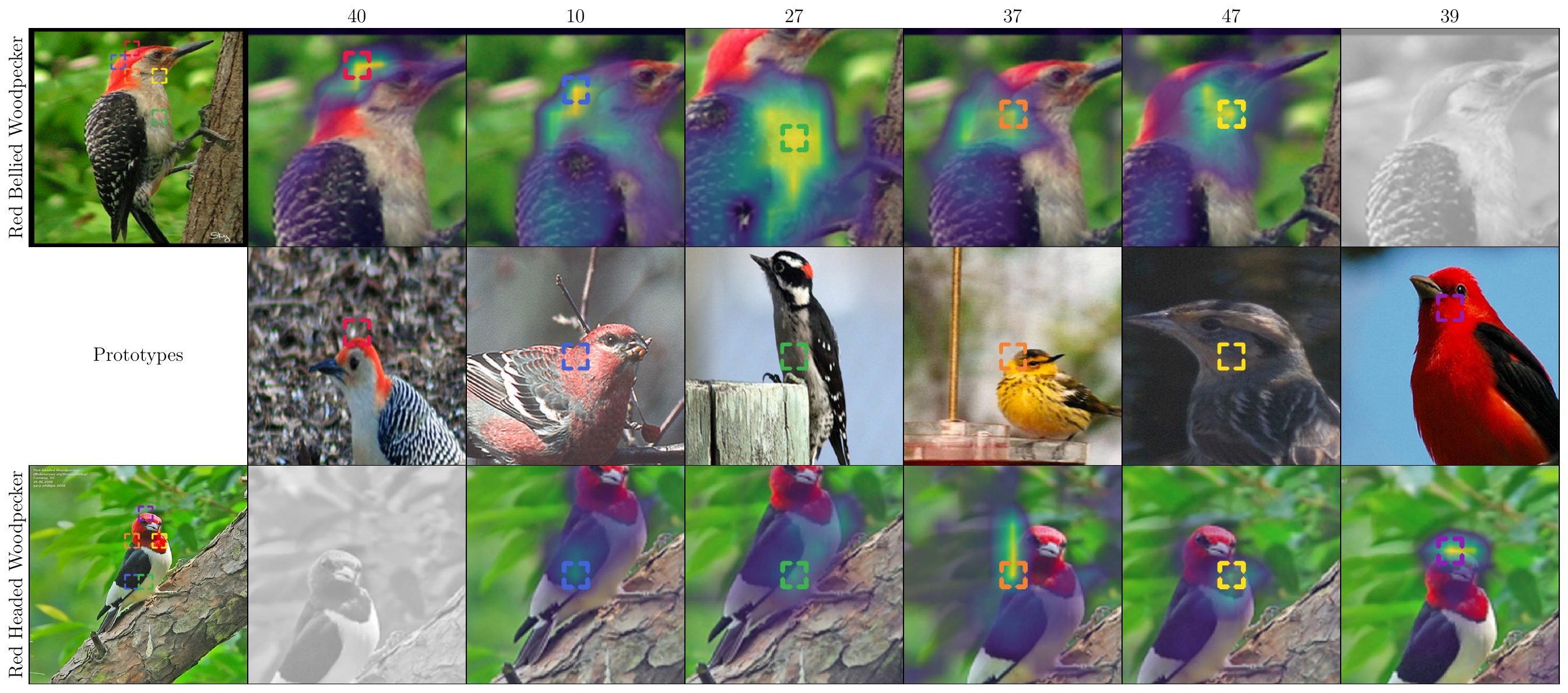}
  \caption{\textbf{Class comparison: Red-bellied Woodpecker (top) vs.\ Red-headed Woodpecker (bottom)}.}
  \label{fig:cc-cub-2}
\end{figure*}

Global interpretability lets two classes be compared directly through the prototypes they are assigned, the view introduced for Eastern Towhee and Rose-breasted Grosbeak in Figure~\ref{fig:teaser}. Figures~\ref{fig:cc-cub-1} and~\ref{fig:cc-cub-2} give two further pairs of visually similar CUB-200-2011 species. In each, every column is one prototype (index above): the top and bottom rows are the two compared classes, and the middle row shows the prototype's grounding patch (the training patch it is projected onto); corner brackets mark where it activates on each bird. As in the teaser pair, both pairs share most of their prototypes and differ in only a few, and it is those few that carry the class distinction.

\begin{figure*}[t]
  \centering
  \includegraphics[width=\linewidth]{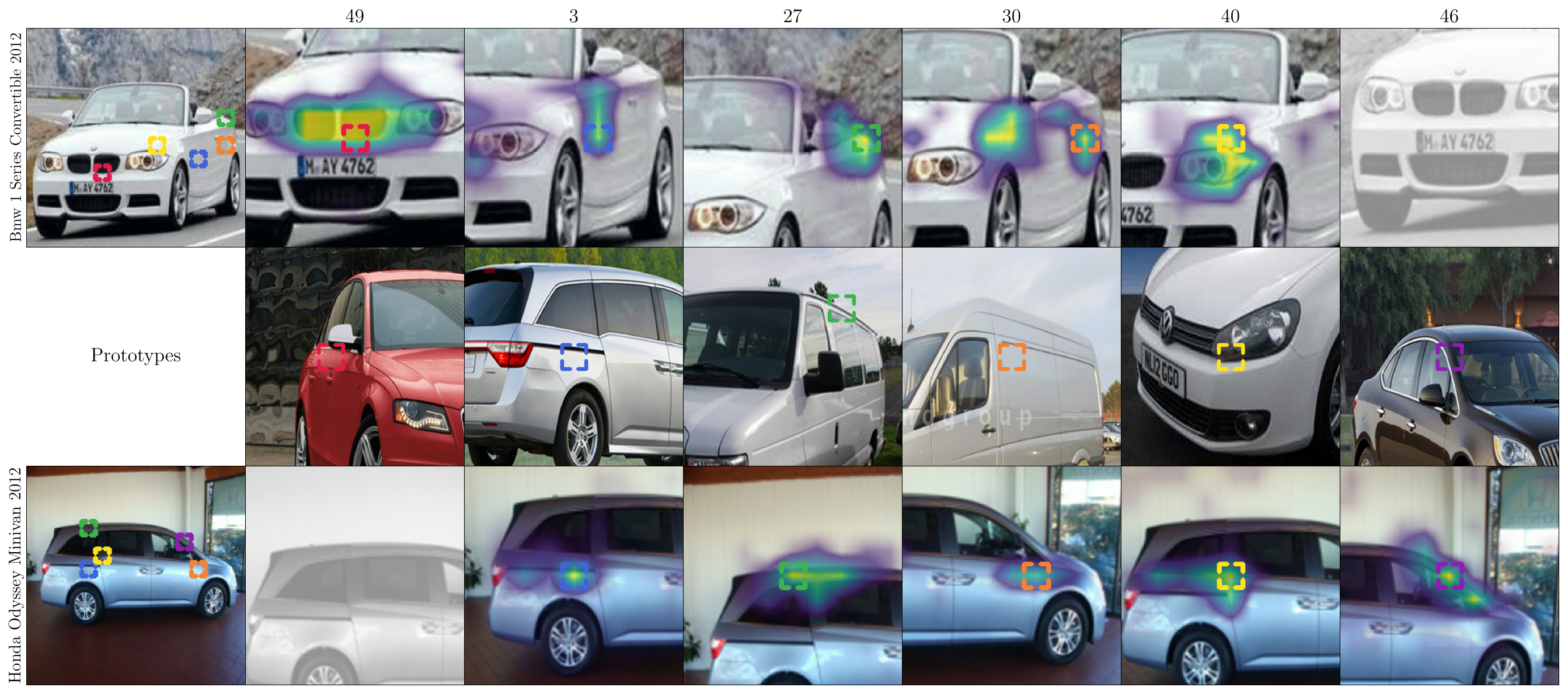}
  \caption{\textbf{Class comparison (Stanford Cars): BMW 1 Series Convertible 2012 (top) vs.\ Honda Odyssey Minivan 2012 (bottom)}.}
  \label{fig:cc-cars-1}
\end{figure*}

\begin{figure*}[t]
  \centering
  \includegraphics[width=\linewidth]{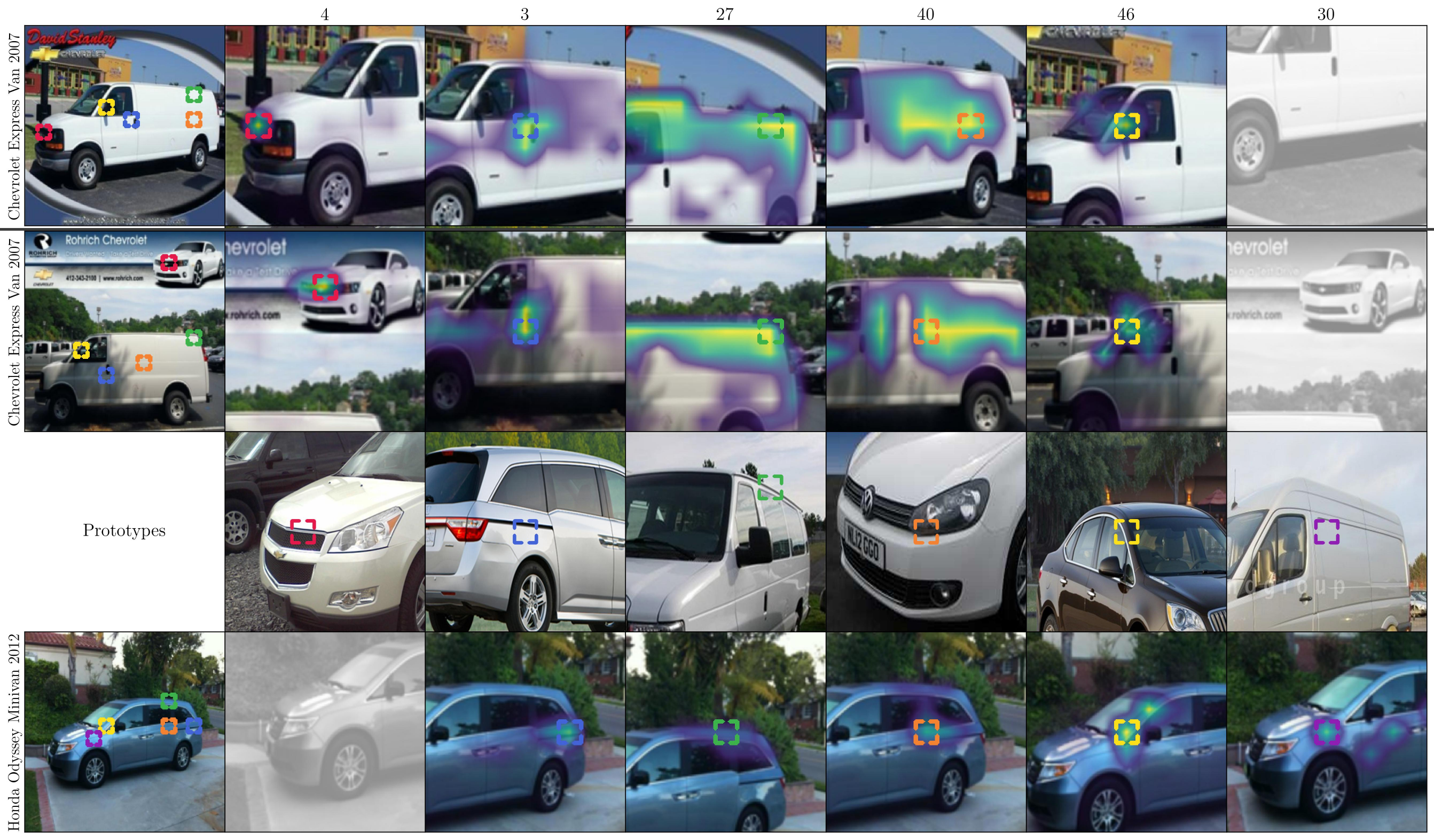}
  \caption{\textbf{Class comparison (Stanford Cars): Chevrolet Express Van 2007 vs.\ Honda Odyssey Minivan 2012}, illustrating context-dependent grounding of prototype~4 (a radiator-grille concept). \emph{Top row (reference):} on a front view of the Chevrolet Express Van the grille is visible and prototype~4 activates on it. \emph{Lower rows (the comparison):} on the side view of the van used for the pair the grille is not visible, so prototype~4 instead fires on the grille of the car in the dealership billboard behind the van, a nearby instance of the same concept, not the target object. This also displays the generality of our ProtoQPM's prototypes.}
  \label{fig:cc-cars-2}
\end{figure*}

\begin{figure*}[t]
  \centering
  \includegraphics[width=\linewidth]{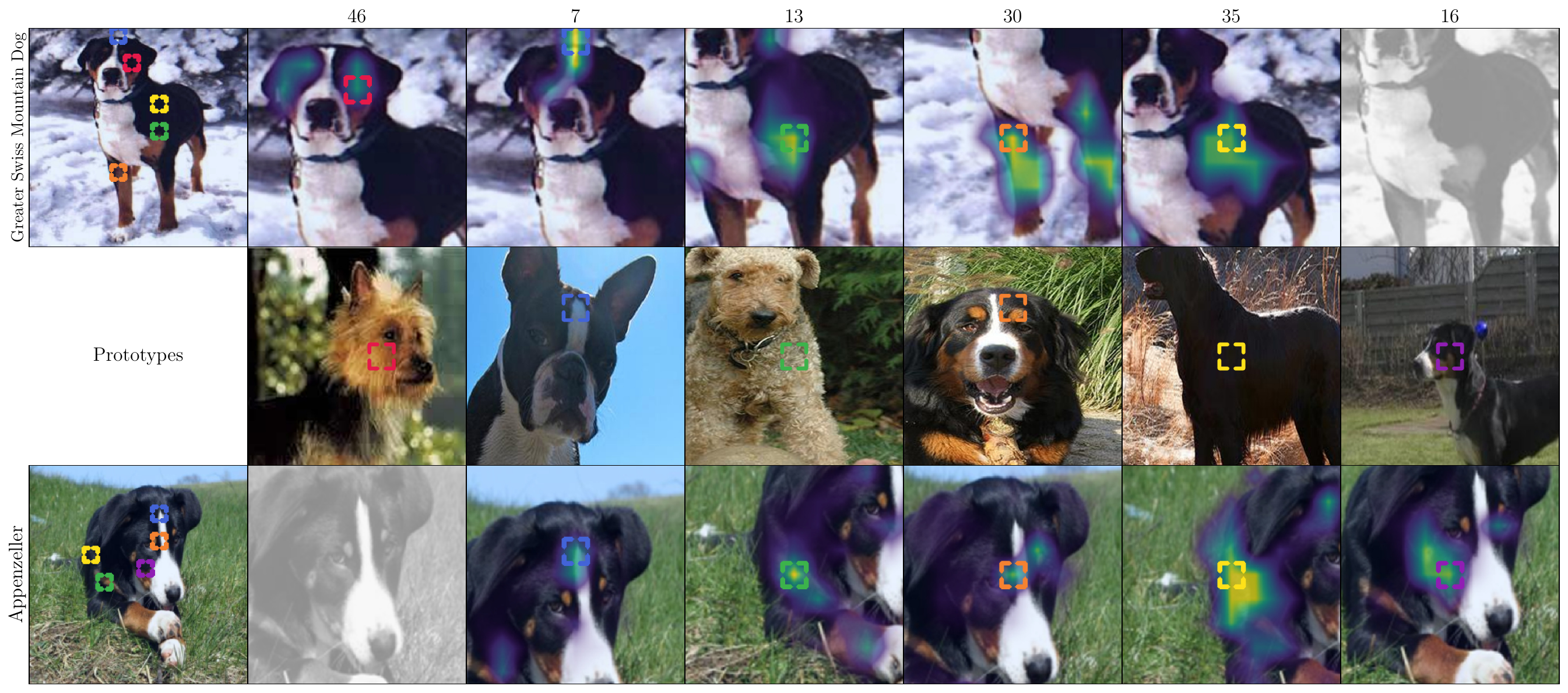}
  \caption{\textbf{Class comparison (Stanford Dogs): Greater Swiss Mountain Dog (top) vs.\ Appenzeller (bottom)}.}
  \label{fig:cc-dogs-1}
\end{figure*}

\begin{figure*}[t]
  \centering
  \includegraphics[width=\linewidth]{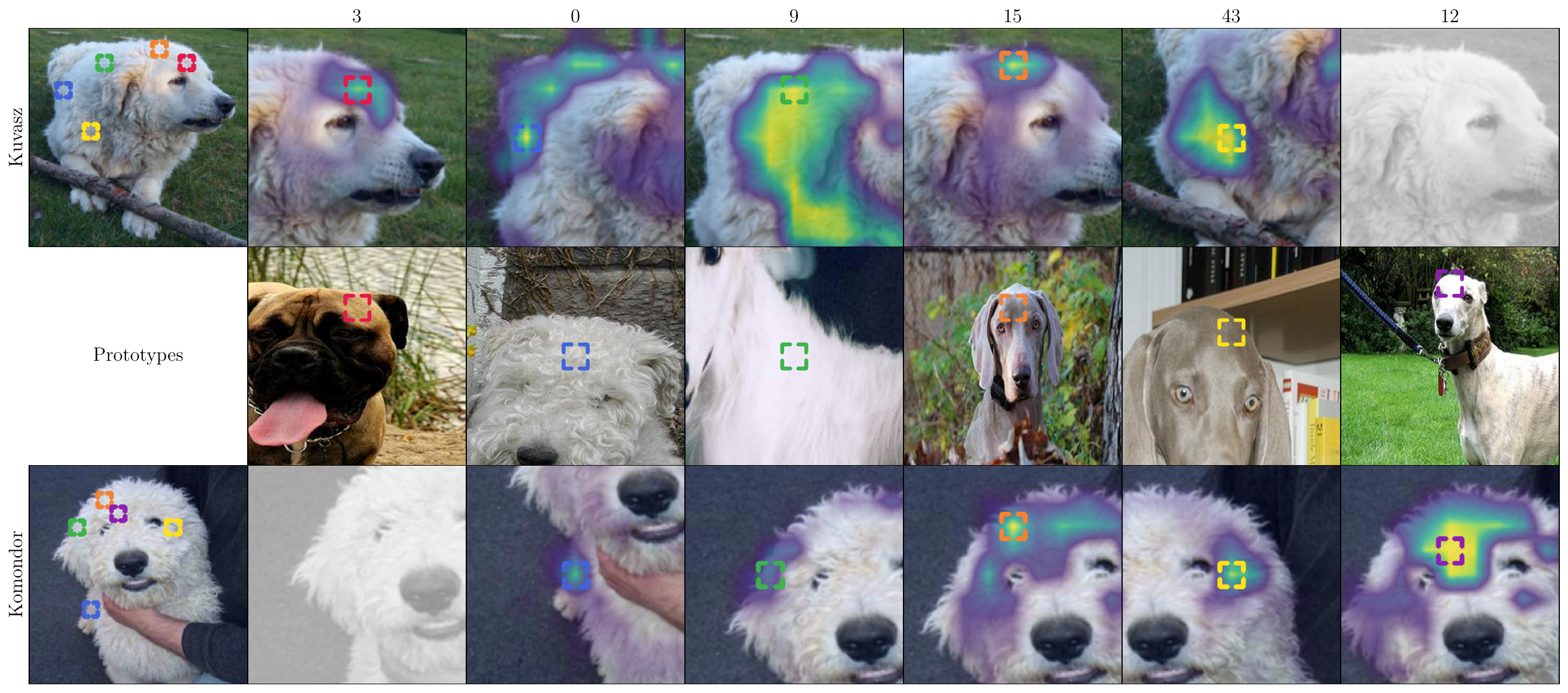}
  \caption{\textbf{Class comparison (Stanford Dogs): Kuvasz (top) vs.\ Komondor (bottom)}.}
  \label{fig:cc-dogs-2}
\end{figure*}

\begin{figure*}[t]
  \centering
  \includegraphics[width=\linewidth]{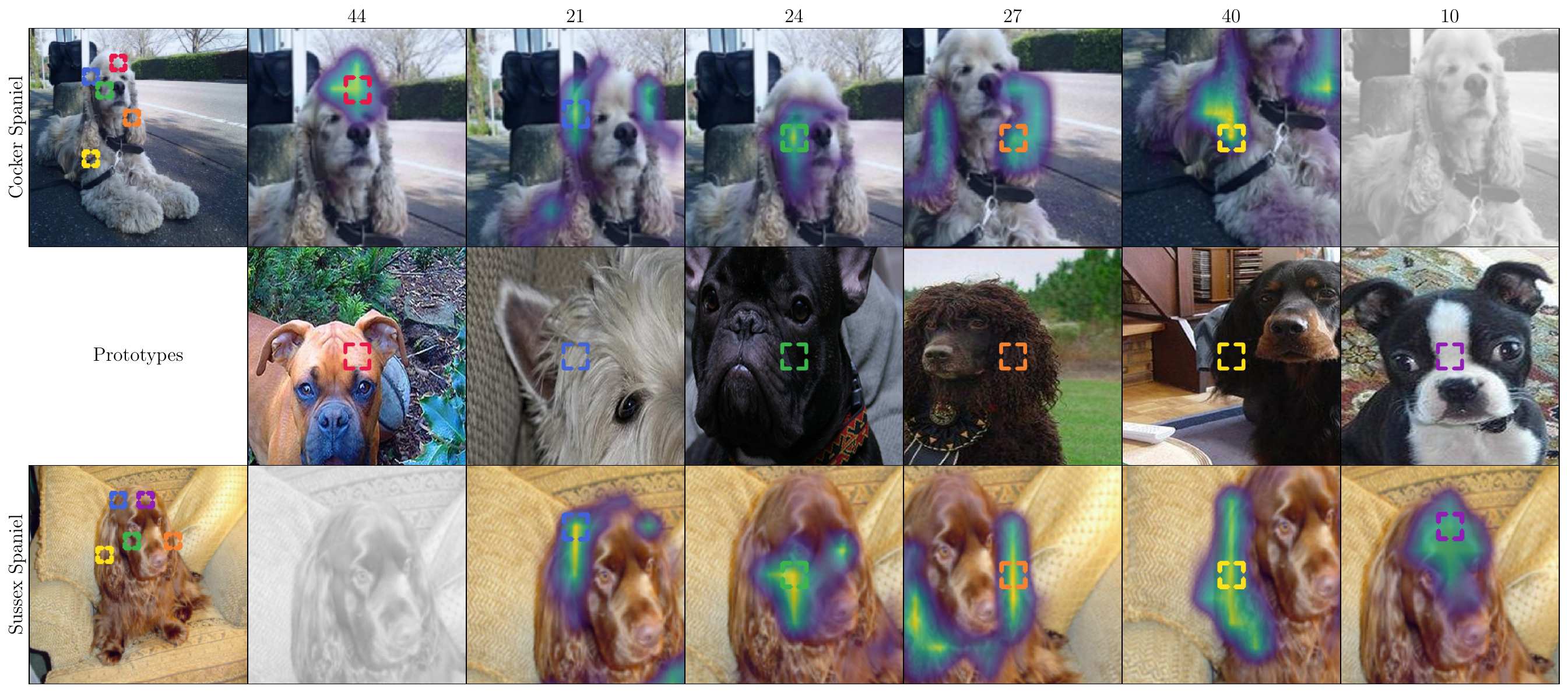}
  \caption{\textbf{Class comparison (Stanford Dogs): Cocker Spaniel (top) vs.\ Sussex Spaniel (bottom)}.}
  \label{fig:cc-dogs-3}
\end{figure*}

\paragraph{Other datasets.}
The same class-comparison view carries over to other fine-grained datasets. Figures~\ref{fig:cc-cars-1} and~\ref{fig:cc-cars-2} give two Stanford Cars pairs, Figures~\ref{fig:cc-dogs-1}, \ref{fig:cc-dogs-2} and~\ref{fig:cc-dogs-3} three Stanford Dogs pairs. The reading is unchanged: each pair shares most of its prototypes and is separated by the few it does not.

\subsection{Failure Cases}
\label{app:failure-cases}
\begin{figure*}[t]
  \centering
  \includegraphics[width=0.32\linewidth]{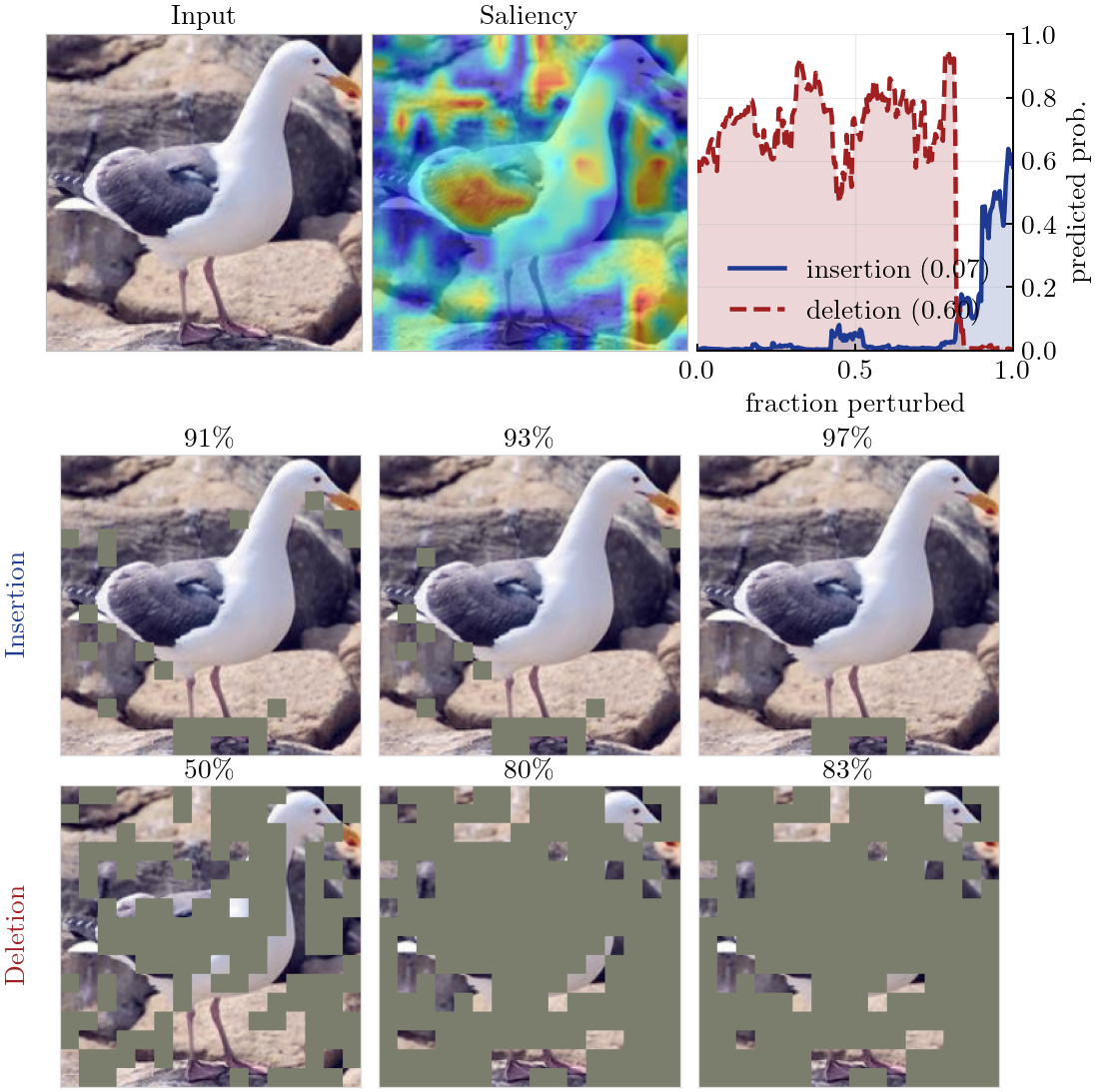}\hfill
  \includegraphics[width=0.32\linewidth]{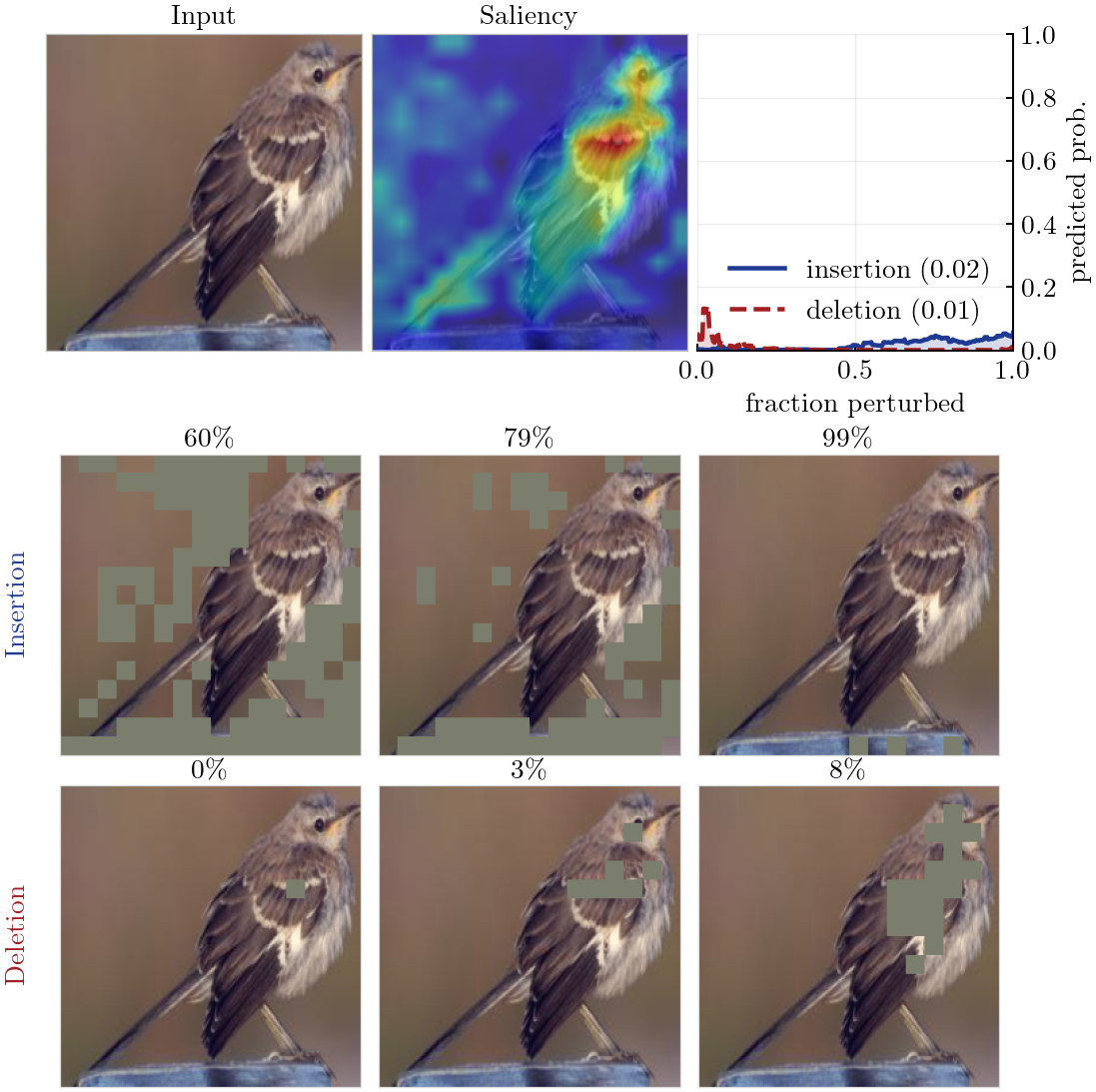}\hfill
  \includegraphics[width=0.32\linewidth]{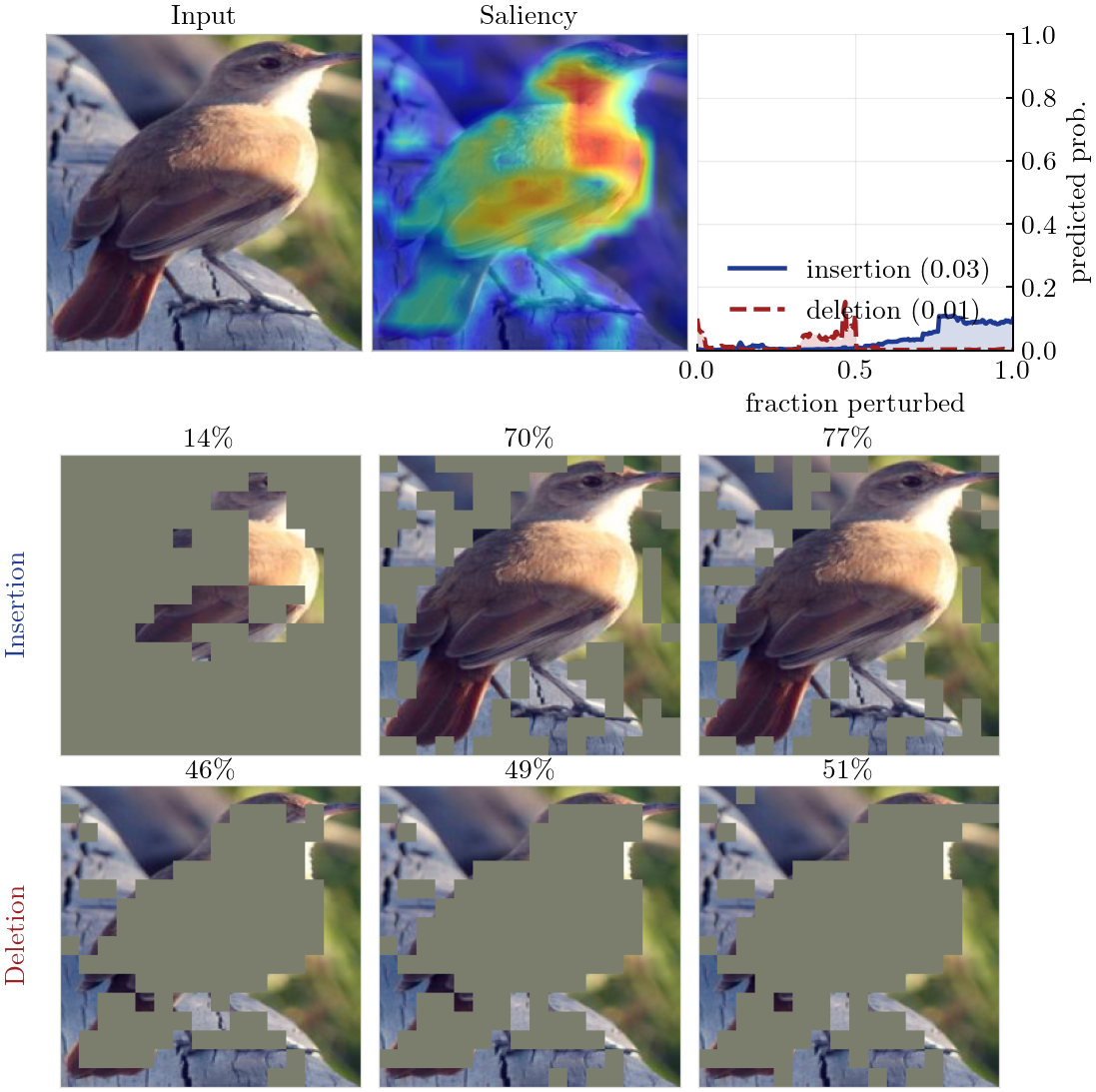}
  \caption{\textbf{Failure cases} (same panel layout as Figure~\ref{fig:insertion-deletion-examples}).}
  \label{fig:failure-cases}
\end{figure*}

Figure~\ref{fig:failure-cases} shows representative failures of the prototype attributions, taken from the low tail of the insertion/deletion test (Appendix~\ref{app:insertion-deletion}). Two modes recur. On visually similar fine-grained classes, the saliency spreads onto shared background and context, not the discriminative parts: for the California Gull it lands largely on the rocks, so insertion recovers the class probability only once most patches are revealed and deletion stays high (insertion AUC $7$, deletion AUC $60$). For other classes the evidence is simply diffuse, with no single concentrated region, so insertion rises only gradually (Mockingbird, Ovenbird; insertion AUC $0.02$--$0.03$). 

\begin{figure*}[t]
  \centering
  \includegraphics[width=\linewidth]{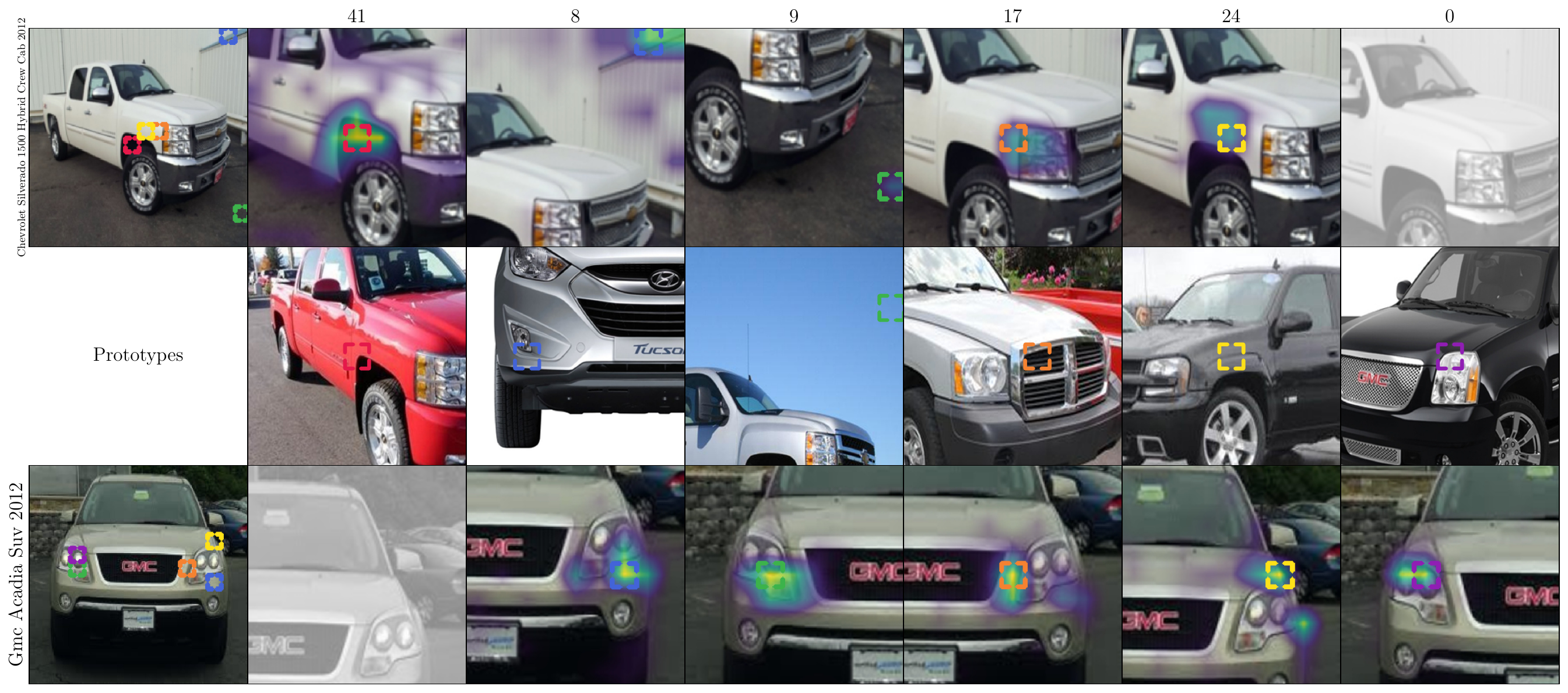}
  \caption{\textbf{Failure case (Stanford Cars): Chevrolet Silverado 1500 Hybrid Crew Cab 2012 (top) vs.\ GMC Acadia SUV 2012 (bottom)}.}
  \label{fig:failure-cars}
\end{figure*}

Prototype grounding can also fail on the class-comparison view itself. Figure~\ref{fig:failure-cars} compares two visually similar vehicles, a Chevrolet Silverado pickup and a GMC Acadia SUV, where we see prototype 8 mistaking the corners of a roof's edges for the edge around the front headlights.

\section{Full Per-Backbone Results}
\label{app:full-backbone-tables}
This section collects the per-stage tables underlying the comparison in Appendix~\ref{app:backbones}: for every frozen backbone and dataset, each pipeline stage with the full interpretability suite (class-independence, LCKA, Simulability, and spatial diversity SD@5). We give the linear-probe floor first, then ProtoQPM at the projected, fine-tune, and dense stages, and finally the prototype-free DINO-QPM baseline.

\subsection{Linear-Probe Baselines}
\label{app:linear-probe}
Table~\ref{tab:linear-probe-backbones} reports the linear-probe baseline across the six backbones and the four fine-grained datasets. The probe is the minimal head: the frozen backbone's global descriptor (its CLS token where one exists, i.e.\ DINOv2 and DINOv3; the mean of the patch tokens otherwise, i.e.\ SigLIP\,2 and I-JEPA, which expose no CLS token) fed to a single plain linear classifier, with no MLP adapter, no prototypes, and no feature selection or standardisation. It measures how linearly separable the frozen features already are, the floor that the adapter and prototypes build on. Alongside accuracy we report class-independence and spatial diversity (SD@5) across all backbones.

Two patterns stand out. The DINOv2 and DINOv3 patch descriptors are already highly separable by a bare linear map, and a larger DINOv2 backbone raises this floor monotonically, so the adapter and prototypes build on strong features. I-JEPA is the outlier: its average-pooled patch tokens are poorly separable on their own, so the accuracy it reaches with the full adapter comes almost entirely from the MLP, not the raw features. 

\begin{table*}[!t]
  \centering
  \setlength{\tabcolsep}{0.6mm}
  \renewcommand{\arraystretch}{1.3}
  \small
  \begin{tabular}{l ccc ccc ccc ccc}
    \toprule
    \multirow{2}{*}{Backbone}
      & \multicolumn{3}{c}{CUB-200-2011} & \multicolumn{3}{c}{Stanford Cars}
      & \multicolumn{3}{c}{Stanford Dogs} & \multicolumn{3}{c}{FGVC-Aircraft} \\
    \cmidrule(lr){2-4}\cmidrule(lr){5-7}\cmidrule(lr){8-10}\cmidrule(lr){11-13}
      & Acc.\ & CI\ & SD@5 & Acc.\ & CI\ & SD@5 & Acc.\ & CI\ & SD@5 & Acc.\ & CI\ & SD@5 \\
    \midrule
    DINOv2-S/14     & 87.2\stdv{0.2} & 99.2\stdv{0.0} & 98.5\stdv{0.1} & 85.4\stdv{0.2} & \underline{99.1}\stdv{0.0} & 98.6\stdv{0.1} & 81.9\stdv{0.2} & 98.8\stdv{0.0} & 98.5\stdv{0.1} & 69.1\stdv{0.3} & 98.5\stdv{0.0} & 98.1\stdv{0.2} \\
    DINOv2-B/14     & 89.7\stdv{0.1} & 99.2\stdv{0.0} & 98.7\stdv{0.1} & 91.3\stdv{0.1} & 99.1\stdv{0.0} & 98.7\stdv{0.0} & 86.9\stdv{0.0} & 98.8\stdv{0.0} & 98.8\stdv{0.1} & 72.0\stdv{0.4} & 98.4\stdv{0.0} & 98.4\stdv{0.1} \\
    DINOv2-L/14     & \textbf{90.4}\stdv{0.0} & 99.1\stdv{0.0} & 98.9\stdv{0.1} & \underline{93.3}\stdv{0.0} & 99.0\stdv{0.0} & 98.9\stdv{0.1} & \textbf{89.6}\stdv{0.1} & 98.7\stdv{0.0} & 98.8\stdv{0.1} & 73.3\stdv{0.1} & 98.4\stdv{0.0} & 98.8\stdv{0.2} \\
    \midrule
    DINOv3 ViT-B/16 & \underline{90.0}\stdv{0.1} & 99.2\stdv{0.0} & 98.2\stdv{0.1} & \textbf{94.2}\stdv{0.0} & 99.1\stdv{0.0} & 98.3\stdv{0.1} & \underline{87.5}\stdv{0.1} & 98.8\stdv{0.0} & 98.0\stdv{0.1} & \textbf{83.1}\stdv{0.2} & 98.5\stdv{0.0} & 97.8\stdv{0.1} \\
    SigLIP\,2       & 78.1\stdv{0.2} & \underline{99.2}\stdv{0.0} & 97.9\stdv{0.1} & 92.2\stdv{0.1} & 99.1\stdv{0.0} & 97.8\stdv{0.1} & 77.3\stdv{0.1} & \textbf{98.9}\stdv{0.0} & 98.0\stdv{0.1} & \underline{76.6}\stdv{0.2} & \underline{98.6}\stdv{0.0} & 98.1\stdv{0.1} \\
    I-JEPA ViT-H/14 & 42.6\stdv{0.3} & \textbf{99.3}\stdv{0.0} & 98.4\stdv{0.0} & 19.3\stdv{0.1} & \textbf{99.2}\stdv{0.0} & 98.6\stdv{0.1} & 76.8\stdv{0.1} & \underline{98.9}\stdv{0.0} & 98.0\stdv{0.1} & 25.4\stdv{0.1} & \textbf{98.7}\stdv{0.0} & 98.5\stdv{0.1} \\
    \bottomrule
  \end{tabular}%
  \caption{\textbf{Linear-probe baseline across backbones.} A single plain linear classifier on the backbone's global descriptor (CLS token where available, else mean-pooled patches). For each dataset we report accuracy (Acc., \%, $\uparrow$) and class-independence (CI, $\uparrow$) and spatial diversity (SD@5, $\uparrow$). The best per column is in bold, the second best underlined. $\mathrm{SD}@5$ is reported descriptively and left out of the ranking (Appendix~\ref{app:spatial-diversity}).}
  \label{tab:linear-probe-backbones}
\end{table*}

\subsection{ProtoQPM Across Backbones}
\label{app:qualitative}
Table~\ref{tab:backbone-sizes-full} reports fine-tune and projected accuracy and the full interpretability suite (CI, LCKA, Simulability, SD@5) for ProtoQPM, across the three DINOv2 sizes (S/14, B/14, L/14) and the non-DINOv2 backbones, on all four datasets at the $(200, 6)$ budget, so the numbers are directly comparable with Tables~\ref{tab:main}--\ref{tab:backbones}. Among the DINOv2 sizes, two trends hold. First, accuracy is non-monotonic in size: the base model is the strongest DINOv2 variant on three of the four datasets, with the large backbone underperforming it except on FGVC-Aircraft, while the small backbone trails by a few points. Second, Simulability falls as the backbone grows, monotonically on CUB-200-2011, Stanford Cars and FGVC-Aircraft (most steeply on the latter, $52.9 \to 32.5$ from S/14 to L/14), and from S/14 to L/14 on Stanford Dogs, where B/14 and L/14 sit within noise of each other ($65.8$ vs.\ $67.9$); LCKA and SD@5 stay comparatively stable, and class-independence is high and near-constant throughout. Across backbones, DINOv3 matches or exceeds DINOv2-B/14 on the less fine-grained Stanford Cars and FGVC-Aircraft, SigLIP\,2 is strong on Cars but weaker on the bird and dog sets, and I-JEPA's average-pooled patch tokens lag on the fine-grained datasets, mirroring the linear-probe trends (Table~\ref{tab:linear-probe-backbones}).

\begin{table*}[!t]
  \centering
  \setlength{\tabcolsep}{5pt}
  \renewcommand{\arraystretch}{1.2}
  \begin{tabular}{ll cc cccc}
    \toprule
    Dataset & Backbone & FT Acc.\ $\uparrow$ & Proj.\ Acc.\ $\uparrow$ & CI\ $\uparrow$ & LCKA $\uparrow$ & Simul.\ $\uparrow$ & SD@5 $\uparrow$ \\
    \midrule
    \multirow{6}{*}{\shortstack[l]{CUB-200-2011\\ \citep{wahCaltechUCSDBirds2002011Dataset2011}}}
       & S/14            & \underline{86.4}\stdv{0.3} & \underline{85.8}\stdv{0.4} & \textbf{98.2}\stdv{0.1} & \underline{80.9}\stdv{0.9} & \textbf{73.1}\stdv{1.9} & 85.9\stdv{1.0} \\
       & B/14            & \textbf{89.5}\stdv{0.3} & \textbf{89.1}\stdv{0.3} & \underline{98.1}\stdv{0.0} & \textbf{81.4}\stdv{1.2} & \underline{67.9}\stdv{1.3} & 85.5\stdv{0.5} \\
       & L/14            & 85.5\stdv{0.3} & 85.0\stdv{0.4} & 97.9\stdv{0.0} & 78.3\stdv{0.9} & 52.6\stdv{2.6} & 80.1\stdv{2.4} \\
       \cmidrule(lr){2-8}
       & DINOv3 ViT-B/16 & \textbf{88.5}\stdv{0.2} & \textbf{88.3}\stdv{0.3} & \textbf{98.1}\stdv{0.0} & \textbf{75.4}\stdv{1.2} & \textbf{65.2}\stdv{3.7} & 87.8\stdv{1.4} \\
       & SigLIP\,2       & \underline{79.7}\stdv{0.3} & \underline{78.8}\stdv{0.5} & 97.5\stdv{0.0} & 66.5\stdv{2.8} & \underline{46.3}\stdv{0.9} & 79.5\stdv{1.1} \\
       & I-JEPA ViT-H/14 & 62.6\stdv{0.7} & 60.8\stdv{1.0} & \underline{97.9}\stdv{0.0} & \underline{71.5}\stdv{2.5} & 35.6\stdv{2.0} & 82.3\stdv{1.2} \\
    \midrule\midrule
    \multirow{6}{*}{\shortstack[l]{Stanford Cars\\ \citep{krause3DObjectRepresentations2013}}}
       & S/14            & 85.5\stdv{0.2} & 84.4\stdv{0.3} & 97.5\stdv{0.1} & \textbf{75.9}\stdv{1.8} & \textbf{72.6}\stdv{0.8} & 77.6\stdv{1.1} \\
       & B/14            & \textbf{91.6}\stdv{0.4} & \textbf{91.1}\stdv{0.4} & \textbf{97.7}\stdv{0.1} & 67.2\stdv{6.0} & \underline{68.1}\stdv{1.4} & 79.2\stdv{1.5} \\
       & L/14            & \underline{90.3}\stdv{0.8} & \underline{89.6}\stdv{0.9} & \underline{97.6}\stdv{0.1} & \underline{75.9}\stdv{9.4} & 55.5\stdv{2.1} & 79.9\stdv{2.3} \\
       \cmidrule(lr){2-8}
       & DINOv3 ViT-B/16 & \underline{93.4}\stdv{0.1} & \underline{93.3}\stdv{0.1} & \underline{97.7}\stdv{0.1} & \underline{65.5}\stdv{5.0} & \textbf{67.8}\stdv{2.3} & 84.5\stdv{1.5} \\
       & SigLIP\,2       & \textbf{93.8}\stdv{0.2} & \textbf{93.5}\stdv{0.3} & \textbf{97.8}\stdv{0.1} & 62.4\stdv{1.8} & \underline{34.9}\stdv{3.4} & 83.2\stdv{0.7} \\
       & I-JEPA ViT-H/14 & 43.2\stdv{1.1} & 38.9\stdv{1.0} & 97.7\stdv{0.1} & \textbf{69.6}\stdv{4.1} & 24.2\stdv{2.4} & 70.0\stdv{2.2} \\
    \midrule\midrule
    \multirow{6}{*}{\shortstack[l]{Stanford Dogs\\ \citep{khosla2011stanforddogs}}}
       & S/14            & 82.4\stdv{0.1} & 81.5\stdv{0.2} & \textbf{96.7}\stdv{0.1} & 74.8\stdv{1.9} & \textbf{73.4}\stdv{0.5} & 79.6\stdv{0.9} \\
       & B/14            & \textbf{87.6}\stdv{0.3} & \textbf{86.9}\stdv{0.4} & \underline{96.6}\stdv{0.1} & \underline{74.8}\stdv{3.5} & 65.8\stdv{2.1} & 78.7\stdv{0.7} \\
       & L/14            & \underline{86.9}\stdv{0.2} & \underline{85.8}\stdv{0.5} & 96.2\stdv{0.1} & \textbf{77.9}\stdv{2.4} & \underline{67.9}\stdv{1.5} & 77.7\stdv{2.3} \\
       \cmidrule(lr){2-8}
       & DINOv3 ViT-B/16 & \textbf{87.6}\stdv{0.1} & \textbf{87.4}\stdv{0.2} & \underline{96.7}\stdv{0.1} & \underline{76.2}\stdv{1.2} & \textbf{76.4}\stdv{1.5} & 83.2\stdv{1.4} \\
       & SigLIP\,2       & \underline{81.9}\stdv{0.2} & \underline{81.0}\stdv{0.4} & 96.4\stdv{0.1} & 59.8\stdv{5.0} & \underline{51.6}\stdv{4.0} & 73.2\stdv{0.6} \\
       & I-JEPA ViT-H/14 & 79.6\stdv{0.3} & 79.2\stdv{0.4} & \textbf{97.1}\stdv{0.1} & \textbf{76.6}\stdv{0.9} & 18.0\stdv{1.8} & 83.5\stdv{2.0} \\
    \midrule\midrule
    \multirow{6}{*}{\shortstack[l]{FGVC-Aircraft\\ \citep{maji2013fgvc}}}
       & S/14            & 76.9\stdv{0.7} & 75.2\stdv{0.6} & \textbf{96.2}\stdv{0.1} & \textbf{79.4}\stdv{2.2} & \textbf{52.9}\stdv{2.9} & 76.5\stdv{2.2} \\
       & B/14            & \underline{82.6}\stdv{0.9} & \underline{81.5}\stdv{1.0} & \underline{96.1}\stdv{0.0} & \underline{70.9}\stdv{3.3} & \underline{44.8}\stdv{3.5} & 73.6\stdv{2.0} \\
       & L/14            & \textbf{83.1}\stdv{1.0} & \textbf{81.7}\stdv{1.0} & 95.9\stdv{0.1} & 64.4\stdv{6.9} & 32.5\stdv{4.5} & 73.7\stdv{0.5} \\
       \cmidrule(lr){2-8}
       & DINOv3 ViT-B/16 & \textbf{87.4}\stdv{0.7} & \textbf{87.0}\stdv{0.6} & \textbf{96.7}\stdv{0.2} & \textbf{85.6}\stdv{0.5} & \textbf{64.3}\stdv{4.2} & 78.5\stdv{2.1} \\
       & SigLIP\,2       & \underline{82.0}\stdv{0.3} & \underline{80.5}\stdv{0.6} & 95.4\stdv{0.3} & 55.2\stdv{5.5} & 23.8\stdv{2.7} & 72.1\stdv{2.0} \\
       & I-JEPA ViT-H/14 & 60.5\stdv{1.3} & 56.6\stdv{2.0} & \underline{95.6}\stdv{0.2} & \underline{84.1}\stdv{0.7} & \underline{24.8}\stdv{1.7} & 62.7\stdv{1.7} \\
    \bottomrule
  \end{tabular}
  \caption{\textbf{ProtoQPM across backbones.} Fine-tune and projected accuracy, and the full interpretability suite on the projected model (CI, LCKA, Simulability, SD@5), across all frozen backbones on the four datasets. Each dataset groups the three DINOv2 sizes (S/14, B/14, L/14) above the divider and the non-DINOv2 backbones (DINOv3 ViT-B/16, SigLIP\,2, I-JEPA ViT-H/14) below; within each group the best per metric is in bold, the second best underlined. The DINOv2-B/14 rows correspond to the $(200, 6)$ rows of Tables~\ref{tab:main}--\ref{tab:interp}. Simulability for the DINOv3 backbone uses DINOv3 as its own reference and is reference-circular (App.~\ref{app:simulability}); read those cells as indicative. $\mathrm{SD}@5$ is reported descriptively and left out of the ranking (Appendix~\ref{app:spatial-diversity}).}
  \label{tab:backbone-sizes-full}
\end{table*}

\subsection{Fine-Tune-Stage Reference}
\label{app:backbones-finetune}
Table~\ref{tab:backbone-finetune} reports the fine-tune stage of ProtoQPM across the same backbones and datasets: the point after QP prototype selection and BLDD binary-decision training, but before the prototypes are grounded onto real patches. It is the intermediate stage between the dense reference (Table~\ref{tab:backbone-dense}) and the projected model (Table~\ref{tab:backbone-sizes-full}), carrying the same interpretability suite. Two readings matter. Reading the fine-tune accuracy against the dense accuracy in Table~\ref{tab:backbone-dense} isolates the cost of the selected prototypes meeting the binary decision layer: it is negligible at the small and base DINOv2 sizes but grows with backbone size. Reading Simulability against its projected value in Table~\ref{tab:backbone-sizes-full} shows that grounding the prototypes onto real patches (the fine-tune $\to$ projected step) raises Simulability, while maintaining accuracy, increasingly so at the larger backbones, making their evidence easier to read off. LCKA measures the backbone-to-adapter alignment of the fine-tuned feature space, which the subsequent grounding step leaves unchanged, so it equals the projected LCKA in Table~\ref{tab:backbone-sizes-full}. 

\begin{table*}[!t]
  \centering
  \setlength{\tabcolsep}{5pt}
  \renewcommand{\arraystretch}{1.2}
  \begin{tabular}{ll ccccc}
    \toprule
    Dataset & Backbone & Acc.\ $\uparrow$ & CI\ $\uparrow$ & LCKA $\uparrow$ & Simul.\ $\uparrow$ & SD@5 $\uparrow$ \\
    \midrule
    \multirow{6}{*}{\shortstack[l]{CUB-200-2011\\ \citep{wahCaltechUCSDBirds2002011Dataset2011}}}
       & S/14            & \underline{86.4}\stdv{0.3} & \textbf{98.3}\stdv{0.1} & \underline{80.9}\stdv{0.9} & \textbf{60.6}\stdv{3.2} & 85.8\stdv{0.8} \\
       & B/14            & \textbf{89.5}\stdv{0.3} & \underline{98.2}\stdv{0.0} & \textbf{81.4}\stdv{1.2} & \underline{52.5}\stdv{4.5} & 85.4\stdv{0.5} \\
       & L/14            & 85.5\stdv{0.3} & 98.0\stdv{0.0} & 78.3\stdv{0.9} & 38.7\stdv{3.3} & 80.5\stdv{2.1} \\
       \cmidrule(lr){2-7}
       & DINOv3 ViT-B/16 & \textbf{88.5}\stdv{0.2} & \textbf{98.2}\stdv{0.0} & \textbf{75.4}\stdv{1.2} & \textbf{46.6}\stdv{4.3} & 88.2\stdv{1.4} \\
       & SigLIP\,2       & \underline{79.7}\stdv{0.3} & 97.2\stdv{0.1} & 66.5\stdv{2.8} & \underline{43.9}\stdv{1.5} & 80.4\stdv{1.3} \\
       & I-JEPA ViT-H/14 & 62.6\stdv{0.7} & \underline{98.0}\stdv{0.0} & \underline{71.5}\stdv{2.5} & 28.6\stdv{2.3} & 82.6\stdv{1.0} \\
    \midrule\midrule
    \multirow{6}{*}{\shortstack[l]{Stanford Cars\\ \citep{krause3DObjectRepresentations2013}}}
       & S/14            & 85.5\stdv{0.2} & 97.6\stdv{0.1} & \textbf{75.9}\stdv{1.8} & \textbf{55.4}\stdv{2.2} & 77.5\stdv{1.1} \\
       & B/14            & \textbf{91.6}\stdv{0.4} & \underline{97.6}\stdv{0.1} & 67.2\stdv{6.0} & \underline{54.1}\stdv{2.6} & 79.5\stdv{1.4} \\
       & L/14            & \underline{90.3}\stdv{0.8} & \textbf{97.7}\stdv{0.1} & \underline{75.9}\stdv{9.4} & 30.1\stdv{3.7} & 80.4\stdv{2.2} \\
       \cmidrule(lr){2-7}
       & DINOv3 ViT-B/16 & \underline{93.4}\stdv{0.1} & \textbf{97.7}\stdv{0.0} & \underline{65.5}\stdv{5.0} & \textbf{45.5}\stdv{2.3} & 85.2\stdv{1.3} \\
       & SigLIP\,2       & \textbf{93.8}\stdv{0.2} & 97.4\stdv{0.2} & 62.4\stdv{1.8} & \underline{33.1}\stdv{3.4} & 83.5\stdv{0.6} \\
       & I-JEPA ViT-H/14 & 43.2\stdv{1.1} & \underline{97.6}\stdv{0.1} & \textbf{69.6}\stdv{4.1} & 16.2\stdv{2.6} & 70.4\stdv{2.2} \\
    \midrule\midrule
    \multirow{6}{*}{\shortstack[l]{Stanford Dogs\\ \citep{khosla2011stanforddogs}}}
       & S/14            & 82.4\stdv{0.1} & \textbf{96.8}\stdv{0.1} & 74.8\stdv{1.9} & \textbf{61.1}\stdv{1.9} & 78.6\stdv{1.2} \\
       & B/14            & \textbf{87.6}\stdv{0.3} & \underline{96.7}\stdv{0.1} & \underline{74.8}\stdv{3.5} & 39.5\stdv{3.6} & 77.7\stdv{1.0} \\
       & L/14            & \underline{86.9}\stdv{0.2} & 96.5\stdv{0.1} & \textbf{77.9}\stdv{2.4} & \underline{53.1}\stdv{2.4} & 77.4\stdv{2.1} \\
       \cmidrule(lr){2-7}
       & DINOv3 ViT-B/16 & \textbf{87.6}\stdv{0.1} & \underline{96.5}\stdv{0.1} & \underline{76.2}\stdv{1.2} & \textbf{61.5}\stdv{3.8} & 83.7\stdv{1.7} \\
       & SigLIP\,2       & \underline{81.9}\stdv{0.2} & 95.4\stdv{0.2} & 59.8\stdv{5.0} & \underline{49.0}\stdv{3.5} & 72.8\stdv{0.7} \\
       & I-JEPA ViT-H/14 & 79.6\stdv{0.3} & \textbf{97.4}\stdv{0.1} & \textbf{76.6}\stdv{0.9} & 9.5\stdv{0.8} & 82.4\stdv{1.7} \\
    \midrule\midrule
    \multirow{6}{*}{\shortstack[l]{FGVC-Aircraft\\ \citep{maji2013fgvc}}}
       & S/14            & 76.9\stdv{0.7} & \textbf{96.8}\stdv{0.1} & \textbf{79.4}\stdv{2.2} & \textbf{35.6}\stdv{4.7} & 76.7\stdv{2.4} \\
       & B/14            & \underline{82.6}\stdv{0.9} & \underline{96.6}\stdv{0.0} & \underline{70.9}\stdv{3.3} & \underline{31.7}\stdv{4.0} & 74.1\stdv{2.1} \\
       & L/14            & \textbf{83.1}\stdv{1.0} & 96.1\stdv{0.1} & 64.4\stdv{6.9} & 8.2\stdv{3.8} & 73.5\stdv{0.9} \\
       \cmidrule(lr){2-7}
       & DINOv3 ViT-B/16 & \textbf{87.4}\stdv{0.7} & \textbf{97.1}\stdv{0.1} & \textbf{85.6}\stdv{0.5} & \textbf{42.2}\stdv{0.6} & 79.0\stdv{2.2} \\
       & SigLIP\,2       & \underline{82.0}\stdv{0.3} & 94.4\stdv{0.2} & 55.2\stdv{5.5} & \underline{21.3}\stdv{2.3} & 71.2\stdv{2.2} \\
       & I-JEPA ViT-H/14 & 60.5\stdv{1.3} & \underline{95.7}\stdv{0.2} & \underline{84.1}\stdv{0.7} & 12.7\stdv{1.2} & 63.7\stdv{1.9} \\
    \bottomrule
  \end{tabular}
  \caption{\textbf{ProtoQPM fine-tune stage across backbones.} The intermediate stage between the dense reference (Table~\ref{tab:backbone-dense}) and the projected model (Table~\ref{tab:backbone-sizes-full}): prototypes have been QP-selected and the BLDD binary decision layer trained, but the prototypes are not yet grounded onto real patches. Same suite as those tables: accuracy, class-independence (CI), LCKA (unchanged by the subsequent grounding step, so it equals the projected LCKA), Simulability (Simul.), and spatial diversity (SD@5). Comparing the accuracy here with the dense accuracy (Table~\ref{tab:backbone-dense}) isolates the cost of the binary decision layer meeting the selected prototypes, which grows with backbone size; comparing Simulability with the projected value (Table~\ref{tab:backbone-sizes-full}) shows grounding \emph{raises} readability, increasingly so at larger backbones. Each dataset groups the three DINOv2 sizes above the divider and the non-DINOv2 backbones below; within each group the best per metric is in bold, the second best underlined. $\mathrm{SD}@5$ is reported descriptively and left out of the ranking (Appendix~\ref{app:spatial-diversity}).}
  \label{tab:backbone-finetune}
\end{table*}

\subsection{Dense-Stage Reference}
\label{app:backbones-dense}
Table~\ref{tab:backbone-dense} gives the dense-stage counterpart of Table~\ref{tab:backbone-sizes-full}: the MLP-adapter dense classifier as evaluated at the dense stage, before QPM prototype selection and conservation-driven fine-tuning, for the same backbones, datasets, and seeds. We report the same interpretability suite as Table~\ref{tab:backbone-sizes-full}, collapsed to the single dense accuracy (there is no fine-tune/projection split yet): accuracy, class-independence, LCKA, Simulability, and spatial diversity (SD@5). Here LCKA is the backbone-to-dense-adapter alignment, i.e.\ the alignment \emph{before} any conservation loss is applied. Besides ablating $\lambda_{\text{CoFS}}$ it is a natural baseline for reading off what CoFS does: the projected LCKA in Table~\ref{tab:backbone-sizes-full} is markedly higher, further confirming that the conservation loss, not the dense adapter, is what pulls the fine-tuned feature space back toward the frozen backbone. Simulability is read off the dense model's prototype layer over its full candidate set. 

\begin{table*}[!t]
  \centering
  \setlength{\tabcolsep}{5pt}
  \renewcommand{\arraystretch}{1.2}
  \begin{tabular}{ll ccccc}
    \toprule
    Dataset & Backbone & Acc.\ $\uparrow$ & CI\ $\uparrow$ & LCKA $\uparrow$ & Simul.\ $\uparrow$ & SD@5 $\uparrow$ \\
    \midrule
    \multirow{6}{*}{\shortstack[l]{CUB-200-2011\\ \citep{wahCaltechUCSDBirds2002011Dataset2011}}}
       & S/14            & 85.3\stdv{0.3} & \textbf{99.0}\stdv{0.0} & \textbf{51.2}\stdv{1.8} & \textbf{44.6}\stdv{1.4} & 83.3\stdv{0.9} \\
       & B/14            & \textbf{89.5}\stdv{0.2} & \underline{99.0}\stdv{0.0} & \underline{45.0}\stdv{0.9} & \underline{40.0}\stdv{0.5} & 82.1\stdv{1.8} \\
       & L/14            & \underline{89.4}\stdv{0.3} & 98.9\stdv{0.0} & 39.3\stdv{1.1} & 33.3\stdv{2.1} & 78.7\stdv{1.3} \\
       \cmidrule(lr){2-7}
       & DINOv3 ViT-B/16 & \textbf{88.3}\stdv{0.2} & \underline{99.0}\stdv{0.0} & \underline{42.0}\stdv{1.1} & \textbf{50.3}\stdv{1.8} & 81.4\stdv{1.4} \\
       & SigLIP\,2       & \underline{80.8}\stdv{0.3} & 98.9\stdv{0.0} & \textbf{54.6}\stdv{1.7} & 33.4\stdv{1.2} & 73.6\stdv{1.5} \\
       & I-JEPA ViT-H/14 & 61.4\stdv{1.6} & \textbf{99.0}\stdv{0.0} & 27.4\stdv{2.2} & \underline{40.1}\stdv{2.0} & 82.8\stdv{1.4} \\
    \midrule\midrule
    \multirow{6}{*}{\shortstack[l]{Stanford Cars\\ \citep{krause3DObjectRepresentations2013}}}
       & S/14            & 84.6\stdv{0.6} & \textbf{98.8}\stdv{0.0} & \textbf{50.9}\stdv{1.2} & \textbf{42.5}\stdv{0.8} & 74.3\stdv{0.9} \\
       & B/14            & \underline{92.5}\stdv{0.2} & \underline{98.8}\stdv{0.0} & \underline{48.1}\stdv{0.8} & \underline{37.9}\stdv{1.5} & 73.3\stdv{1.6} \\
       & L/14            & \textbf{94.1}\stdv{0.2} & 98.8\stdv{0.0} & 45.9\stdv{1.2} & 32.1\stdv{1.4} & 73.2\stdv{2.4} \\
       \cmidrule(lr){2-7}
       & DINOv3 ViT-B/16 & \underline{93.8}\stdv{0.2} & \underline{98.8}\stdv{0.0} & \underline{50.4}\stdv{0.9} & \textbf{42.3}\stdv{1.3} & 77.9\stdv{1.3} \\
       & SigLIP\,2       & \textbf{94.7}\stdv{0.2} & 98.6\stdv{0.0} & \textbf{56.7}\stdv{1.7} & 23.4\stdv{1.3} & 75.2\stdv{1.3} \\
       & I-JEPA ViT-H/14 & 41.8\stdv{1.7} & \textbf{98.9}\stdv{0.0} & 47.5\stdv{2.2} & \underline{38.7}\stdv{2.8} & 69.7\stdv{2.1} \\
    \midrule\midrule
    \multirow{6}{*}{\shortstack[l]{Stanford Dogs\\ \citep{khosla2011stanforddogs}}}
       & S/14            & 79.5\stdv{0.3} & \textbf{98.2}\stdv{0.0} & \textbf{47.1}\stdv{0.8} & \textbf{45.1}\stdv{0.6} & 73.8\stdv{1.7} \\
       & B/14            & \underline{86.3}\stdv{0.3} & 98.2\stdv{0.0} & 39.6\stdv{0.7} & \underline{40.0}\stdv{1.2} & 74.3\stdv{2.0} \\
       & L/14            & \textbf{87.3}\stdv{0.2} & \underline{98.2}\stdv{0.0} & \underline{40.9}\stdv{1.0} & 35.2\stdv{1.0} & 69.1\stdv{1.1} \\
       \cmidrule(lr){2-7}
       & DINOv3 ViT-B/16 & \textbf{85.7}\stdv{0.4} & \textbf{98.2}\stdv{0.0} & \underline{43.9}\stdv{1.8} & \textbf{47.9}\stdv{0.7} & 78.3\stdv{1.5} \\
       & SigLIP\,2       & \underline{81.1}\stdv{0.5} & 98.1\stdv{0.0} & \textbf{55.3}\stdv{1.1} & \underline{29.0}\stdv{1.3} & 68.2\stdv{0.8} \\
       & I-JEPA ViT-H/14 & 80.3\stdv{0.2} & \underline{98.2}\stdv{0.0} & 30.4\stdv{0.7} & 20.4\stdv{0.8} & 81.3\stdv{0.9} \\
    \midrule\midrule
    \multirow{6}{*}{\shortstack[l]{FGVC-Aircraft\\ \citep{maji2013fgvc}}}
       & S/14            & 75.2\stdv{0.3} & \textbf{98.1}\stdv{0.0} & \underline{46.7}\stdv{2.8} & \textbf{38.1}\stdv{2.4} & 70.0\stdv{2.4} \\
       & B/14            & \underline{84.2}\stdv{0.8} & \underline{98.0}\stdv{0.0} & 43.2\stdv{2.2} & \underline{30.2}\stdv{2.8} & 66.7\stdv{2.1} \\
       & L/14            & \textbf{88.9}\stdv{0.6} & 98.0\stdv{0.0} & \textbf{53.8}\stdv{1.1} & 23.4\stdv{1.1} & 63.9\stdv{0.9} \\
       \cmidrule(lr){2-7}
       & DINOv3 ViT-B/16 & \textbf{87.1}\stdv{0.3} & \underline{97.9}\stdv{0.0} & 47.4\stdv{2.4} & \underline{37.3}\stdv{2.6} & 73.4\stdv{2.3} \\
       & SigLIP\,2       & \underline{81.4}\stdv{0.3} & 97.9\stdv{0.0} & \textbf{51.5}\stdv{2.4} & 19.1\stdv{0.2} & 71.7\stdv{0.7} \\
       & I-JEPA ViT-H/14 & 64.2\stdv{0.6} & \textbf{98.0}\stdv{0.0} & \underline{47.4}\stdv{3.8} & \textbf{37.6}\stdv{1.6} & 55.8\stdv{2.6} \\
    \bottomrule
  \end{tabular}
  \caption{\textbf{ProtoQPM dense stage across backbones.} The MLP-adapter dense classifier before QPM prototype selection and conservation-driven fine-tuning, the reference point for the projected ProtoQPM results in Table~\ref{tab:backbone-sizes-full}, on the four datasets. Same suite as that table, collapsed to the single dense accuracy: accuracy, class-independence, LCKA (backbone-to-dense-adapter alignment, i.e.\ before conservation), Simulability (over the dense model's full candidate prototype set), and spatial diversity (SD@5). Each dataset groups the DINOv2 sizes above the divider and the non-DINOv2 backbones below; within each group the best entry per metric is in bold, the second best underlined. $\mathrm{SD}@5$ is reported descriptively and left out of the ranking (Appendix~\ref{app:spatial-diversity}).}
  \label{tab:backbone-dense}
\end{table*}

\subsection{DINO-QPM Across Backbones}
\label{app:dino-qpm-backbones}
The main interpretability table (Table~\ref{tab:interp}) reports CUB-200-2011 and Stanford Cars for DINOv2-B/14. Table~\ref{tab:dino-qpm-backbones} extends the DINO-QPM baseline across the DINOv2 sizes and the non-DINOv2 backbones, on all four datasets with the full interpretability suite (class-independence, LCKA, Simulability, SD@5), the prototype-free counterpart to the ProtoQPM Table~\ref{tab:backbone-sizes-full}. Comparing each DINO-QPM accuracy here with the ProtoQPM accuracy in Table~\ref{tab:backbone-sizes-full} isolates the cost of the prototype layer per backbone. The linear-probe baseline across backbones is Table~\ref{tab:linear-probe-backbones}.

That cost is small and backbone-dependent. On DINOv3, projected ProtoQPM accuracy is within about a point of DINO-QPM on every dataset, so the interpretable prototype mechanism is nearly free; on SigLIP\,2 it costs a few points and on I-JEPA the most. This completes the decomposition of the ProtoQPM-versus-probe gap.

\begin{table*}[!t]
  \centering
  \setlength{\tabcolsep}{5pt}
  \renewcommand{\arraystretch}{1.2}
  \begin{tabular}{ll ccccc}
    \toprule
    Dataset & Backbone & Acc.\ $\uparrow$ & CI\ $\uparrow$ & LCKA $\uparrow$ & Simul.\ $\uparrow$ & SD@5 $\uparrow$ \\
    \midrule
    \multirow{6}{*}{\shortstack[l]{CUB-200-2011\\ \citep{wahCaltechUCSDBirds2002011Dataset2011}}}
       & S/14            & 86.9\stdv{0.1} & \textbf{94.4}\stdv{0.0} & \textbf{29.2}\stdv{0.9} & \underline{38.6}\stdv{2.0} & 96.1\stdv{0.2} \\
       & B/14            & \textbf{90.2}\stdv{0.1} & \underline{94.3}\stdv{0.1} & \underline{27.2}\stdv{2.1} & \textbf{39.1}\stdv{2.3} & 96.9\stdv{0.2} \\
       & L/14            & \underline{90.0}\stdv{0.1} & 94.2\stdv{0.1} & 21.8\stdv{0.8} & 35.6\stdv{2.3} & 94.3\stdv{0.0} \\
       \cmidrule(lr){2-7}
       & DINOv3 ViT-B/16 & \textbf{88.8}\stdv{0.1} & 94.0\stdv{0.1} & \textbf{35.1}\stdv{0.5} & \textbf{48.8}\stdv{2.6} & 96.6\stdv{0.2} \\
       & SigLIP\,2       & \underline{84.7}\stdv{0.1} & \textbf{94.6}\stdv{0.1} & \underline{23.2}\stdv{1.7} & \underline{30.1}\stdv{3.3} & 92.8\stdv{1.1} \\
       & I-JEPA ViT-H/14 & 70.2\stdv{0.4} & \underline{94.2}\stdv{0.1} & 16.2\stdv{0.7} & 1.4\stdv{3.5} & 92.6\stdv{0.4} \\
    \midrule\midrule
    \multirow{6}{*}{\shortstack[l]{Stanford Cars\\ \citep{krause3DObjectRepresentations2013}}}
       & S/14            & 89.6\stdv{0.1} & 93.6\stdv{0.1} & \textbf{21.2}\stdv{0.3} & \textbf{49.6}\stdv{1.1} & 94.2\stdv{0.4} \\
       & B/14            & \underline{93.7}\stdv{0.1} & \textbf{93.7}\stdv{0.1} & \underline{20.3}\stdv{1.5} & \underline{44.8}\stdv{2.5} & 95.8\stdv{0.1} \\
       & L/14            & \textbf{94.6}\stdv{0.1} & \underline{93.7}\stdv{0.1} & 18.5\stdv{1.6} & 42.5\stdv{1.2} & 94.9\stdv{0.2} \\
       \cmidrule(lr){2-7}
       & DINOv3 ViT-B/16 & \underline{94.3}\stdv{0.1} & \underline{93.7}\stdv{0.1} & \textbf{27.7}\stdv{0.9} & \textbf{46.3}\stdv{2.0} & 97.3\stdv{0.1} \\
       & SigLIP\,2       & \textbf{95.0}\stdv{0.1} & \textbf{94.1}\stdv{0.1} & \underline{22.5}\stdv{0.6} & 20.7\stdv{1.9} & 96.8\stdv{0.5} \\
       & I-JEPA ViT-H/14 & 44.8\stdv{1.4} & 88.8\stdv{0.7} & 10.5\stdv{3.2} & \underline{22.6}\stdv{2.3} & 97.0\stdv{0.5} \\
    \midrule\midrule
    \multirow{6}{*}{\shortstack[l]{Stanford Dogs\\ \citep{khosla2011stanforddogs}}}
       & S/14            & 83.4\stdv{0.2} & \textbf{90.6}\stdv{0.1} & \textbf{23.2}\stdv{1.5} & \textbf{41.7}\stdv{2.9} & 95.3\stdv{0.3} \\
       & B/14            & \underline{88.3}\stdv{0.2} & \underline{90.5}\stdv{0.1} & \underline{21.7}\stdv{1.1} & \underline{37.4}\stdv{3.0} & 95.7\stdv{0.2} \\
       & L/14            & \textbf{89.4}\stdv{0.1} & 90.5\stdv{0.2} & 17.4\stdv{1.1} & 36.1\stdv{2.6} & 93.3\stdv{0.2} \\
       \cmidrule(lr){2-7}
       & DINOv3 ViT-B/16 & \textbf{88.0}\stdv{0.2} & \underline{90.5}\stdv{0.2} & \textbf{30.2}\stdv{0.4} & \textbf{45.4}\stdv{0.9} & 96.2\stdv{0.2} \\
       & SigLIP\,2       & \underline{84.0}\stdv{0.2} & \textbf{91.4}\stdv{0.2} & \underline{25.0}\stdv{0.8} & \underline{15.9}\stdv{3.1} & 95.5\stdv{0.3} \\
       & I-JEPA ViT-H/14 & 80.6\stdv{0.3} & 90.5\stdv{0.2} & 17.0\stdv{0.6} & 5.0\stdv{0.7} & 96.1\stdv{0.1} \\
    \midrule\midrule
    \multirow{6}{*}{\shortstack[l]{FGVC-Aircraft\\ \citep{maji2013fgvc}}}
       & S/14            & 80.1\stdv{0.7} & 88.6\stdv{0.1} & \textbf{24.5}\stdv{2.7} & \textbf{39.5}\stdv{3.6} & 96.4\stdv{0.1} \\
       & B/14            & \underline{87.6}\stdv{0.5} & \textbf{88.7}\stdv{0.1} & \underline{24.3}\stdv{2.2} & \underline{38.1}\stdv{3.7} & 97.6\stdv{0.1} \\
       & L/14            & \textbf{91.5}\stdv{0.2} & \underline{88.7}\stdv{0.2} & 17.5\stdv{0.3} & 31.9\stdv{2.5} & 97.6\stdv{0.2} \\
       \cmidrule(lr){2-7}
       & DINOv3 ViT-B/16 & \textbf{88.1}\stdv{0.3} & \underline{88.8}\stdv{0.2} & \textbf{29.5}\stdv{0.3} & \textbf{55.4}\stdv{1.0} & 97.6\stdv{0.1} \\
       & SigLIP\,2       & \underline{84.7}\stdv{0.5} & \textbf{89.3}\stdv{0.2} & \underline{20.3}\stdv{1.2} & 17.5\stdv{3.7} & 95.2\stdv{0.6} \\
       & I-JEPA ViT-H/14 & 61.3\stdv{1.4} & 77.0\stdv{3.4} & 10.7\stdv{1.7} & \underline{26.0}\stdv{4.9} & 97.2\stdv{0.2} \\
    \bottomrule
  \end{tabular}
  \caption{\textbf{DINO-QPM across backbones.} The prototype-free counterpart to ProtoQPM (Table~\ref{tab:backbone-sizes-full}) at the DINO-QPM budget ($N_f^{*}=50$, $N_f^c=5$), on the four datasets. DINO-QPM has no projection, so a single accuracy is reported with the interpretability suite (CI, LCKA, Simulability, SD@5), on the pooled patch descriptor as in ProtoQPM. Comparing each accuracy here with the projected ProtoQPM accuracy in Table~\ref{tab:backbone-sizes-full} isolates the prototype-layer cost per backbone. Each dataset groups the DINOv2 sizes above the divider and the non-DINOv2 backbones below; within each group the best per metric is in bold, the second best underlined. $\mathrm{SD}@5$ is reported descriptively and left out of the ranking (Appendix~\ref{app:spatial-diversity}).}
  \label{tab:dino-qpm-backbones}
\end{table*}

\subsection{Uncropped CUB-200-2011}
\label{app:uncrop-cub}
Most of the predecessing results crop CUB-200-2011 to its ground-truth bounding boxes. Table~\ref{tab:uncrop-cub} repeats the full suite on \emph{uncropped} CUB-200-2011, the harder setting with background clutter, for all three approaches and every ProtoQPM stage, so the pipeline can be read end to end without crops.

Two findings carry over from the cropped results. First, ProtoQPM's interpretability advantage survives the clutter: its projected model attains the best Simulability among the compared methods on every backbone (well ahead of the linear probe and DINO-QPM on DINOv2-S/14), while class-independence stays high, above DINO-QPM's. Second, accuracy stays competitive: the projected model remains close to the linear probe on the smaller DINOv2 backbones (S/14, B/14) and exceeds it on SigLIP\,2 and I-JEPA, with the gap widening only at DINOv2-L/14, the same backbone-size-dependent prototype-selection cost documented in Appendix~\ref{app:backbones}. The uncropped setting therefore preserves the paper's central result, strong grounded interpretability at competitive accuracy, without relying on ground-truth localisation.

\begin{table*}[!t]
  \centering
  \setlength{\tabcolsep}{5pt}
  \renewcommand{\arraystretch}{1.15}
  \begin{tabular}{lll ccccc}
    \toprule
    Backbone & Method & Stage & Acc $\uparrow$ & CI\ $\uparrow$ & LCKA $\uparrow$ & Simul.\ $\uparrow$ & SD@5 $\uparrow$ \\
    \midrule
      \multirow{5}{*}{DINOv2-S/14} & \multirow{3}{*}{ProtoQPM (Ours)} & Dense & 79.4\stdv{0.2} & \underline{99.0}\stdv{0.0} & 53.2\stdv{0.9} & 43.8\stdv{1.0} & 71.2\stdv{1.0} \\
       &  & Fine-tune & 82.3\stdv{0.1} & 98.2\stdv{0.1} & \underline{83.8}\stdv{0.7} & \underline{52.9}\stdv{3.7} & 51.8\stdv{1.4} \\
       &  & \cellcolor{oursrow}Projected & \cellcolor{oursrow}81.0\stdv{0.2} & \cellcolor{oursrow}98.1\stdv{0.1} & \cellcolor{oursrow}\underline{83.8}\stdv{0.7} & \cellcolor{oursrow}\textbf{67.7}\stdv{1.7} & \cellcolor{oursrow}61.0\stdv{1.8} \\
      \cmidrule(lr){2-8}
       & Linear Probe &  & \textbf{84.3}\stdv{0.2} & \textbf{99.2}\stdv{0.0} & \textbf{100.0}$^\dagger$ & 38.2\stdv{0.0} & 47.0\stdv{0.2} \\
       & DINO-QPM &  & \underline{82.6}\stdv{0.2} & 93.9\stdv{0.1} & 27.4\stdv{0.5} & 31.7\stdv{1.4} & 89.6\stdv{0.2} \\
    \midrule
      \multirow{5}{*}{DINOv2-B/14} & \multirow{3}{*}{ProtoQPM (Ours)} & Dense & 86.5\stdv{0.2} & \underline{99.0}\stdv{0.0} & 44.4\stdv{1.4} & 37.6\stdv{1.9} & 74.3\stdv{1.1} \\
       &  & Fine-tune & 86.5\stdv{0.4} & 98.3\stdv{0.0} & \underline{80.8}\stdv{0.9} & \underline{49.3}\stdv{1.9} & 53.7\stdv{1.2} \\
       &  & \cellcolor{oursrow}Projected & \cellcolor{oursrow}85.8\stdv{0.3} & \cellcolor{oursrow}98.2\stdv{0.0} & \cellcolor{oursrow}\underline{80.8}\stdv{0.9} & \cellcolor{oursrow}\textbf{65.1}\stdv{0.9} & \cellcolor{oursrow}63.6\stdv{1.4} \\
      \cmidrule(lr){2-8}
       & Linear Probe &  & \underline{88.0}\stdv{0.1} & \textbf{99.2}\stdv{0.0} & \textbf{100.0}$^\dagger$ & 29.2\stdv{0.0} & 49.5\stdv{0.1} \\
       & DINO-QPM &  & \textbf{88.4}\stdv{0.3} & 93.9\stdv{0.1} & 27.9\stdv{0.2} & 28.6\stdv{5.1} & 91.6\stdv{0.3} \\
    \midrule
      \multirow{5}{*}{DINOv2-L/14} & \multirow{3}{*}{ProtoQPM (Ours)} & Dense & 87.1\stdv{0.7} & \underline{98.9}\stdv{0.0} & 41.2\stdv{0.4} & \underline{30.3}\stdv{1.2} & 70.8\stdv{1.8} \\
       &  & Fine-tune & 83.5\stdv{1.0} & 98.0\stdv{0.1} & \underline{71.4}\stdv{5.6} & 24.8\stdv{5.0} & 59.9\stdv{2.1} \\
       &  & \cellcolor{oursrow}Projected & \cellcolor{oursrow}82.5\stdv{1.2} & \cellcolor{oursrow}98.0\stdv{0.1} & \cellcolor{oursrow}\underline{71.4}\stdv{5.6} & \cellcolor{oursrow}\textbf{46.8}\stdv{3.6} & \cellcolor{oursrow}68.1\stdv{1.3} \\
      \cmidrule(lr){2-8}
       & Linear Probe &  & \textbf{89.1}\stdv{0.1} & \textbf{99.2}\stdv{0.0} & \textbf{100.0}$^\dagger$ & 24.2\stdv{0.0} & 52.8\stdv{0.1} \\
       & DINO-QPM &  & \underline{88.2}\stdv{0.3} & 94.1\stdv{0.1} & 22.9\stdv{0.4} & 29.4\stdv{6.0} & 91.4\stdv{0.3} \\
    \midrule\midrule
      \multirow{5}{*}{DINOv3 ViT-B/16} & \multirow{3}{*}{ProtoQPM (Ours)} & Dense & 84.1\stdv{0.2} & \underline{99.0}\stdv{0.0} & 38.5\stdv{0.8} & \underline{48.3}\stdv{1.1} & 68.1\stdv{1.7} \\
       &  & Fine-tune & \underline{85.7}\stdv{0.6} & 98.2\stdv{0.1} & \underline{77.3}\stdv{2.3} & 31.3\stdv{4.6} & 43.5\stdv{0.8} \\
       &  & \cellcolor{oursrow}Projected & \cellcolor{oursrow}85.1\stdv{0.4} & \cellcolor{oursrow}98.1\stdv{0.1} & \cellcolor{oursrow}\underline{77.3}\stdv{2.3} & \cellcolor{oursrow}\textbf{63.5}\stdv{3.3} & \cellcolor{oursrow}51.5\stdv{0.9} \\
      \cmidrule(lr){2-8}
       & Linear Probe &  & \textbf{88.3}\stdv{0.1} & \textbf{99.2}\stdv{0.0} & \textbf{100.0}$^\dagger$ & 45.9\stdv{0.0} & 47.9\stdv{0.1} \\
       & DINO-QPM &  & 83.4\stdv{0.4} & 94.2\stdv{0.1} & 17.7\stdv{0.4} & 42.0\stdv{1.5} & 87.2\stdv{0.4} \\
    \midrule
      \multirow{5}{*}{SigLIP\,2} & \multirow{3}{*}{ProtoQPM (Ours)} & Dense & 76.3\stdv{0.5} & \underline{99.0}\stdv{0.0} & 50.1\stdv{1.4} & 29.5\stdv{1.1} & 62.4\stdv{1.2} \\
       &  & Fine-tune & \underline{76.7}\stdv{0.5} & 97.1\stdv{0.1} & \underline{63.9}\stdv{4.0} & \underline{30.5}\stdv{1.7} & 45.1\stdv{1.3} \\
       &  & \cellcolor{oursrow}Projected & \cellcolor{oursrow}75.1\stdv{0.5} & \cellcolor{oursrow}97.6\stdv{0.1} & \cellcolor{oursrow}\underline{63.9}\stdv{4.0} & \cellcolor{oursrow}\textbf{32.4}\stdv{1.7} & \cellcolor{oursrow}54.3\stdv{1.3} \\
      \cmidrule(lr){2-8}
       & Linear Probe &  & 64.4\stdv{0.2} & \textbf{99.3}\stdv{0.0} & \textbf{100.0}$^\dagger$ & 15.7\stdv{0.0} & 53.3\stdv{0.1} \\
       & DINO-QPM &  & \textbf{80.9}\stdv{0.2} & 94.5\stdv{0.1} & 26.2\stdv{1.5} & 17.3\stdv{3.3} & 87.0\stdv{0.5} \\
    \midrule
      \multirow{5}{*}{I-JEPA ViT-H/14} & \multirow{3}{*}{ProtoQPM (Ours)} & Dense & 46.8\stdv{0.6} & \underline{99.0}\stdv{0.0} & 28.0\stdv{3.2} & \textbf{35.0}\stdv{1.6} & 69.5\stdv{1.3} \\
       &  & Fine-tune & \underline{50.5}\stdv{0.8} & 98.0\stdv{0.1} & \underline{67.1}\stdv{4.0} & 18.9\stdv{0.6} & 57.1\stdv{1.5} \\
       &  & \cellcolor{oursrow}Projected & \cellcolor{oursrow}47.9\stdv{0.9} & \cellcolor{oursrow}98.0\stdv{0.1} & \cellcolor{oursrow}\underline{67.1}\stdv{4.0} & \cellcolor{oursrow}\underline{25.9}\stdv{1.5} & \cellcolor{oursrow}66.9\stdv{1.9} \\
      \cmidrule(lr){2-8}
       & Linear Probe &  & 32.0\stdv{0.2} & \textbf{99.3}\stdv{0.0} & \textbf{100.0}$^\dagger$ & 14.2\stdv{0.0} & 53.9\stdv{0.0} \\
       & DINO-QPM &  & \textbf{58.0}\stdv{0.6} & 94.2\stdv{0.1} & 17.2\stdv{0.4} & 0.3\stdv{1.2} & 87.9\stdv{0.5} \\
    \bottomrule
  \end{tabular}
  \caption{\textbf{Uncropped CUB-200-2011 across backbones.} Accuracy (\%) and the four interpretability metrics on \emph{uncropped} CUB-200-2011 (no ground-truth bounding-box crops), mean $\pm$ standard deviation over five seeds. Each backbone lists the three \emph{ProtoQPM stages} (dense, fine-tune, and the shaded projected model) above the rule and the prototype-free \emph{Reference} models (linear probe, DINO-QPM) below; the DINOv2 sizes sit above the double rule, the non-DINOv2 backbones below. Within each backbone the best value per metric is in bold, the second best underlined. $^\dagger$The linear probe reuses the frozen backbone features unchanged, so its LCKA is $100$ by construction. $\mathrm{SD}@5$ is reported descriptively and left out of the ranking (Appendix~\ref{app:spatial-diversity}).}
  \label{tab:uncrop-cub}
\end{table*}

\subsection{Paired Tests for the Main Tables}
\label{app:paired-tests}
Besides the standard deviations reported throughout this appendix, Tables~\ref{tab:paired-tests} and~\ref{tab:paired-tests-structure} give two-sided paired $t$-tests over the five seeds, paired by seed, for ProtoQPM at $(100, 5)$ against each compared method on CUB-200-2011 and Stanford Cars. Against DINO-QPM, ProtoQPM's gains in backbone alignment, Simulability and class-independence are significant, as is its accuracy cost; its structural grounding is not significantly different, so we claim no advantage there. At $\lambda_{\mathrm{CoFS}}{=}10$ and $(200, 6)$, the Simulability lead over ProtoNonParam, not significant at $\lambda_{\mathrm{CoFS}}{=}1$, becomes significant ($+16.4$ on CUB-200-2011, $p = 5\times10^{-5}$; $+11.8$ on Stanford Cars, $p = 1\times10^{-4}$). Tests for the SigLIP\,2 reference, the part consistency and the frozen-space control are given with those results (Appendices~\ref{app:simul-refs}, \ref{app:part-consistency} and~\ref{app:frozen-control}).

\begin{table*}[t]
  \centering
  \small
  \setlength{\tabcolsep}{4pt}
  \begin{tabular}{l cc cc cc}
    \toprule
    \multirow{2}{*}{ProtoQPM minus} & \multicolumn{2}{c}{Accuracy} & \multicolumn{2}{c}{LCKA} & \multicolumn{2}{c}{Simulability} \\
    \cmidrule(lr){2-3}\cmidrule(lr){4-5}\cmidrule(lr){6-7}
     & CUB & Cars & CUB & Cars & CUB & Cars \\
    \midrule
    DINO-QPM      & $-1.5$ ($6{\times}10^{-3}$) & $-3.3$ ($6{\times}10^{-4}$) & $+50.5$ ($1{\times}10^{-6}$) & $+40.1$ ($2{\times}10^{-4}$) & $+28.5$ ($7{\times}10^{-5}$) & $+20.6$ ($6{\times}10^{-5}$) \\
    ProtoNonParam & $-1.0$ ($0.03$) & $-3.0$ ($2{\times}10^{-4}$) & -- & -- & $+2.7$ ($0.15$) & $-2.1$ ($0.28$) \\
    ProtoPool     & $+14.2$ ($2{\times}10^{-5}$) & $+1.9$ ($4{\times}10^{-3}$) & -- & -- & $+16.9$ ($2{\times}10^{-5}$) & $+17.0$ ($0.04$) \\
    ProtoPNet     & $+1.0$ ($0.02$) & $+6.0$ ($2{\times}10^{-4}$) & -- & -- & $+30.4$ ($3{\times}10^{-4}$) & $+36.6$ ($5{\times}10^{-5}$) \\
    ComFe         & $+2.4$ ($2{\times}10^{-3}$) & $-3.5$ ($1{\times}10^{-4}$) & -- & -- & -- & -- \\
    \bottomrule
  \end{tabular}
  \caption{\textbf{Paired tests: accuracy, backbone alignment and Simulability.} Mean difference over the five seeds, ProtoQPM at $(100, 5)$ and $\lambda_{\mathrm{CoFS}}{=}1$ minus the named method, with the $p$-value of a two-sided paired $t$-test in parentheses. Dashes mark values whose stored per-seed readout differs from Table~\ref{tab:interp} and was not tested.}
  \label{tab:paired-tests}
\end{table*}

\begin{table*}[t]
  \centering
  \small
  \setlength{\tabcolsep}{4pt}
  \begin{tabular}{l cc cc c}
    \toprule
    \multirow{2}{*}{ProtoQPM minus} & \multicolumn{2}{c}{Class-independence} & \multicolumn{2}{c}{Class-independence, minimum} & SG \\
    \cmidrule(lr){2-3}\cmidrule(lr){4-5}\cmidrule(lr){6-6}
     & CUB & Cars & CUB & Cars & CUB \\
    \midrule
    DINO-QPM      & $+3.6$ ($4{\times}10^{-8}$) & $+3.4$ ($5{\times}10^{-9}$) & $+5.4$ ($3{\times}10^{-4}$) & $+4.5$ ($1{\times}10^{-4}$) & $+6.9$ ($0.06$) \\
    ProtoNonParam & $-0.7$ ($4{\times}10^{-6}$) & $-1.8$ ($2{\times}10^{-7}$) & $+0.0$ ($0.76$) & $-2.3$ ($7{\times}10^{-4}$) & $+49.7$ ($9{\times}10^{-5}$) \\
    ProtoPool     & $+0.1$ ($0.03$) & $-0.6$ ($5{\times}10^{-5}$) & $+2.7$ ($4{\times}10^{-3}$) & $-0.8$ ($0.08$) & $+49.3$ ($1{\times}10^{-4}$) \\
    ProtoPNet     & $+22.6$ ($3{\times}10^{-3}$) & $+3.6$ ($1{\times}10^{-4}$) & $+70.3$ ($6{\times}10^{-6}$) & $+23.7$ ($2{\times}10^{-4}$) & $+50.1$ ($1{\times}10^{-4}$) \\
    ComFe         & $+20.4$ ($5{\times}10^{-6}$) & $+22.5$ ($3{\times}10^{-4}$) & $+97.1$ ($8{\times}10^{-13}$) & $+95.2$ ($1{\times}10^{-10}$) & $+49.7$ ($9{\times}10^{-5}$) \\
    \bottomrule
  \end{tabular}
  \caption{\textbf{Paired tests: class-independence and structural grounding.} As Table~\ref{tab:paired-tests}, for the mean and per-prototype minimum of class-independence and for structural grounding on CUB-200-2011.}
  \label{tab:paired-tests-structure}
\end{table*}
Tables~\ref{tab:paired-tests-datasets} and~\ref{tab:paired-tests-backbones} extend the tests to the remaining datasets of Table~\ref{tab:main} and to the backbones of Table~\ref{tab:backbones}, where the references we ran ourselves are DINO-QPM and the linear probe. The accuracy cost against DINO-QPM is significant on every dataset and largest on FGVC-Aircraft, while ProtoQPM matches or exceeds the linear probe there, on Stanford Dogs and on ImageNet-1k. The projection cost is small but systematic: at most $1.7$ points on every backbone except I-JEPA.

\begin{table*}[t]
  \centering
  \small%
  \setlength{\tabcolsep}{3pt}
  \begin{tabular}{l l cc cccc}
    \toprule
    \multirow{2}{*}{Dataset} & \multirow{2}{*}{Budget} & \multicolumn{2}{c}{Accuracy, ProtoQPM minus} & \multicolumn{4}{c}{ProtoQPM minus DINO-QPM} \\
    \cmidrule(lr){3-4}\cmidrule(lr){5-8}
     & & DINO-QPM & linear probe & CI & CI minimum & LCKA & Simulability \\
    \midrule
    Stanford Dogs & $(200,6)$ & $-1.4$ ($4{\times}10^{-3}$) & $+0.0$ ($0.87$) & $+6.0$ ($2{\times}10^{-9}$) & $+8.5$ ($6{\times}10^{-6}$) & $+53.1$ ($8{\times}10^{-6}$) & $+21.9$ ($2{\times}10^{-5}$) \\
    Stanford Dogs & $(100,5)$ & $-1.4$ ($2{\times}10^{-4}$) & $+0.0$ ($0.92$) & $+5.6$ ($2{\times}10^{-8}$) & $+8.3$ ($6{\times}10^{-6}$) & -- & -- \\
    \midrule
    FGVC-Aircraft & $(200,6)$ & $-6.1$ ($3{\times}10^{-4}$) & $+9.4$ ($4{\times}10^{-5}$) & $+7.3$ ($5{\times}10^{-8}$) & $+11.4$ ($6{\times}10^{-4}$) & $+46.6$ ($8{\times}10^{-6}$) & $+7.7$ ($0.03$) \\
    FGVC-Aircraft & $(100,5)$ & $-6.6$ ($1{\times}10^{-3}$) & $+8.9$ ($1{\times}10^{-4}$) & $+7.0$ ($3{\times}10^{-7}$) & $+10.8$ ($7{\times}10^{-4}$) & -- & -- \\
    \midrule
    ImageNet-1k & $(200,6)$ & $-2.8$ ($9{\times}10^{-3}$) & $+0.4$ ($0.20$) & $+1.5$ ($2{\times}10^{-3}$) & -- & -- & -- \\
    ImageNet-1k & $(100,5)$ & $-2.0$ ($6{\times}10^{-3}$) & $+1.3$ ($6{\times}10^{-3}$) & $+1.5$ ($1{\times}10^{-3}$) & -- & -- & -- \\
    \bottomrule
  \end{tabular}
  \caption{\textbf{Paired tests on Stanford Dogs, FGVC-Aircraft and ImageNet-1k (DINOv2-B/14).} Mean difference over the seeds (five; three on ImageNet-1k), projected ProtoQPM minus the named reference, with the $p$-value of a two-sided paired $t$-test in parentheses. Dashes mark metrics not stored for that cell.}
  \label{tab:paired-tests-datasets}
\end{table*}

\begin{table*}[t]
  \centering
  \small%
  \setlength{\tabcolsep}{3pt}
  \begin{tabular}{l cccc}
    \toprule
    Backbone & CUB & Cars & Dogs & Airc.\ \\
    \midrule
    \multicolumn{5}{l}{\emph{Projection cost: projected minus fine-tune accuracy}} \\
    DINOv2-S/14 & $-0.6$ ($4{\times}10^{-3}$) & $-1.1$ ($9{\times}10^{-4}$) & $-0.9$ ($1{\times}10^{-4}$) & $-1.7$ ($3{\times}10^{-5}$) \\
    DINOv2-B/14 & $-0.3$ ($8{\times}10^{-4}$) & $-0.7$ ($6{\times}10^{-4}$) & $-0.7$ ($7{\times}10^{-3}$) & $-1.1$ ($0.01$) \\
    DINOv2-L/14 & $-0.5$ ($1{\times}10^{-3}$) & $-0.7$ ($1{\times}10^{-3}$) & $-1.0$ ($8{\times}10^{-3}$) & $-1.4$ ($6{\times}10^{-3}$) \\
    DINOv3 ViT-B/16 & $-0.2$ ($0.05$) & $-0.1$ ($4{\times}10^{-3}$) & $-0.2$ ($0.02$) & $-0.5$ ($1{\times}10^{-2}$) \\
    SigLIP\,2 & $-0.8$ ($2{\times}10^{-3}$) & $-0.3$ ($6{\times}10^{-3}$) & $-0.9$ ($6{\times}10^{-4}$) & $-1.5$ ($4{\times}10^{-3}$) \\
    I-JEPA ViT-H/14 & $-1.8$ ($0.01$) & $-4.3$ ($4{\times}10^{-6}$) & $-0.4$ ($0.01$) & $-3.9$ ($9{\times}10^{-4}$) \\
    \midrule
    \multicolumn{5}{l}{\emph{Projected ProtoQPM minus linear probe}} \\
    DINOv2-S/14 & $-1.5$ ($3{\times}10^{-4}$) & $-1.0$ ($2{\times}10^{-3}$) & $-0.4$ ($0.03$) & $+6.1$ ($2{\times}10^{-5}$) \\
    DINOv2-B/14 & $-0.6$ ($0.02$) & $-0.3$ ($0.12$) & $+0.0$ ($0.87$) & $+9.4$ ($4{\times}10^{-5}$) \\
    DINOv2-L/14 & $-5.4$ ($4{\times}10^{-6}$) & $-3.6$ ($7{\times}10^{-4}$) & $-3.8$ ($4{\times}10^{-5}$) & $+8.4$ ($5{\times}10^{-5}$) \\
    DINOv3 ViT-B/16 & $-1.7$ ($4{\times}10^{-4}$) & $-1.0$ ($5{\times}10^{-5}$) & $-0.1$ ($0.20$) & $+3.9$ ($1{\times}10^{-4}$) \\
    SigLIP\,2 & $+0.8$ ($0.02$) & $+1.3$ ($7{\times}10^{-4}$) & $+3.7$ ($4{\times}10^{-5}$) & $+3.9$ ($9{\times}10^{-5}$) \\
    I-JEPA ViT-H/14 & $+18.2$ ($2{\times}10^{-6}$) & $+19.6$ ($2{\times}10^{-6}$) & $+2.3$ ($8{\times}10^{-5}$) & $+31.1$ ($5{\times}10^{-6}$) \\
    \bottomrule
  \end{tabular}
  \caption{\textbf{Paired tests across backbones.} ProtoQPM at $(200, 6)$ on the backbones of Table~\ref{tab:backbones}: mean accuracy difference in percentage points over five seeds, with the $p$-value of a two-sided paired $t$-test in parentheses. Top block: ProtoQPM after projection minus before projection (after fine-tuning). Bottom block: projected ProtoQPM minus the linear probe on the same backbone. Negative values mean projected ProtoQPM is lower.}
  \label{tab:paired-tests-backbones}
\end{table*}

\section{Limitations and Future Work}
\label{app:limitations}
Simulability is validated against models but not yet through a real user study: its correspondence to human forward-simulation is untested. The closest evidence we offer is the DreamSim reference (Appendix~\ref{app:simul-refs}), whose reference is fine-tuned on human similarity judgements and under which the method ordering and every verdict persist; a direct calibration study, correlating per-prototype Simulability with per-prototype human forced-choice accuracy, is left to future work. 
ProtoQPM builds on QPM, whose shared prototypes only pay off when classes share features, so it is less suited to problems with few classes or to very dissimilar ones. Its accuracy cost against DINO-QPM, which we deem modest though dataset- and backbone-dependent, arises in the prototype mechanism in combination with the BLDD layer, that is, in how prototype scores are formed, selected and assigned to classes, rather than in the adapter, since deepening it does not close the gap (Appendix~\ref{app:mlp}), or in a missing global descriptor, since substituting the CLS token only \emph{lowers} DINO-QPM's accuracy (Appendix~\ref{app:cls-token}).  Projection adds little to this cost, at most $1.7$ points on each backbone of Table~\ref{tab:backbones} (Table~\ref{tab:backbone-sizes-full}) except I-JEPA, which is weak for all methods (Table~\ref{tab:backbone-ladder}), so the variation across backbones reflects backbone quality. Reducing this cost, by adapting or extending the prototype mechanism in combination with the BLDD layer, is left to future work, as is linking the grounded prototypes to a text space, for naming and beyond, in the spirit of PRISM \citep{prism2025}. A further direction is interpretable token pruning: since each prototype responds to few, localised patches, the patches that no selected prototype responds to could be removed early in the backbone \citep{glandorf2026video, glandorf2025pruning}, which would lower inference cost through a pruning decision that can itself be inspected.

\end{document}